\documentclass{article}
\usepackage[preprint]{colm2025_conference}

\usepackage[T1]{fontenc}
\usepackage[utf8]{inputenc}
\usepackage{microtype}
\usepackage{geometry}
\usepackage{enumitem}
\usepackage{xspace}
\usepackage{url}
\usepackage[normalem]{ulem}

\usepackage{amsmath}
\usepackage{amssymb}
\usepackage{amsfonts}
\usepackage{nicefrac}
\usepackage{pifont}

\usepackage{graphicx}
\usepackage{etoolbox}
\usepackage{subcaption}
\usepackage{caption}
\usepackage{float}
\usepackage{wrapfig}
\usepackage{booktabs}
\usepackage{tabularx}
\usepackage{longtable}
\usepackage{multirow}
\usepackage{makecell}
\usepackage{array}
\usepackage{threeparttable}
\usepackage{tablefootnote}
\usepackage{adjustbox}
\usepackage[table]{xcolor}
\usepackage{colortbl}

\usepackage{tikz}
\usepackage{pgfplots}
\usepgfplotslibrary{groupplots}
\usetikzlibrary{arrows.meta}
\pgfplotsset{compat=1.18}
\usepackage{tcolorbox}
\tcbuselibrary{skins,breakable,listings}
\usepackage{listings}

\usepackage{natbib}
\usepackage[colorlinks=true,linkcolor=HardBlue,anchorcolor=green,citecolor=blue,urlcolor=HardBlue]{hyperref}
\usepackage{bookmark}

\definecolor{HardBlue}{RGB}{0,45,120}
\definecolor{green}{RGB}{0,150,10}
\definecolor{blue}{RGB}{0,148,181}
\definecolor{orange}{RGB}{194,153,107}
\definecolor{groupyellow}{RGB}{239,210,164}
\definecolor{background-grey}{RGB}{220,220,220}
\definecolor{cell-green}{RGB}{221,255,225}
\definecolor{cell-red}{RGB}{255,224,224}
\definecolor{light-green}{HTML}{A2D9A2}
\definecolor{llight-green}{HTML}{C7EFCF}
\definecolor{light-red}{HTML}{FFD1D1}
\definecolor{light-orange}{HTML}{FFC9A3}
\definecolor{promptbrown}{RGB}{194,153,107}

\tcbset{
  promptbox/.style={
    enhanced,
    breakable,
    colback=promptbrown!3,
    colframe=promptbrown!75,
    boxrule=0.5pt,
    arc=2pt,
    left=5pt,
    right=5pt,
    top=5pt,
    bottom=5pt,
    fonttitle=\bfseries,
    coltitle=black,
    colbacktitle=promptbrown!18,
    attach boxed title to top left={yshift=-1.5mm, xshift=2mm},
    boxed title style={boxrule=0pt, arc=2pt}
  }
}

\lstdefinestyle{promptstyle}{
  basicstyle=\ttfamily\scriptsize,
  breaklines=true,
  backgroundcolor=\color{gray!8},
  frame=single,
  rulecolor=\color{gray!40},
  keepspaces=true,
  showstringspaces=false
}

\newcommand\blfootnote[1]{%
  \begingroup
  \renewcommand\thefootnote{}\footnote{#1}%
  \addtocounter{footnote}{-1}%
  \endgroup
}

\makeatletter
\newcommand{\isolatedfigure}[1]{%
  \begingroup
  \patchcmd{\Gread@@pdftex}{/Group<</S/Transparency/K false/I false>>}%
    {/Group<</Type/Group/S/Transparency/I true/CS/DeviceRGB>>}{}{}%
  #1%
  \endgroup
}
\makeatother

\renewcommand{\runningtitle}{Reversal Blocking: Which Steps Must Stay in a Transformer's Chain of Thought?}
\newcommand{\reportsubtitle}{Which Steps Must Stay in a Transformer's Chain of Thought?}
\newcommand{\reporttitle}{Reversal Blocking: Which Steps Must Stay in a Transformer's Chain of Thought?}
\renewcommand{\headerright}{\textcolor{Blue4Head}{Preprint}}

\title{Reversal Blocking:\\[0.2em]{\large\reportsubtitle}}

\author{%
  Boxuan Jiang \quad Lingyu Li \quad Yingyuan Pu \quad Yang Yao \quad Yan Teng \quad Xia Hu\\[0.4em]
  \normalfont Shanghai Artificial Intelligence Laboratory%
  \\[0.5em]
  \raisebox{-0.2\height}{\includegraphics[height=1.15em]{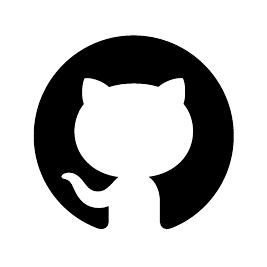}}\;%
  \href{https://github.com/smart-pigsy/reversal-blocking-cot}{\textsf{\textcolor{HardBlue}{Code \& Data}}}%
}

\begin{document}

\hypersetup{
  pdftitle={\reporttitle},
  pdfauthor={Boxuan Jiang, Lingyu Li, Yingyuan Pu, Yang Yao, Yan Teng, Xia Hu},
}

\maketitle
\blfootnote{E-mail: \texttt{\{jiangboxuan, lilingyu, puyingyuan, yaoyang, tengyan, huxia\}@pjlab.org.cn}.}

\begin{abstract}
When must a language model write down an intermediate result to continue reasoning?
We identify \textbf{Reversal Blocking}, a widespread and pronounced asymmetry in reasoning without chain-of-thought (CoT).
Along the exact same numerical trajectory, swapping which operation comes first---a dictionary lookup or a modular addition---drops accuracy from $76.5\%$ to $16.0\%$ in a looped model and from $82.0\%$ to $14.5\%$ in a 27B non-looped model.
Even a looped Transformer capable of chaining six consecutive lookups in a single forward pass is not immune.
Across 31 Transformers from 13 families, every model exhibits Reversal Blocking on at least one operation.
More surprisingly, 21 models from 10 families, spanning \textbf{a 250-fold difference in parameter count}, stall on the same set of elementary arithmetic operations.

More fundamentally, Reversal Blocking exposes a gap between computing a result and using it for subsequent computation.
Internal serial composition requires intermediate results to form early enough and in a representation that downstream computation can reuse.
In the non-looped Transformers we inspect, most exact arithmetic emerges only in the final quarter of layers, leaving little depth for what follows.
In the two looped Transformers we analyze, exact arithmetic either completes only after all loops end or fails to enter a reusable cross-pass state, so adding passes does not help.
Yet invoking the model's own arithmetic module early and writing its result back into the loop restores serial composition without generating any intermediate tokens.

This distinction further predicts which reasoning steps can disappear from CoT.
With lightweight fine-tuning, a looped model---unlike a standard non-looped LLM---can omit progressively more reasoning steps as internal passes increase while preserving accuracy.
Yet which steps are omitted matters critically.
On matched three-step chains under an identical six-token reasoning budget, simply replacing the retained arithmetic result in the CoT with the preceding step's result drops accuracy from $100\%$ to $37.5\%$.
More broadly, a model's own computational limitations impose \textbf{two nested structural lower bounds on CoT monitorability} for accurate reasoning: some computations must explicitly leave their result on the page, while others must even unfold their working across steps.
\end{abstract}

\section{Introduction}
\label{sec:intro}

\begin{figure}[t]
  \centering
  \includegraphics[width=\textwidth]{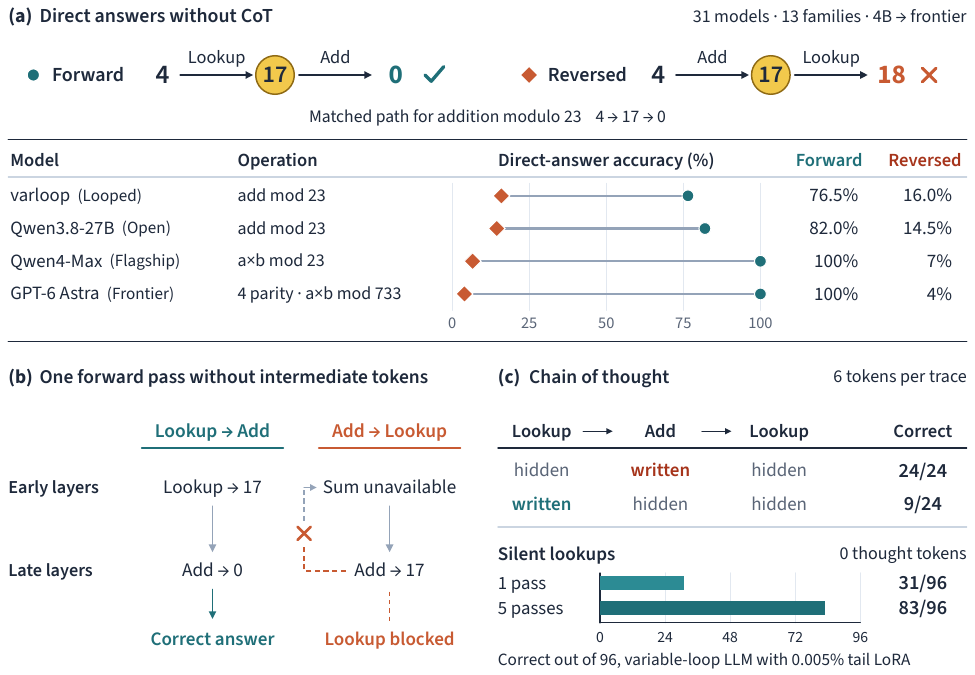}
  \caption{\textbf{Reversal Blocking and which steps must stay in a chain of thought.}
  \textbf{(a)}~Under no-CoT direct answers, swapping which operation comes first---a lookup or an addition---along the exact same numerical path ($4 \to 17 \to 0$) causes accuracy to collapse on matched mod-23 addition (\texttt{varloop}, \texttt{Qwen3.8-27B}); across 31 models from 13 families, blocking recurs at each model's own arithmetic frontier (shown here with a lookup and $a{\times}b\bmod 23$ for \texttt{Qwen4-Max}, and a separate unpaired test combining four parity-conditioned updates with $a{\times}b\bmod 733$ for \texttt{GPT-6 Astra}).
  \textbf{(b)}~In a single unidirectional forward pass, exact arithmetic converges only in late layers---by the time the key emerges, it is too late to look up.
  \textbf{(c)}~With a chain of thought, writing arithmetic (\texttt{24/24}) versus writing the preceding class~E result (\texttt{9/24}) separates success from collapse at the exact same six thinking tokens, while re-entrant lookup chains can vanish silently (zero reasoning tokens) and scale deeper with passes in a variable-loop LLM after $0.005\%$ tail LoRA tuning.}
  \label{fig:teaser}
\end{figure}

Consider two tiny two-step programs that pass through the exact same numbers: $4 \to 17 \to 0$. The first looks up $4$ in a dictionary to retrieve $17$, then adds $6 \bmod 23$ to get $0$. The second reverses the order of the two operation types: it adds $13 \bmod 23$ to $4$ to compute $17$, then looks up $17$ to get $0$. Start, intermediate value, and final answer are identical, and both operations are elementary. Yet when models must answer directly without a chain of thought (CoT), swapping the order causes accuracy to collapse. On this very first test item, looped \texttt{varloop}~\citep{tml2026varloop}, looped \texttt{Inkling 2 Mini}~\citep{tml26}, and non-looped \texttt{Qwen3.8-27B} all answer $0$ when lookup comes first---and all three answer the exact same wrong number, $18$, when addition comes first (Figure~\ref{fig:teaser}a). We call this sharp asymmetry along identical paths \textbf{Reversal Blocking}.

This failure is not a quirk of any single model. Across 31 models from 13 families spanning 4B open weights to closed frontier systems, all 31 models exhibit Reversal Blocking: 21 models differing by up to $250\times$ in parameter scale stall together on the exact same everyday operations, and even the strongest flagships encounter blocking once tasks reach their own arithmetic frontier (Figure~\ref{fig:teaser}a). More puzzlingly, looped Transformers spend extra compute \emph{before writing the first token} by repeating a block of layers~\citep{dehghani19,geiping25,tml26}---a design that can theoretically simulate multi-step reasoning~\citep{saunshi25} and empirically chains up to six consecutive lookups silently~\citep{westover26,zhu26}. Yet despite this apparent expansion in ``serial depth,'' looped models show inconsistent gains when composing facts or arithmetic~\citep{lu25,guilhot26,chandradevan26} and exhibit no special immunity to Reversal Blocking. This leads to our central question: \emph{when must a model write down an intermediate result on the page in order to use it?} This question has direct implications for chain-of-thought monitorability~\citep{korbak25,baker25,browncohen26}, a property under growing scrutiny as frontier systems achieve stronger no-CoT reasoning alongside reduced monitorability~\citep{astra26,nanda26}. If certain intermediate results must be written down for reasoning to succeed, then a model's own computational limitations may provide a structural guarantee of visibility.

White-box analysis reveals a simple principle behind Reversal Blocking: \textbf{computing an intermediate result and being able to use it are two distinct capabilities.} In a single forward pass without intermediate tokens, depth runs in only one direction. In the non-looped Transformers we inspect, most exact arithmetic converges only in roughly the final quarter of layers; in block-looped models, keeping the final layers outside the loop turns that late arrival into a hard architectural cutoff. By the time exact arithmetic produces the key $17$, every lookup layer that could have consumed it has already run, and extra passes cannot send that result backward (Figure~\ref{fig:teaser}b). Yet arriving early is not enough on its own. Surveying 36 elementary operations~\citep{weiss2021thinking} alongside cross-architecture controls shows that an intermediate value must also be stored in a \emph{reusable} (re-entrant) representation that the next step can directly read: for example, two-dimensional table lookups finish inside the loop with $100\%$ single-step accuracy in both \texttt{varloop} and \texttt{Dory-4B} yet collapse near chance by hop three, because their output is not formatted for the next pass to consume (and in \texttt{Gemma-4-26B-A4B}, an early-readable lookup value at mid-depth is ignored by downstream layers in all $40/40$ causal swaps).

If timing and reusability are the real bottleneck, then supplying a reusable arithmetic key earlier inside the loop should break Reversal Blocking without generating any intermediate tokens. We confirm this constructively through two internal writeback interventions on a frozen looped model---invoking its late arithmetic computation early between passes~\citep{hao25,zhang25,fu26} and inserting a local arithmetic shortcut directly inside the loop at strictly unchanged Transformer depth~\citep{lindner23}. Both restore the downstream lookup chain with zero intermediate tokens. This does not mean looped models eliminate Reversal Blocking altogether, as harder operations still block at a higher frontier; rather, every additional operation pulled inside the loop in reusable form expands what a model can compose silently.

Without external writeback, models must rely on explicit chains of thought~\citep{wei22,snell25}: writing down an intermediate value buys a fresh forward pass~\citep{merrill23,feng23,merrill24} while leaving an inspectable trace on the page. Auditing free-form and constrained traces shows that the same internal boundary governs what stays visible (Figure~\ref{fig:teaser}c). Base models rarely skip steps spontaneously out of training habit, even as extra passes shorten reasoning on benchmarks such as GPQA Diamond~\citep{gpqa24,tml26}. Yet after lightweight tail-only LoRA tuning~\citep{lora22}, steps that can chain internally vanish with little accuracy loss, and a variable-loop model hides progressively deeper chains at zero reasoning tokens as passes increase. By contrast, denying space to write an intermediate arithmetic result causes accuracy to drop sharply: to reason reliably, uninternalized arithmetic cannot be skipped.

Taken together, our behavioral, white-box, and intervention evidence points to \textbf{two nested structural lower bounds} on CoT monitorability---not as formal asymptotic proofs, but as empirical constraints determined by what a given model's single forward pass can compute early and reuse under accurate reasoning. Under these conditions, some computations can remain entirely hidden inside one forward pass. Others must leave their intermediate answers visible on the page for subsequent steps to succeed. Still harder computations require the model to expose the working itself across multiple autoregressive steps.

A model may write more than these computational requirements demand, owing to its training or prompting; but to reason reliably, it cannot freely write less. As future architectures---especially looped models---bring more computations within reach of a single forward pass in reusable form, these structural floors may themselves move downward.

\paragraph{Contributions.}
\begin{itemize}[leftmargin=1.5em, itemsep=2pt, topsep=2pt]
  \item \textbf{Reversal Blocking across scales (\S\ref{sec:phenomenon}).} We isolate Reversal Blocking on matched numerical trajectories, demonstrate its persistence across 31 models from 13 families, and contrast it with six-hop silent lookup scaling in block-looped models.
  \item \textbf{Timing and re-entrancy (\S\ref{sec:localization}--\S\ref{sec:generality}).} White-box probes, activation swaps, and circuit ablations trace blocking to late arithmetic in non-looped models and post-loop computation in \texttt{varloop}, while cross-architecture controls establish reusability (re-entrancy) as a second necessary condition.
  \item \textbf{Restoring silent composition (\S\ref{sec:interventions}).} Through two internal writeback interventions, we show constructively that supplying a reusable arithmetic result early inside the loop restores frozen lookup chains without emitting any intermediate tokens.
  \item \textbf{Structural limits on CoT monitorability (\S\ref{sec:monitorability}).} We show that the same internal boundary separates steps that can vanish silently from those that must stay visible, establishing two nested structural lower bounds---on intermediate results and on explicit multi-step working---under accurate reasoning.
\end{itemize}

\section{Reversal Blocking Across Architectures and Scales}
\label{sec:phenomenon}

How many dependent steps can a model complete internally before emitting its first token? In this work, we take \textbf{no-CoT serial computation} as our primary object of study. Writing down an intermediate result buys a fresh forward pass; asking for a direct answer forces the entire chain into a single forward pass---or, for a looped model, all of its unrolled loop layers. In this bottom-up computation graph, depth is spent in one direction: the deeper a step finishes, the fewer layers remain for the next step to use its result~(\citealp{merrill23,merrill24,feng23}; see Appendix~\ref{app:prefill} for pause tokens and multi-token outputs). To track this internal budget cleanly without the ambiguity of what counts as a ``step'' in natural-language reasoning, we turn to short serial programs whose every intermediate value is directly verifiable---starting with a simple question: \emph{if two chains pass through the exact same numbers and only swap the order of two operations, what happens?}

\subsection{Exact-Trajectory Reversal Blocking and Its Generality}
\label{sec:reversal_blocking}

\begin{figure}[t]
  \centering
  \includegraphics[width=\textwidth]{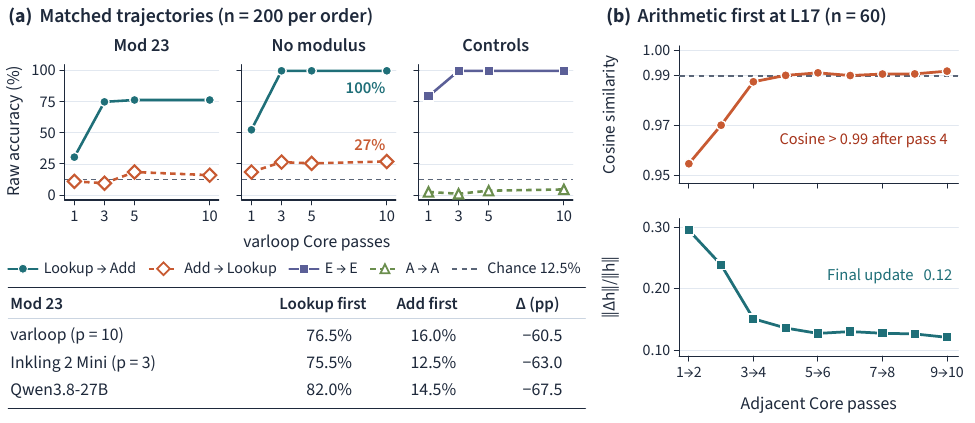}
  \caption{\textbf{Exact-trajectory Reversal Blocking.}
  \textbf{(a)} Matched two-step trajectories ($n{=}200$ per order; chance $12.5\%$ for the eight-key lookup after arithmetic) on \texttt{varloop} (mod-23 addition and a no-mod linear rule across passes), \texttt{Inkling 2 Mini} ($p{=}3$), and non-looped \texttt{Qwen3.8-27B} (mod-23 addition), alongside two-lookup and two-arithmetic controls.
  \textbf{(b)} Successive L17 Core states on arithmetic-first items ($n{=}60$) stagnate after pass~4 while accuracy stays near chance.}
  \label{fig:reversal_blocking}
\end{figure}

Take two tiny programs that travel the \emph{exact same numerical path} $4 \to 17 \to 0$. The first looks up $4$ in a dictionary to retrieve $17$, then adds modulo~23 to get $0$. The second computes $17$ by addition first, then looks up $17$ to get $0$. The starting value, intermediate value, and answer never change---only which operation goes first (Appendix~\ref{app:matched_order}). Yet on this very first pair, three different models---\texttt{varloop} at ten passes~\citep{tml2026varloop}, \texttt{Inkling 2 Mini} at three passes~\citep{tml2026mini}, and non-looped \texttt{Qwen3.8-27B}~\citep{qwen38}---all answer \texttt{0} when lookup comes first, and all three miss with the exact same wrong answer \texttt{18} when addition must supply the key. Across 200 such matched paths, accuracy collapses by more than 60 percentage points in all three models (Figure~\ref{fig:reversal_blocking}a). We call this order asymmetry \textbf{Reversal Blocking}.

Could modular arithmetic or branching simply be too hard? Controlled ablations rule both out: removing modular reduction yields a rule that ten-pass \texttt{varloop} solves perfectly in isolation and in lookup-first order, yet reversed accuracy still drops to $27\%$; meanwhile, a matched branching task with no downstream lookup genuinely improves with extra passes (Appendix~\ref{app:matched_order}). When arithmetic comes first, extra passes simply spin in place---successive Core states barely move after pass~4 while accuracy stays near chance (Figure~\ref{fig:reversal_blocking}b). Nor is the effect confined to synthetic tables. In plain English, models that effortlessly \emph{``add 9 to the atomic number of cobalt''} ($\text{cobalt} \to 27 \to 36$) stumble when the order flips to \emph{``name the element with atomic number $27{+}9$''} (where the same sum $36$ must retrieve \emph{krypton}): across ten models that know all 36 elements and all additions separately, nine score lower when retrieval comes last, and the same asymmetry even holds without numbers using letter counts or spelled symbols (Appendix~\ref{app:nl_bridge}).

\begin{figure}[t]
  \centering
  \includegraphics[width=\textwidth]{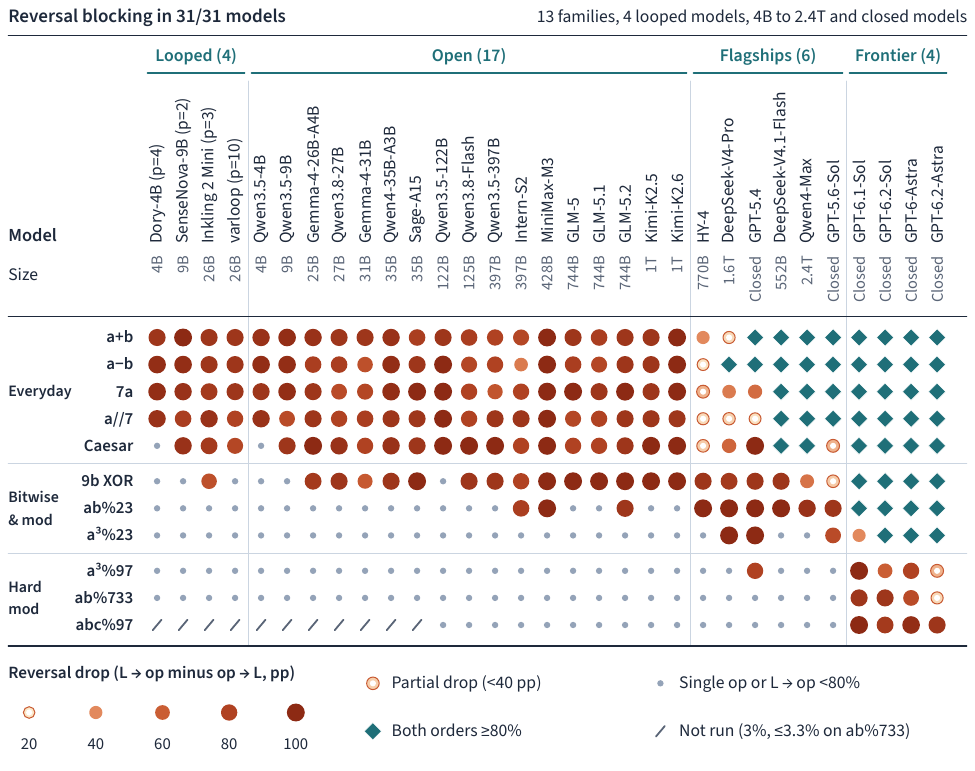}
  \caption{\textbf{Reversal Blocking across 31 models, 13 families, and three orders of magnitude in scale.}
  Each cell evaluates a model on one operation under a uniform two-shot, 20-row direct-answer protocol (independent draws per order; strict zero-thinking filter on the final row{},\kern0.0613em{} abc\%97).
  \textbf{Teal:} solved in both orders (\kern0.0496em{}$\ge 80\%$);
  \textbf{Apricot--terracotta:} Reversal Blocking, shaded by the accuracy drop from lookup-first to arithmetic-first ($L{\to}\text{op}$ minus $\text{op}{\to}L$, pp); a cell counts as blocked when single-step and lookup-first accuracies both reach $\ge 80\%$, arithmetic-first accuracy falls below $80\%$, and the order gap is at least $40$~pp (smaller drops meeting the same accuracy criteria are marked as partial);
  \textbf{Gray:} too hard even without reversal ($<80\%$);
  \textbf{Slashes:}\hspace*{0.26712em}\linebreak not run ($3\%$ of cells, skipped for models already scoring $\le 3.3\%$ on $ab\bmod 733$; $97\%$ directly measured).
  All 31 models exhibit Reversal Blocking on at least one operation: 21 open-weight and looped models spanning 4B to 1T share four blocking operations (carry addition, subtraction, multiplication by~7, and integer division by~7; 19/21 also block on Caesar shifts and 15/21 on 9-bit XOR), while stronger flagships and closed frontier models clear easier operations (top right) before blocking reappears on bitwise XOR and modular arithmetic\hspace*{0.0676em}\linebreak (lower right).}
  \label{fig:universal_wall}
\end{figure}

Far from being a quirk of one looped model, Reversal Blocking recurs across all tested architectures. Under a uniform direct-answer protocol covering \textbf{31 distinct models across 13 families}---four looped models from three families (\texttt{varloop} and \texttt{Inkling 2 Mini} from TML, \texttt{Dory-4B}~\citep{dory26}, and \texttt{SenseNova-9B}) alongside 27 non-looped models spanning 4B dense checkpoints, trillion-parameter open MoEs, and closed frontier systems~\citep{qwen2026q35,qwen38,gemma4,qwen2026q4,zai2026glm,deepseek2026v4,tencent2026hy4,qwen2026max,astra26}---different models trip on different operations, yet all 31 exhibit blocking on at least one operation (Figure~\ref{fig:universal_wall}; Appendix~\ref{app:protocol}).

Two patterns stand out. First, a large block of models collapses on the \emph{exact same everyday operations}: the {\spaceskip=0.24786em terracotta dot cluster at the top left of Figure}~\ref{fig:universal_wall} spans ten distinct families, all four looped models, \kern-0.001em{}and a 250-fold range in parameter count (4B to 1T), with all 21 models blocking on the same four elementary arithmetic operations (carry addition, subtraction, multiplication by~7, and integer division by~7; 19/21 also block on Caesar shifts and 15/21 on 9-bit XOR). Second, \textbf{while the blocking operations shift with scale, blocking itself persists}. Stronger flagships and frontier models do clear easier operations in both orders {\spaceskip=0.21365em (the teal region at the upper right)---}\kern-0.00415em{}\texttt{Qwen4-Max}, for instance, solves elementary arithmetic cleanly in either direction---yet as soon as the task reaches the model's own frontier, blocking reappears, from 9-bit binary XOR and modular products on flagships to modular cubes and three-term products on the strongest closed systems. Scaling up clears individual operations, yet the same pattern reappears on harder arithmetic.

\subsection{Why Looping Makes Reversal Blocking Paradoxical}
\label{sec:scaling_positive}

\begin{figure}[t]
  \centering
  \includegraphics[width=\textwidth]{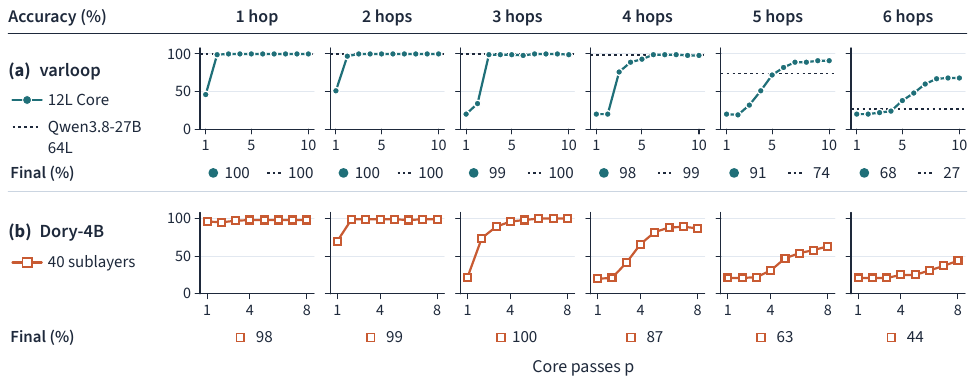}
  \caption{\textbf{Extra passes do buy multi-hop lookup depth.}
  Five-way forced-choice accuracy on 50-row tables (query first, zero-shot, $n{=}100$ per cell). Adjusting for option bias by leave-one-out gives six-hop scores of $84\%$ for \texttt{varloop}, $63\%$ for \texttt{Dory-4B}, and $28\%$ for 64-layer \texttt{Qwen3.8-27B} at maximum depth. \texttt{Dory-4B} counts attention and MLP sublayers separately. Per-layer repetition in \texttt{Loopie-20B} is analyzed in Appendix~\ref{app:loopie}.}
  \label{fig:loop_scaling}
\end{figure}

One natural reaction is that extra passes in looped models may simply fail to buy serial depth at all. Pure lookup chains immediately rule that out. When every step is a dictionary lookup returning the next key, \texttt{varloop} climbs pass by pass to six consecutive hops, beating 64-layer \texttt{Qwen3.8-27B} by more than 40 percentage points; \texttt{Dory-4B}~\citep{dory26} traces the same staircase (Figure~\ref{fig:loop_scaling}; per-layer looping in \texttt{Loopie-20B}~\citep{loopie26} stalls much earlier and is deferred to Appendix~\ref{app:loopie}).

This sharpens the puzzle. A block-looped model can silently follow six pointers in a row---yet the moment arithmetic must supply a single key, ten passes cannot get it past step two.

\section{Why Reversal Blocking Exists Today: Late Arithmetic in the Prefill DAG}
\label{sec:localization}

\begin{figure}[t]
  \centering
  \includegraphics[width=\textwidth]{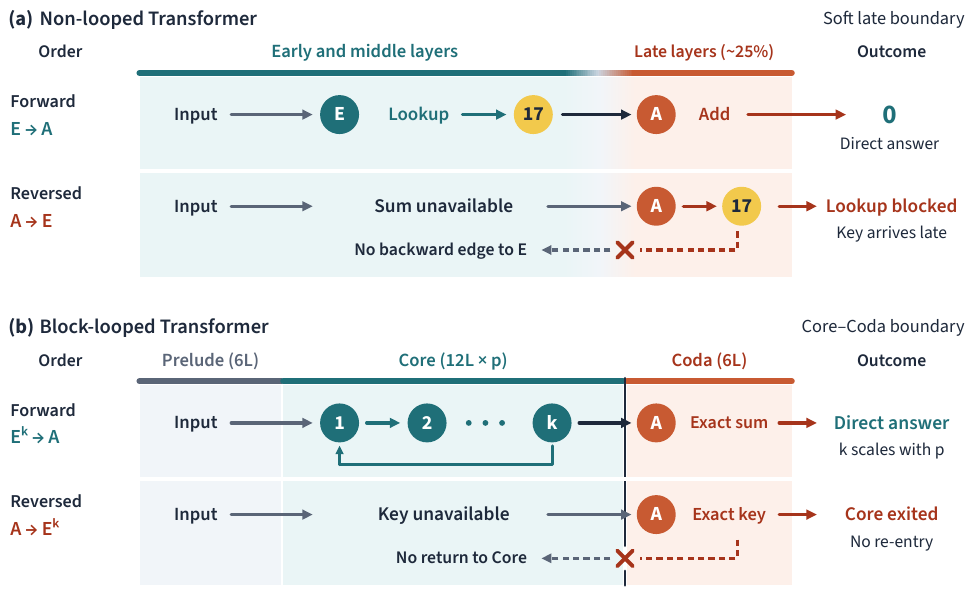}
  \caption{\textbf{Why Reversal Blocking exists in a one-way prefill pass.}
  \textbf{(a)} In a standard non-looped Transformer, lookup (\textbf{E}) resolves early while exact arithmetic (\textbf{A}) converges only near the tail---a soft boundary that still leaves too few layers to look up a computed key.
  \textbf{(b)} In a block-looped model such as \texttt{varloop}~\citep{tml2026varloop,tml26}, repeating only the middle \emph{Core} while keeping the final \emph{Coda} outside the loop turns that soft gradient into an explicit architectural boundary: by the time the Coda resolves the exact key, the model has exited the loop and has no backward edge to re-enter the Core.}
  \label{fig:hypothesis_arch}
\end{figure}

Although we cannot rewind pretraining or post-training to trace how Reversal Blocking originally emerged---or why it is so widespread---we can inspect the weights and activations of open-weight models, both looped and non-looped, to ask a sharper question: \emph{do their internal mechanics already explain why Reversal Blocking exists today?} In this section we look inside the network to find out, leaving training-dynamics hypotheses to Section~\ref{sec:conclusion}.

Return to $4 \to 17 \to 0$. In the bottom-up, one-way computation graph of a single forward pass, everything comes down to one question: \emph{at what depth does the intermediate value $17$ actually become known?} A lookup retrieves $17$ early, leaving plenty of depth for addition to follow. If exact arithmetic instead converges only near the end of the network, then in the reversed order the layers that could perform a lookup have already passed by the time $17$ arrives---with no path back (Figure~\ref{fig:hypothesis_arch}a). In a standard non-looped Transformer, this ``too late to look up'' cutoff is a gradual soft boundary. In a block-looped model such as \texttt{varloop}, the architecture slices it into an irreversible physical wall: only the middle \emph{Core} repeats, while the final \emph{Coda} sits outside the loop and runs once. Once exact arithmetic requires that single-pass Coda, extra loops can no longer help. Chaining $k$ lookups inside the Core before a final Coda addition climbs steadily with passes; moving addition to the first step leaves the Core spinning without $17$, and by the time the Coda finally produces $17$, the model has already exited the loop and can never re-enter the Core to look it up (Figure~\ref{fig:hypothesis_arch}b; behavioral check in Appendix Figure~\ref{fig:ek_curves}).

\subsection{Late Arithmetic in Non-Looped Models}
\label{sec:non_looped}

\begin{figure}[t]
  \centering
  \includegraphics[width=\textwidth]{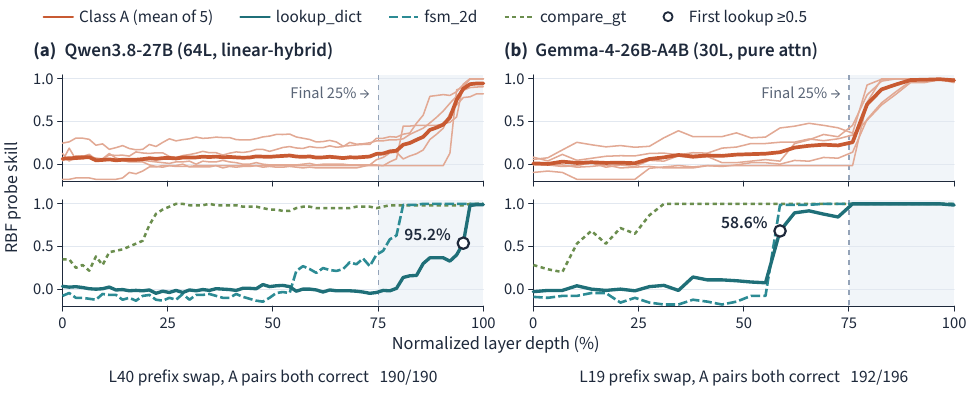}
  \caption{\textbf{Exact arithmetic arrives in the final quarter of non-looped Transformers.}
  Out-of-fold RBF probe skill by normalized layer depth in \texttt{Qwen3.8-27B} (64 layers, hybrid attention) and \texttt{Gemma-4-26B-A4B} (30 layers, alternating sliding-window and global attention). Terracotta curves show subtraction, remainder modulo~7, addition modulo~23 and~37, and four-bit XOR (bold mean); teal shows dictionary lookup and 2D lookup; dashed olive shows numerical comparison (\texttt{compare\_gt}). For causal swaps at two-thirds depth (carry addition replacing addition modulo~37), swapping the prompt prefix transfers the donor's first answer token in $190/190$ pairs at Qwen L40 and $192/196$ at Gemma L19.}
  \label{fig:nonlooped_probes}
\end{figure}

Does exact arithmetic really wait until the end when there is no Core--Coda boundary? We trace computation layer by layer in two distinct non-looped architectures: 64-layer \texttt{Qwen3.8-27B}~\citep{qwen38} and 30-layer \texttt{Gemma-4-26B-A4B}~\citep{gemma4}.

The answer is clear in both networks: most probed arithmetic operators only become reliably decodable in the \textbf{final quarter of depth} (Figure~\ref{fig:nonlooped_probes}; Appendix~\ref{app:nonlooped_probes}). Even for carry addition, where coarse magnitude makes a probe cross earlier, causal swaps at roughly two-thirds depth settle the question---swapping the prompt prefix transfers the donor's top-1 first answer token on virtually every pair in both models ($190/190$ in Qwen, $192/196$ in Gemma across five arithmetic tasks; Appendix~\ref{app:prefill}). The boundary is gradual rather than sharp, yet exact arithmetic consistently arrives too late to feed a downstream lookup.

\subsection{A Physical Wall in \texttt{varloop}: Localizing 36 Operators}
\label{sec:exp_36op}

\begin{figure}[t]
  \centering
  \includegraphics[width=0.92\textwidth]{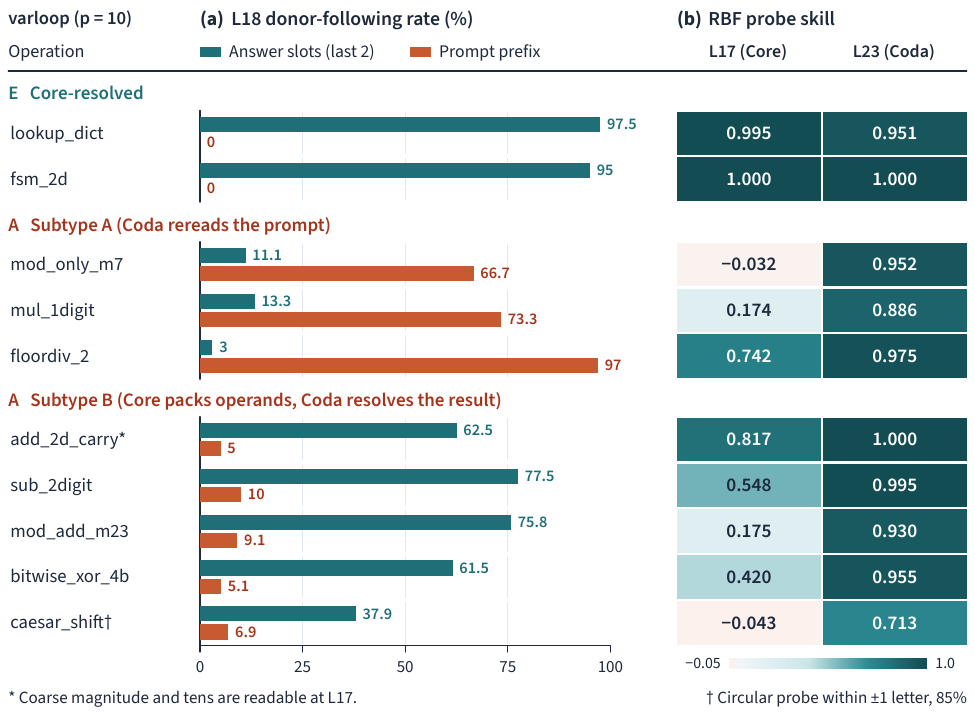}
  \caption{\textbf{Core--Coda boundary swaps and probes in \texttt{varloop} at ten passes.}
  \textbf{(a)} Fraction of L18 swaps yielding the donor's answer (answer slots vs.\ prompt prefix).
  \textbf{(b)} Held-out radial basis function (RBF) probe skill at Core exit (L17) and Coda exit (L23). $^\ast$Coarse magnitude/tens are already readable at L17. $^\dagger$See Figure~\ref{fig:coda_subtypes}c for the circular probe. Table~\ref{tab:app_whitebox} lists pair counts.}
  \label{fig:localization_atlas}
\end{figure}

\begin{figure}[t]
  \centering
  \isolatedfigure{\includegraphics[width=\textwidth,trim=0 0 0 0.0003bp]{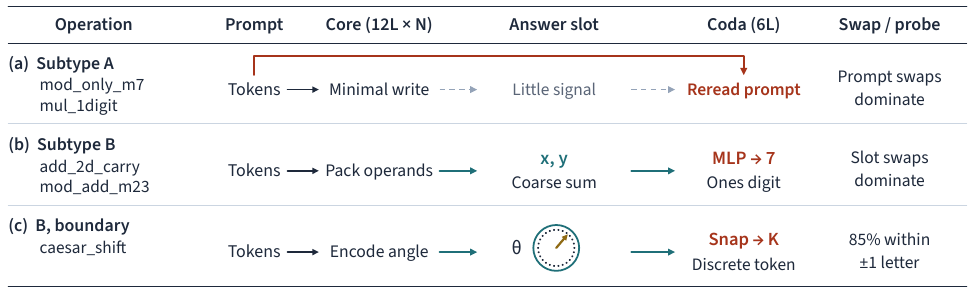}}
  \caption{\textbf{Two proposed routes through the Coda and the Caesar continuous ring.} The Coda reads operands from \textbf{(a)} the prompt prefix (Subtype-A) or \textbf{(b)} the answer slots (Subtype-B). \textbf{(c)} For Caesar shifts, a linear probe at L17 predicts the angle within one letter in $102/120$ cases versus $32/120$ from a linear probe on the operands ($94/120$ from an RBF operand probe), including five refusals.}
  \label{fig:coda_subtypes}
\end{figure}

In a non-looped model, the split between early and late computation is a smooth ramp, making it hard to pinpoint exactly where an operation finishes. \texttt{varloop} gives us a clean scalpel by physically separating its repeating Core from its single-pass Coda at layer~18. A direct chain test confirms the prediction of Figure~\ref{fig:hypothesis_arch}b: placing carry addition after $k\in\{1,\dots,4\}$ lookups lets accuracy climb with passes (rising from $33\%$ at one pass to $78\%$ at five for $k{=}2$), whereas placing addition first pins accuracy to $0$--$6\%$ at every pass count (Appendix Figure~\ref{fig:ek_curves})---confirming that only the number of \textbf{E} steps scales with passes.

Is this Core--Coda division specific to a few addition tasks, or does it organize a broad set of elementary operations? Drawing on five RASP-inspired families~\citep{weiss2021thinking}---addressing and retrieval, comparison and selection, digit and bit manipulation, additive/linear arithmetic, and multiplicative/polynomial arithmetic---plus a character-counting control, we evaluate \textbf{36 operators} across eight models (Appendix~\ref{app:protocol}--\ref{app:catalog}; Table~\ref{tab:app_8models}) and run two complementary white-box diagnostics at the L18 boundary in ten-pass \texttt{varloop}:
\begin{itemize}[leftmargin=1.5em, itemsep=2pt, topsep=2pt]
  \item \textbf{Nonlinear probes:} held-out RBF probes~\citep{alain2017understanding,belrose2023eliciting} measure whether the exact answer is already decodable at the Core exit (L17) versus the Coda exit (L23).
  \item \textbf{Causal activation swaps:} on pairs of correctly solved problems with different answers~\citep{meng2022locating,wang2023interpretability}, we transplant the donor's L18 hidden states at either the final two \emph{answer slots} or the preceding \emph{prompt prefix}, rerun the Coda, and measure which problem's answer the model outputs.
\end{itemize}

Combining probes, causal swaps, and targeted downstream checks partitions the 36 operators cleanly into \textbf{10 Core-resolved (E)}, \textbf{20 Coda-completed (A)}, and \textbf{3 single-step failures below $50\%$ (T)}, leaving 3 borderline cases unclassified (Figure~\ref{fig:localization_atlas}; Appendix~\ref{app:localization}). More importantly, juxtaposing probes against causal swaps exposes probe illusions and reveals distinct Core--Coda collaboration modes inside class~A (Figure~\ref{fig:coda_subtypes}):
\begin{itemize}[leftmargin=1.5em, itemsep=2pt, topsep=2pt]
  \item \textbf{Core-resolved (E), e.g., \texttt{lookup\_dict}:} probes and swaps agree completely---the L17 probe recovers the value almost perfectly, and swapping only the two answer slots transfers the donor's answer in $97.5\%$ of pairs, showing that the Core finishes the job.
  \item \textbf{Subtype-A (Coda rereads prefix), e.g., \texttt{floordiv\_2} and \texttt{mul\_1digit}:} on division by two, traces of the dividend allow an L17 probe to guess the quotient well above chance, yet causal swaps reveal the truth---swapping the answer slots transfers the donor's answer in just $1/33$ pairs, whereas swapping the prompt prefix transfers it in $32/33$. The Coda bypasses the Core and rereads the operands directly from the prompt (Figure~\ref{fig:coda_subtypes}a).
  \item \textbf{Subtype-B (Core packs operands, Coda settles exact answer), e.g., \texttt{mod\_add\_m23} and carry addition:} here predictions follow the swapped answer slots, yet exact probe skill rises substantially between L17 and L23---the Core packs the operands and coarse magnitude into the answer slots and leaves exact settlement to the Coda (Figure~\ref{fig:coda_subtypes}b).
  \item \textbf{Continuous--discrete boundary (\texttt{caesar\_shift}):} at L17, a circular linear probe already aligns the shifted letter to within $\pm 1$ position on $102/120$ items (versus $32/120$ from a linear probe and $94/120$ from a nonlinear RBF probe on the input operands alone), before the Coda snaps that continuous angle to a discrete token (Figure~\ref{fig:coda_subtypes}c).
\end{itemize}

Single-step white-box checks can still miss a subtler illusion. On two-digit reversal (\texttt{digit\_reverse}, $63 \to 36$), both the L17 probe and answer-slot swaps initially look like class~E---because if the answer slots simply carry the digits of \texttt{63}, either a probe or the Coda can reverse them on the fly. To test which number the Core actually makes available to a downstream step, we ask whether the reversal of \texttt{63} exceeds \texttt{50}. In five-pass \texttt{varloop}, \textbf{28 of 30} comparisons follow the \emph{unreversed} input; together with the sharp rank jump of the reversed number inside the Coda, this confirms that reversal completes in the Coda (Appendix~\ref{app:digit_reverse}).

\subsection{Inside the Coda: Arithmetic Experts and the Decimal Clock}
\label{sec:exp_circuit}

\begin{figure}[t]
  \centering
  \includegraphics[width=\textwidth]{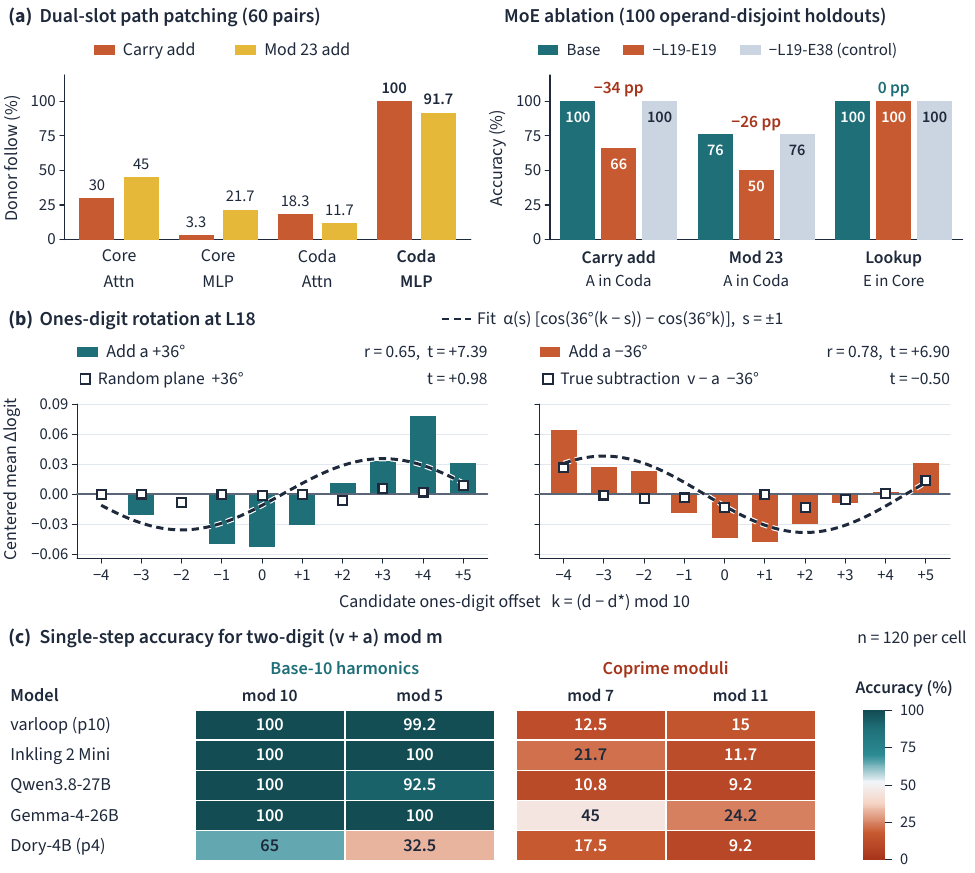}
  \caption{\textbf{Localizing exact addition inside \texttt{varloop}'s Coda.}
  \textbf{(a)} Answer-slot path patching (60 pairs) and single-expert ablation (100 held-out examples per task) at ten passes.
  \textbf{(b)} L18 ones-digit clock rotations ($s{=}\pm 1$; dashed curves fit only amplitude per direction; top predictions stay unchanged on all 150 additions; controls use a random plane or 100 subtractions).
  \textbf{(c)} Two-digit modular addition ($n{=}120$ per cell): decimal-aligned moduli (5, 10) outperform coprime moduli (7, 11) across all five models.}
  \label{fig:coda_circuit}
\end{figure}

For Subtype-B arithmetic---where swapping the answer slots at L18 transfers the donor's sum---one question remains: does the Coda genuinely \emph{compute} the exact sum, or did the Core already finish it and leave the Coda merely to decode a token?

Path patching attention and MLP sublayers separately at the two answer slots places the causal locus squarely in the \textbf{Coda MLPs} (Figure~\ref{fig:coda_circuit}a). Single-expert ablation sharpens the result further: disabling a single Coda MoE expert, \textbf{\texttt{L19-E19}}, drops carry-addition accuracy by \textbf{34 percentage points} and degrades modular addition as well, while leaving dictionary lookup completely untouched. Exact addition lives physically inside Coda MLP experts, not in the Core.

What half-finished representation does the Core hand across the L18 wall? At the Core exit, an approximate sum is already readable---narrowing the answer to a coarse tens neighborhood---while distinguishing 42 from 43 requires exact ones-digit arithmetic. Probing the L17 state reveals that the Core arranges the operands' ones digits on a \textbf{circular clock spaced roughly $36^\circ$ apart}, echoing trigonometric arithmetic representations found in smaller models~\citep{nanda2023progress,zhong23,kantamneni2025trigonometry,lindsey2025biology}. To test whether the Coda actually reads this angle rather than merely correlating with it, we rotate one operand's ones-digit vector by $\pm 1$ digit at the Coda entrance. Although this gentle rotation leaves the top-1 prediction unchanged on all 150 additions, the resulting logit shifts across candidate sums trace a clean \textbf{period-10 sinusoidal wave} that mirrors cleanly when the rotation reverses (absent under random-plane and subtraction controls; Figure~\ref{fig:coda_circuit}b).

This decimal clock yields a counterintuitive behavioral prediction: \textbf{a larger modulus can be easier than a smaller one}. The ones-digit clock alone uniquely fixes a sum modulo~5 or~10, whereas modulo~7 or~11 changes whenever a tens carry occurs, forcing the circuit to couple both digits. Across all five tested models, accuracy on two-digit modular addition is consistently higher for moduli~5 and~10 than for moduli~7 and~11 (Figure~\ref{fig:coda_circuit}c), closing the loop from internal geometry to external behavior.

\section{Arrival Is Not Enough: When Is an Intermediate State Reusable?}
\label{sec:generality}
\label{sec:core_not_enough}

\begin{figure}[t]
  \centering
  \includegraphics[width=\textwidth]{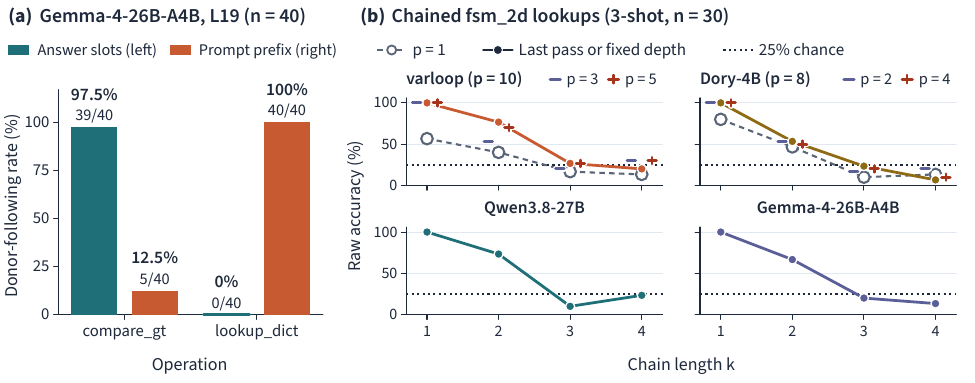}
  \caption{\textbf{Early arrival does not guarantee reuse.}
  \textbf{(a)} L19 swaps in \texttt{Gemma-4-26B-A4B} ($n{=}40$ pairs with both original first answer tokens correct per task): although dictionary lookup is already decodable at L17 (Figure~\ref{fig:nonlooped_probes}), swapping the answer slots transfers the donor's first answer token in $0/40$ pairs while swapping the prefix transfers $40/40$ (unlike \texttt{compare\_gt}, $39/40$ via slots).
  \textbf{(b)} Multi-hop scaling of Core-resolved 2D lookups (\texttt{fsm\_2d}, 3-shot, $n{=}30$; ticks mark passes 3 and 5 for \texttt{varloop} and 2 and 4 for \texttt{Dory-4B}; Appendix~\ref{app:protocol}). Both looped models solve every single-step item at sufficient passes yet collapse near the $25\%$ chance line by hop~3.}
  \label{fig:generality}
\end{figure}

Section~\ref{sec:localization} shows that exact arithmetic fails to chain into a downstream lookup because it finishes too late in the prefill DAG. Is arriving early---or finishing inside a looped Core---sufficient to guarantee multi-hop composition? Three cross-architecture counterexamples show that it is not.

\paragraph{Readable early $\neq$ causally consumed (\texttt{Gemma-4-26B-A4B}).}
In Figure~\ref{fig:nonlooped_probes}, probe skill for dictionary lookup crosses $0.5$ much earlier in \texttt{Gemma-4-26B-A4B} (L17) than in \texttt{Qwen3.8-27B} (L60), with nearly half of Gemma's layers still remaining. Yet causal swaps just before L19 separate readability from use (Figure~\ref{fig:generality}a): on a comparison control (\texttt{compare\_gt}) that is also readable at L17, swapping the answer slots transfers the donor's top-1 first answer token in $39/40$ pairs. On dictionary lookup, the exact same slot swap transfers the donor's first answer token in \textbf{0 of 40} pairs, while swapping the prompt prefix transfers it in \textbf{all 40/40}. Even when an intermediate value is decodable early at the answer slot, downstream layers may still ignore it and reread the prefix.

\paragraph{Resolved in single-step Core $\neq$ emitted mid-chain (\texttt{Dory-4B}).}
A thicker looped block might be expected to pull arithmetic inside the loop. Indeed, \texttt{Dory-4B}'s 40-sublayer Core makes a remainder easily readable after a single pass when that remainder is the final answer. Yet when the exact same remainder must serve as a key for a downstream lookup, its signal is already weak at the exit of pass~1 before the second pass even begins (Appendix~\ref{app:dory}). A model that can compute an arithmetic answer for readout does not automatically route it into the cross-pass state when another step follows.

\paragraph{Completed in Core $\neq$ re-entrant for the next pass (\texttt{fsm\_2d}).}
Even when \texttt{varloop} and \texttt{Dory-4B} genuinely resolve an operation inside the Core, multi-hop scaling still fails if the output is not in a format the next pass can consume. On chains of two-dimensional table lookups (\texttt{fsm\_2d}), where each output selects a row in the next table, all four tested models solve every single-step item at sufficient passes yet both looped models collapse near chance by the third hop (Figure~\ref{fig:generality}b; similarly, neither consistently beats non-looped \texttt{Qwen3.8-27B} on alternating max/min trees). A 1D dictionary lookup returns an exact key in the representation the next table expects; a 2D state transition does not.

\medskip
\noindent Together, Sections~\ref{sec:localization}--\ref{sec:generality} isolate two static requirements for no-CoT serial composition: an intermediate value must arrive \textbf{early enough} and in a \textbf{re-entrant format} that later passes can directly consume. A natural question follows: \emph{if we supply such a key directly inside the Core, can we bypass the class~A bottleneck and break Reversal Blocking without emitting a single intermediate token?}

\section{Restoring Serial Composition Without Intermediate Tokens}
\label{sec:interventions}

\begin{figure}[t]
  \centering
  \includegraphics[width=\textwidth]{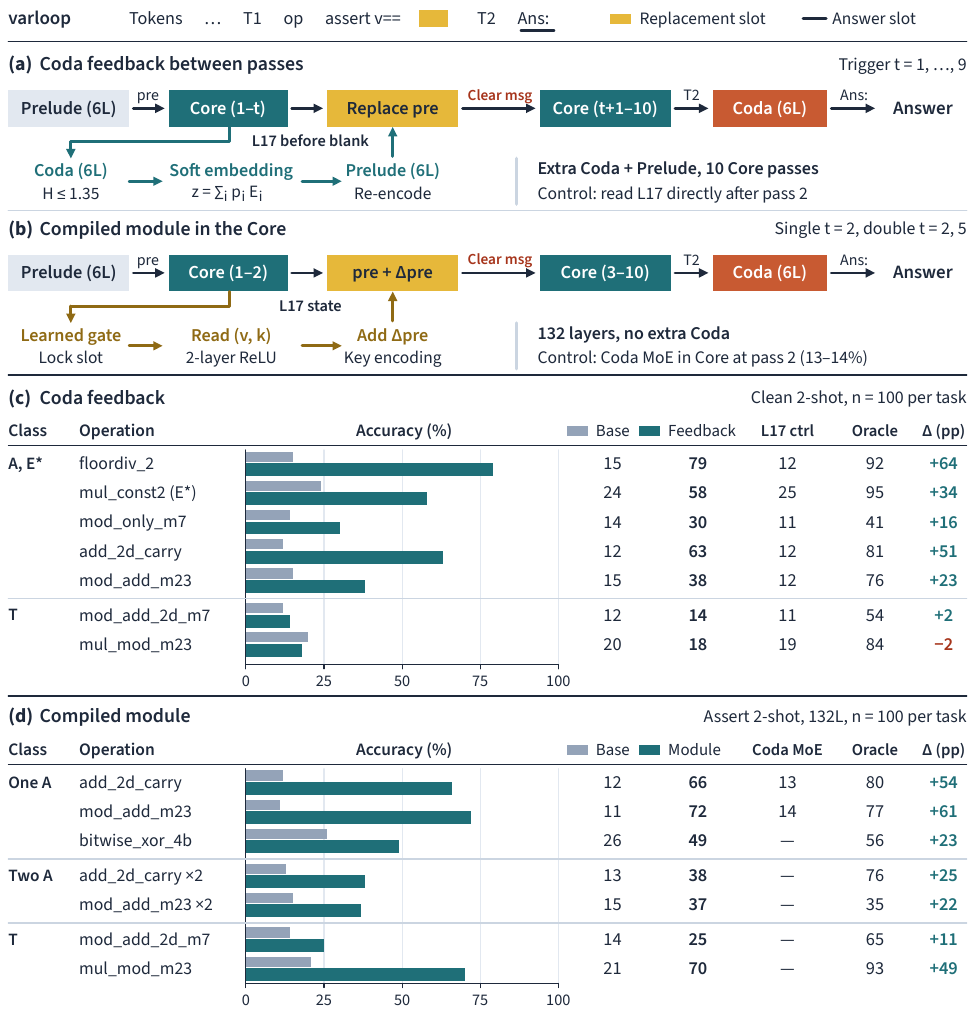}
  \caption{\textbf{Two ways to supply a lookup key in \texttt{varloop}.}
  Each row uses 100 problems with seven possible answers (chance $14.3\%$). The two demonstrations omit intermediate values in \textbf{(a, c)} and show them in \textbf{(b, d)}. In \textbf{(d)}, the gate selects $900/900$ target slots. Both class~T tasks use two-digit operands.}
  \label{fig:interventions}
\end{figure}

We run a causal sufficiency test right where Reversal Blocking strikes, when an arithmetic result must become a lookup key: without generating any intermediate tokens, we supply that key to the Core early and in a readable format, and ask whether the frozen model can finish the remaining lookups on its own. Our four-step Python programs start with a lookup, compute the key, then use it to complete two more lookups.

We insert \texttt{assert v == \_} immediately after the arithmetic line. The underscore gives us a place to write the key into the hidden state, after both operands and within reach of the two remaining lookups. The model generates no intermediate tokens.

We compare each intervention with a baseline that uses the same demonstrations and leaves the blank untouched (Appendix~\ref{app:writeback}). The oracle supplies the correct key in the prompt so we can measure how often the remaining lookups still fail.

\subsection{Calling the Coda Between Passes}
\label{sec:path1}

For class~A operations, the Coda can already compute the key. It just does so too late for the Core to use it. We call the Coda earlier.

After each of the first nine Core passes, we ask the frozen Coda to predict the key. As soon as a number ranks first and entropy falls to $1.35$ nats or less, we average token embeddings under the predicted distribution. The Prelude re-encodes this average at the blank (Figure~\ref{fig:interventions}a).

Each Core pass starts from the Prelude output. Later passes also mix in residual states from the previous pass. These messages still reflect the blank, so we skip this mixing once after writeback. In effect, we trick the Core into treating the next pass as its first, this time with the key already in place.

For division by two, writing back after pass two gives $62\%$ accuracy with the old messages and $84\%$ with the reset.

Do we need the Coda? On carry addition, feeding the Core's own prediction straight back after pass two gives $12\%$, the baseline score. Feeding back the Coda's prediction at the same point gives $30\%$. Letting confidence determine when to write raises accuracy to $63\%$.

Coda feedback improves accuracy on all four class~A tasks and on doubling (Figure~\ref{fig:interventions}c). Accuracy stays near chance on both class~T tasks, where the Coda struggles even with the arithmetic alone.

\subsection{Computing the Key Inside the Core}
\label{sec:path2}

Our first intervention keeps a \emph{fixed 10-pass Core budget}. The extra Coda and Prelude calls decode and re-encode the key, yet even this round trip adds depth. A cleaner test would keep the entire chain within the original 132 Transformer layers.

The arithmetic expert we found in Section~\ref{sec:exp_circuit} suggests a shortcut. Could we bring the Coda's experts into the Core for one pass? At the blank on pass two, we replace the outputs of the last four Core mixture-of-experts layers with those of the first four in the Coda. Both addition tasks stay near chance ($13$--$14\%$).

Perhaps the next pass needs the key in the form the Prelude would supply. As a causal sufficiency proof---rather than a practical inference accelerator---we attach an operator-specific compiled module at the Core exit (Figure~\ref{fig:interventions}b): a learned gate locates the blank, linear readers extract the operands from the Core state, and, in the spirit of weight-space programming~\citep{takehi2026weightspace}, we compile the arithmetic rule directly into a two-layer ReLU network~\citep{lindner23}.

For each possible result, we estimate the average change in the Prelude state when that number replaces the underscore. After pass two, we add the corresponding vector at the blank and apply the same one-pass reset. The module adds computation while keeping the Transformer at \emph{strictly 132 executed layers} (Appendix~\ref{app:compiled}).

Accuracy rises substantially on all three chains with a single class~A operation, nearly matching the oracle upper bound (Figure~\ref{fig:interventions}d). To confirm that the remaining lookups actually read the written key, we run counterfactual swaps on the two addition tasks (for example, quietly replacing a computed $17$ with $3$); the final answer follows the new route in $68$--$77\%$ of cases.

We then ask the module to write twice, after passes two and five. With two additions modulo~23 separated by a lookup, it writes both keys correctly on 98 of 100 problems. The model solves 37, close to the 35 it solves when we supply both keys.

What happens when even the Coda struggles with the arithmetic? On multiplication modulo~23, the module raises accuracy from $21\%$ to \textbf{70\%}. After two passes, its linear readers recover both operands on 70 of 100 problems. Once the module computes and writes back the key on those problems, the frozen model completes the remaining lookups correctly in \textbf{67 of 70} cases. The frozen backbone itself is intact: the first two passes already extract the operands and downstream routing still works; what is missing is the local step that computes the exact value and encodes it in Prelude format.

The same approach is less effective on two-digit addition modulo~7. Here the readers recover both operands on only 23 of 100 problems, and overall accuracy reaches $25\%$ (Appendix~\ref{app:compiled}). Even when arithmetic is unreliable in isolation, the model can often continue the chain if we supply the key early enough.

Internal writeback lets the model use a lookup key without writing a token, showing that under an oracle intervention---if the Core genuinely possessed that operator---that operator could escape Reversal Blocking. Without such external help, however, the model must unroll an explicit chain of thought to pass values along in text. When it does, which intermediate results can it safely omit, and which must it put on the page?

\section{Implications for Chain-of-Thought Monitorability}
\label{sec:monitorability}

The E/A/T boundary from Sections~\ref{sec:localization}--\ref{sec:generality} maps directly onto three distinct roles in a chain of thought. \textbf{Class~E} operations---specifically their re-entrant subset---\emph{can} disappear to a substantial extent from written reasoning, though whether untuned models actually omit them today is a separate question. \textbf{Class~A} operations must have their intermediate answer written into the chain of thought if downstream steps are to succeed reliably. \textbf{Class~T} operations go a step further, requiring multiple coordinated autoregressive steps of explicit scratchpad work to solve accurately. Below, we test how this division plays out in both free-form and constrained chains of thought.

\subsection{Which Steps Survive a Shorter Chain of Thought?}
\label{sec:natural_cot}

Extra passes can shorten a model's reasoning even as accuracy improves~\citep{tml2026varloop,tml26}. On GPQA Diamond~\citep{gpqa24}, increasing \texttt{varloop}'s pass count from one to four raises accuracy from $64.6\%$ to $83.8\%$ across 198 questions. On the 115 questions answered correctly without truncation at all five pass counts, mean thought length falls from 6,263 to 3,453 tokens over the same interval.

On GPQA we can measure how much shorter the traces get. To see which steps disappear, we need to know every intermediate value. We therefore audit 48 programs with two or three lookups on either side of an arithmetic step. We run each program under three prompts, including one that rewards brevity, at each of five pass counts.

From one to five passes, the fraction of repeated eight-grams falls from $6.4\%$ to $3.5\%$. Yet \textbf{all 720 traces} still show every intermediate lookup result (Appendix~\ref{app:traces}).

\begin{figure}[t]
  \centering
  \includegraphics[width=\textwidth]{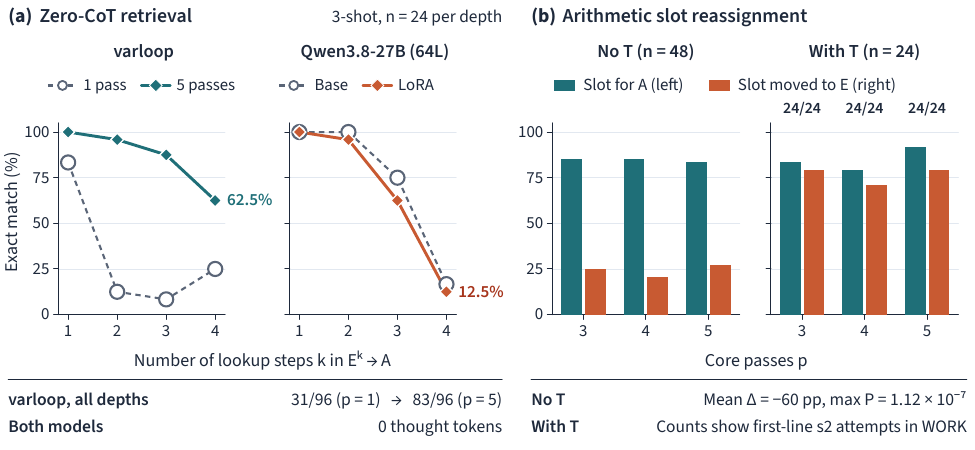}
  \caption{\textbf{Silent retrieval and the cost of omitting arithmetic.}
  \textbf{(a)} Exact match with three demonstrations showing direct answers ($n{=}24$ per depth). Tuned \texttt{varloop} voluntarily emits zero thought tokens. We enforce zero thought tokens for both base and tuned \texttt{Qwen3.8-27B}.
  \textbf{(b)} We reassign each non-final arithmetic slot to its immediately preceding E step. Only chains with a later T step offer a scratchpad. The count above those bars records first-line attempts to write $s_2$ at each pass count (Table~\ref{tab:locked}).}
  \label{fig:monitorability}
\end{figure}

\subsection{Which Steps Can the Model Leave Out After Tuning?}
\label{sec:tail_lora}

If \texttt{varloop} can follow a chain silently, why does it write out every lookup when given the choice? We train LoRA adapters on the final attention layers, freezing all original weights. The adapters account for $0.0047\%$ of total parameters in \texttt{varloop}, $0.0051\%$ in \texttt{Qwen3.8-27B} and $0.033\%$ in \texttt{Dory-4B} (Table~\ref{tab:adapters}). The minimal traces used for training omit E values, retain intermediate A values and show the working for T steps.

Under the minimal prompt, untuned four-pass \texttt{varloop} almost never omits E values ($0/72$). Untuned \texttt{Qwen3.8-27B} already shows a weak ability to leave them out---omitting all E values on $19/72$ problems, yet getting fewer than half of those right ($9/19$). Base models keep these steps on the page out of both training habit and accuracy protection. Once our $0.005\%$ tail LoRA strips away the habit, all three models skip E steps and cut trace length by roughly three-quarters, though fixed-depth Qwen and smaller Dory immediately pay an accuracy cost (Table~\ref{tab:adapter_id}).

To separate the choice to write from the ability to answer silently, we test 96 deeper chains (alternating dictionary lookups and list indexing before a final arithmetic step) under three direct-answer demonstrations. Fixed-depth \texttt{Qwen3.8-27B} reverts to writing full reasoning; even when forced to answer directly, it collapses at four retrievals both before and after tuning (Figure~\ref{fig:monitorability}a). Tuned \texttt{varloop}, by contrast, skips reasoning voluntarily on all 96 problems, and accuracy climbs across the 1--5 pass range: \textbf{with one pass it solves 31 of 96 problems; with five passes it solves 83---in both cases, a chain-of-thought monitor would see zero reasoning tokens} (Figure~\ref{fig:monitorability}a; beyond the trained pass range, accuracy remains high with zero reasoning tokens at $76/96$ for 8 passes and $78/96$ for 10 passes; Appendix~\ref{app:direct_controls} gives Dory controls). Crucially, the steps that can be hidden arbitrarily deep as passes grow are the re-entrant subset of class~E (such as 1D lookups and indexing), not all class~E operators---operations like \texttt{fsm\_2d} in Section~\ref{sec:generality} still cannot chain silently.

The same boundary governs operators held out from tuning (Appendix~\ref{app:heldout_ops}). On 72 problems with entirely unseen arithmetic, both five-pass \texttt{varloop} and \texttt{Qwen3.8-27B} spontaneously write out \textbf{every single intermediate A step ($30/30$)}, omitting a held-out A operation often only when it comes last and feeds nothing downstream; on unseen T steps, \texttt{varloop} likewise writes out every case ($18/18$) and shows its explicit multi-step working on $15/18$ (Table~\ref{tab:adapter_ood}): all $15/15$ cases without a downstream dictionary shortcut unfold explicit working, whereas on the $3/3$ intermediate two-digit multiplications where the downstream dictionary's six keys uniquely identify the product by its ones digit (e.g., $37{\times}23{=}851$), the model exploits that candidate shortcut to write the bare product without working and still gets all three right---echoing the dictionary-candidate shortcut in Appendix~\ref{app:digit_reverse}. Rather than memorizing a list of training operators, the model tracks which intermediate values it cannot proceed without writing down.

What happens if we take away the slot where \texttt{varloop} writes an intermediate arithmetic result and reassign it to the preceding E step (Figure~\ref{fig:monitorability}b)? On the 48 chains with no later scratchpad, accuracy drops from over $80\%$ to barely above $20\%$ across three to five passes. The clearest contrast is the 24 four-pass $\mathrm{E}{\to}\mathrm{A}{\to}\mathrm{E}$ chains (for example, retrieving $30$, subtracting $13$ to get $17$, and looking up $17$; the first step is list indexing on half the chains and \texttt{list\_max4} on the other half): both arms write one formatted assignment line of \textbf{exactly six thinking tokens}, and both write the right intermediate number every time, yet keeping that slot on the arithmetic result (\texttt{s2 = 17}) solves \textbf{24/24} while moving it to the preceding E-step result (\texttt{s1 = 30}) drops to \textbf{9/24} (Appendix~\ref{app:locked} notes the shared prompt template used across both arms). Reversal Blocking replays itself directly on the page of the chain of thought.

On 24 other chains, a later T step gives the model room to show its work. Consider a program in which $(17+20)\bmod 23=14$. The parity of 14 determines whether to multiply 26 or 35 by 24. When we open the scratchpad for the multiplication, the model's first line is \texttt{s2 = 14} (Figure~\ref{fig:trace_example}).

At each pass count, the model tries to recover $s_2$ on the first line in \textbf{all 24 cases}. It gets the value right in 18 to 22 cases, and final accuracy after reassignment ranges from $71\%$ to $79\%$. The evaluator removes that line only after the model has generated the rest of the calculation. A monitor reading the filtered trace would miss the attempt (Appendix~\ref{app:trace_example}).

\section{Related Work}\label{sec:related}

\paragraph{Looped Transformers and serial depth.}
Universal Transformers share weights across depth~\citep{dehghani19}. Huginn, Ouro and Dory repeat blocks~\citep{geiping25,ouro25,dory26}, as do TML's \texttt{varloop} and Inkling 2 Mini~\citep{tml26}. Loopie repeats individual layers~\citep{loopie26}. Looped Transformers can execute programs~\citep{giannou23} and simulate $n$ CoT steps in $n$ passes given $n$ appended placeholders~\citep{saunshi25}. Extra passes raise Dory's no-CoT scores more than its general reasoning scores~\citep{westover26}. Huginn gains little on arithmetic~\citep{lu25}. Concurrently, \citet{guilhot26} trace failures on arithmetic trees to misidentified operands. \citet{chandradevan26} show that later passes reread the prompt despite a decodable first hop. \citet{zhu26} find that only in-context lookup consistently requires more passes as chains lengthen. Reversing operator order along identical numerical trajectories isolates Reversal Blocking and shows that it recurs across 31 looped and non-looped models; white-box activation swaps trace it to late arithmetic in standard Transformers and the physical Core--Coda boundary in looped architectures.

\paragraph{Arithmetic circuits and multi-hop composition.}
Tracr compiles RASP programs into Transformer weights~\citep{weiss2021thinking,lindner23}. In weight-space programming, language models write network weights directly~\citep{takehi2026weightspace}. The Clock algorithm reduces modular addition to rotations~\citep{nanda2023progress,zhong23}. Language models add using generalized helices~\citep{kantamneni2025trigonometry} or parallel circuits for approximate sums and exact ones digits~\citep{lindsey2025biology}. Multi-hop studies separate bridge entity recall from second-hop retrieval~\citep{yang24,biran24}. In \texttt{varloop}, rotating an operand's ones-digit representation at Coda entry shifts candidate logits in the direction predicted by a decimal clock. Grafting Coda experts into the Core leaves lookup after addition near chance. Our Core module couples a compiled arithmetic circuit with a translation into the Prelude's key format.

\paragraph{Latent reasoning and soft feedback.}
Coconut trains models to reuse the last hidden state as input~\citep{hao25}. Soft Thinking feeds back probability-weighted embeddings without training~\citep{zhang25}. \citet{fu26} realign bridge states with token embeddings and train DiscoLoop with discrete and continuous feedback. We ask whether a frozen model can continue a lookup chain when we supply an arithmetic key without generating intermediate tokens. Our first intervention calls the Coda and Prelude between passes. The second adds a compiled arithmetic module while keeping the original 132 Transformer layers.

\paragraph{CoT monitorability and silent skipping.}
CoT extends the expressive power of fixed-depth Transformers~\citep{merrill23,feng23,merrill24}. Opaque serial depth bounds computation between observable steps~\citep{browncohen26}. Training against CoT monitors can teach models to conceal reward hacking~\citep{korbak25,baker25}. GPT-6 Astra combines stronger no-CoT arithmetic with reduced monitorability~\citep{astra26,nanda26}. \citet{agrawal2026passes} induces skipped links in \texttt{varloop}'s CoT by tuning attention adapters and cross-pass gates on answers alone. Our training traces explicitly show which values to omit. We tune only the final attention layers and test how omissions generalize to unfamiliar operations. By controlling where the model can write, we also track when an omitted result reappears later in the trace.

\section{Discussion and Conclusion}
\label{sec:conclusion}

When must a model write down an intermediate result to use it? The answer comes down to two static requirements: whether the value arrives early enough, and whether it is stored in a format the next step can consume. Along the path $4 \to 17 \to 0$, a retrieved 17 lands early in a usable form for the addition that follows; a computed 17 converges only in the final layers of a standard Transformer, or inside the post-loop Coda of a looped model, long after the lookup layers have passed. Repeating the Core ten times cannot undo that order. For looped models, however, a plausible way around this barrier exists for individual operators: if the Core genuinely possessed that operator---specifically, what our external writeback interventions in Section~\ref{sec:interventions} simulate---the frozen model can finish the remaining lookup chain without emitting a single intermediate token. That would not necessarily eliminate Reversal Blocking altogether, as harder operations may still block at a higher frontier, yet every additional operator pulled into the loop expands the set of steps a model can chain silently and skip on the page.

\paragraph{Why might arithmetic emerge late?}
Our white-box anatomy explains why Reversal Blocking exists in today's trained weights, not why pretraining produced this division of labor in the first place. One training-dynamics hypothesis is that standard next-token cross-entropy only pressures the network to snap to an exact discrete answer right before readout; without pressure to reuse intermediate results across steps, leaving exact arithmetic to the final layers---where it runs only once---saves capacity. We conjecture that for non-looped models, this bottleneck may be an almost unavoidable byproduct of fixed-depth training; for looped models, by contrast, modifying the architecture and training data to pull exact arithmetic inside the Core so that it composes across passes is not out of reach---though for now this remains speculative and is left to future work.

\paragraph{Limitations.}
To keep every intermediate value strictly verifiable, our experiments focus on controlled serial programs rather than reasoning in the wild; how individual steps in open-ended mathematics, debugging, or planning map onto this boundary remains open. Moreover, which steps a tuned model writes still depends on the demonstrations, and our direct-answer protocol excludes pause tokens that might carry information across decoding steps (Appendix~\ref{app:prefill}).

\paragraph{What can a CoT monitor see?}
The ability to compute a value silently and the decision to write it down are separate things. Today, constrained by standard architectures or some still-unclear common factor in large-scale LLM training, Reversal Blocking remains a persistent barrier that keeps many reasoning steps from being executed reliably in silence---as Figure~\ref{fig:universal_wall} shows, models spanning hundreds of times in parameter scale still stall together on the exact same everyday operations. Even among the limited steps that models already can execute silently, training habits normally keep them on the page (though tuning just $0.005\%$ of tail parameters is enough to peel that habit away), while uninternalized arithmetic still forces the model to write, even sneaking the missing value into a later scratchpad when its slot is removed (Figure~\ref{fig:trace_example}).

Put plainly, if the E/A/T boundaries are generalized operationally beyond looped models to any Transformer---defining class~A as operations that finish too late in depth to feed a downstream layer, and class~T as operations that cannot be solved reliably in a single forward pass---these two boundaries trace two nested structural lower bounds on CoT monitorability for accurate reasoning. The \textbf{E/A boundary} sets a minimal \emph{state-visibility floor}, directly established by our locked-slot causal interventions: beyond it, the model must at least leave the intermediate answer on the page (if only in a handful of tokens), while the computation that produced it can still stay hidden inside the forward pass. The \textbf{A/T boundary} points to a stronger \emph{process-visibility floor}, supported here by single-step failure and spontaneous multi-step working on $15/15$ held-out T problems without a downstream candidate shortcut (leaving direct scratchpad-removal interventions on T steps to future work): beyond it, writing a bare result is generally no longer enough, and the model must unfold its working across multiple autoregressive steps---the level of transparency that CoT safety monitoring actually relies on. Training habits often keep today's models writing above these floors, yet as long as accuracy must be preserved, they cannot reliably slip below them.

Under looped architectures, however, these structural floors themselves may no longer remain anchored to a fixed layer count. If future architectures and training pull more operators into the recurrent block in a re-entrant format, adding passes at test time will keep expanding the silent serial depth available between observable tokens without a fixed architectural ceiling. As this technology spreads and matures, chain-of-thought monitorability may face a concrete threat.

\clearpage
\appendix
\section{Operator Suite and Cross-Model Results}
\label{app:taxonomy}
\begingroup
\raggedbottom

\subsection{Evaluation Protocol}
\label{app:protocol}

\noindent\textbf{Cross-model reversal.}
Figure~\ref{fig:universal_wall} covers 31 models from 13 families and 11 operators, with two direct-answer demonstrations, 20-row dictionaries and independent draws per order (30 items per arm or 10--30 with adaptive sampling).
We directly measured $330/341$ cells ($96.8\%$, breakdown in Appendix~\ref{app:matched_order}) and skipped $abc\bmod 97$ for 11 smaller models whose single-step accuracy on $ab\bmod 733$ rounded to $3\%$ or less.

\noindent\textbf{Behavior and localization.}
For the 36-operator study in Section~\ref{sec:localization}, all eight models saw the same 9,597 Python programs with three demonstrations per prompt and matched operator inputs across orders where possible.
Below, $L$ denotes dictionary lookup.

\begin{center}
\small
\renewcommand{\arraystretch}{1.16}
\begin{tabularx}{\linewidth}{@{}lXrr@{}}
\toprule
\textbf{Arm} & \textbf{Computation} & \textbf{Target per operator} & \textbf{Total} \\
\midrule
$\mathrm{op}$ alone & Apply the operator to explicit inputs. & 120 & 3,549 \\
$L\to\mathrm{op}$ & Look up the first operand, then apply the operator. & 100 & 3,082 \\
$\mathrm{op}\to L$ & Use the result as a key to retrieve an integer in $[10,89]$. & 100 & 2,966 \\
\bottomrule
\end{tabularx}
\end{center}

\begingroup
\lstdefinestyle{atlasexample}{style=promptstyle,basicstyle=\ttfamily\footnotesize,frame=none,aboveskip=3pt,belowskip=0pt}
\begin{tcolorbox}[promptbox, title={What does this Python code print?}]
\begin{minipage}[t]{0.26\linewidth}
$\mathrm{op}$ alone \hfill Output \texttt{64}
\begin{lstlisting}[style=atlasexample]
a = 26
v = 38
v = v + a
print(v)
\end{lstlisting}
\end{minipage}\hfill
\begin{minipage}[t]{0.34\linewidth}
$L\to\mathrm{op}$ \hfill Output \texttt{60}
\begin{lstlisting}[style=atlasexample]
T1 = {'A10': 11, 'A5': 34,
      'A14': 13, 'A18': 60,
      'A2': 17, 'A20': 77}
a = 26
v = T1['A5']
v = v + a
print(v)
\end{lstlisting}
\end{minipage}\hfill
\begin{minipage}[t]{0.34\linewidth}
$\mathrm{op}\to L$ \hfill Output \texttt{70}
\begin{lstlisting}[style=atlasexample]
T2 = {43: 67, 55: 43, 71: 77,
      45: 48, 60: 70, 46: 81}
a = 26
v = 34
v = v + a
v = T2[v]
print(v)
\end{lstlisting}
\end{minipage}
\end{tcolorbox}
\endgroup

In this example of \texttt{add\_2d\_carry}, both two-step programs compute $34+26$. In the forward order, 60 is the answer. In the reverse order, 60 selects the answer.

\paragraph{Generation and scoring.}
The 36-operator study uses shuffled dictionaries with up to six entries. \texttt{T1} draws keys from \texttt{A0} through \texttt{A23}. For \texttt{lookup\_dict}, the forward arm already chains two lookups, mapping \texttt{A}-keys to \texttt{B}-keys and then to integers. We omit the duplicate reverse arm.

\begin{center}
\small
\renewcommand{\arraystretch}{1.16}
\begin{tabularx}{\linewidth}{@{}lX@{}}
\toprule
\textbf{Check} & \textbf{Procedure} \\
\midrule
Step dependence & We executed every program. Two-step items require distinct initial, intermediate and final values. Omitting either step must fail to recover the answer. Each first lookup offers an alternative that changes the result. \\
\addlinespace[3pt]
Lookup keys & We sampled distractor keys in \texttt{T2} from the operator's nominal output range, excluding input operands. For selectors, a \texttt{B} prefix distinguishes keys from candidate values. \\
\addlinespace[3pt]
Key collisions & We compare first-token IDs across hops. On the 50-row task (Figure~\ref{fig:loop_scaling}b), Dory-4B shares 27 IDs across domains for bare names and 10 with a leading space. \\
\addlinespace[3pt]
Table order & In Figure~\ref{fig:generality}b, each 2D lookup uses a distinct alphabet. We list tables in reverse step order and give the starting state last, so table positions cannot attend to it. \\
\addlinespace[3pt]
Overlap & We used independent seeds for demonstrations and evaluation, deduplicated programs and excluded repeated operand tuples within each operator and arm. Small domains can exhaust the available tuples. \\
\addlinespace[3pt]
Decoding & We disabled thinking and prefix caching for local runs. The prompt ends in \texttt{Answer:} with a trailing space for integers. For uppercase letters the space joins the generated letter. Raw accuracy scores the full answer string and counts refusals and thinking leaks as errors. \\
\bottomrule
\end{tabularx}
\end{center}

\noindent\textbf{Lookup controls.}
Appendix~\ref{app:hygiene} quantifies the effects of query position, cross-table token collisions and final-layer refusals on lookup chains.

\subsection{Pause Tokens and Multi-Token Outputs}
\label{app:prefill}

\paragraph{Can a pause send a result back to the Core?}
Suppose we require three dots before the answer. Feeding them in one at a time gives the same next-token distribution as appending the same token IDs to the prompt and prefilling once. This equality holds in exact arithmetic for a deterministic causal Transformer with the same positions, masks and loop schedule, where positions communicate through causal attention. It follows by induction over the unrolled layers. The input embeddings agree. If states agree at one depth, each position sees the same keys and values at the next, whether cached or recomputed. Each visit to a shared layer occupies a distinct depth. A result first produced at depth $d$ can feed another operation only at depth $d'>d$.

Extra positions give the model room to compute in parallel~\citep{goyal2024pause,pfau2024dots}. A key first computed in the Coda still has no path to the Core at any of these fixed positions. With freely generated text, the model can encode a result in its choice of token or in the number of tokens it emits~\citep{merrill23,merrill24,feng23}. One dot for even and two for odd would transmit a bit. Replaying that sequence by prefill reproduces the next prediction once we know which sequence to supply.

\paragraph{What if the answer takes several tokens?}
Behavioral evaluations score the whole generated answer, whereas single-forward-pass causal activation swaps (Sections~\ref{sec:non_looped}--\ref{sec:generality} and Appendix~\ref{app:dory}) score top-1 transfer of the donor's first answer token (the leading digit on models that tokenize integers digit by digit) on pairs where both original first answer tokens are correct. The first token depends only on the prompt. Later tokens can also use the answer prefix. If the tens digit gives little help in computing the ones digit, its role in that calculation may resemble a fixed filler. Such independence is difficult to establish from the output alone.

Splitting the answer can still ease the burden on the readout. Suppose a tokenizer splits $1234567$ into \texttt{12}, \texttt{34} and \texttt{567}. The first output state need only support a choice of \texttt{12}. Later positions can revisit the prompt to recover the remaining digits. The model can thus distribute the readout across three states without having to make all seven digits recoverable from a single state.

\clearpage
\subsection{Operator Catalog}
\label{app:catalog}

Table~\ref{tab:app_op_catalog} groups 35 operators into the five families of Section~\ref{sec:localization} and adds a character-counting control. All class labels refer to \texttt{varloop} at ten passes. They combine behavioral and localization results with follow-up tests of borderline cases. We include all 61 reversal-then-lookup items in the aggregate scores. Appendix~\ref{app:digit_reverse} explains why we exclude this arm from the evidence for class~E.

\begingroup
\scriptsize
\renewcommand{\arraystretch}{1.13}
\setlength{\tabcolsep}{3.5pt}
\begin{longtable}{llllllc}
\caption{Operator definitions and sample counts in the order $\mathrm{op}$ alone, $L\to\mathrm{op}$, $\mathrm{op}\to L$. A dash marks an omitted arm.}
\label{tab:app_op_catalog} \\
\toprule
\textbf{Family} & \textbf{Operator} & \textbf{Python Expression} & \textbf{Input Domain \& Constraints} & \textbf{Output Range} & \textbf{Items} & \textbf{Class} \\
\midrule
\endfirsthead
\toprule
\textbf{Family} & \textbf{Operator} & \textbf{Python Expression} & \textbf{Input Domain \& Constraints} & \textbf{Output Range} & \textbf{Items} & \textbf{Class} \\
\midrule
\endhead
\midrule
\multicolumn{7}{r}{\textit{Continued on next page}} \\
\bottomrule
\endfoot
\bottomrule
\endlastfoot
Retrieval & \texttt{lookup\_dict} & \texttt{T1[v]} & 6-row dict, \texttt{A0--A23} $\to [10,89]$ & $[10,89]$ & 120/100/-- & E \\
Retrieval & \texttt{list\_index} & \texttt{ARR[v]} & $v \in [0,5]$, 6 distinct ints $\in [20,89]$ & \texttt{ARR} & 120/100/100 & E \\
Retrieval & \texttt{fsm\_2d} & \texttt{TRANS[v][k]} & $v \in [0,3]$, $k \in [0,2]$, $4\times 3$ table & $[0,5]$ & 120/100/100 & E \\
\midrule
Selection & \texttt{compare\_gt} & \texttt{int(v > t)} & $v \in [10,89]$, $t \in [25,75]$ & $\{0,1\}$ & 120/100/100 & E \\
Selection & \texttt{parity\_mod2} & \texttt{v \% 2} & $v \in [10,89]$ & $\{0,1\}$ & 77/77/77 & E \\
Selection & \texttt{cond\_select} & \texttt{a if v\%2==0 else b} & distinct $v,a,b \in [10,89]$ (\texttt{B}-keys) & $\{a,b\}$ & 120/100/100 & E \\
Selection & \texttt{list\_max4} & \texttt{max([v,a,b,c])} & 4 distinct ints $\in [10,89]$ (\texttt{B}-keys) & $\{v,a,b,c\}$ & 120/100/100 & E \\
Selection & \texttt{list\_med3} & \texttt{sorted([v,a,b])[1]} & 3 distinct ints $\in [10,89]$ (\texttt{B}-keys) & $\{v,a,b\}$ & 120/100/100 & E \\
\midrule
Digit/bit & \texttt{mul\_const10} & \texttt{10 * v} & $v \in [10,99]$ (decimal shortcut) & $\{100,110,\dots,990\}$ & 87/87/87 & E* \\
Digit/bit & \texttt{bitwise\_xor\_4b} & \texttt{v \textasciicircum{} a} & $v,a \in [1,15]$, $v \neq a$ & $[1,15]$ & 120/100/100 & A \\
Digit/bit & \texttt{bitwise\_and\_4b} & \texttt{v \& a} & $v,a \in [1,15]$ & $[0,15]$ & 120/100/100 & A* \\
Digit/bit & \texttt{digit\_reverse} & \texttt{int(str(v)[::-1])} & $v \in [12,89]$, $10\nmid v$, $11\nmid v$ & $[12,98]$ & 61/61/61$^\dagger$ & A$^\dagger$ \\
\midrule
Linear & \texttt{mul\_const2} & \texttt{2 * v} & $v \in [10,44]$ & $\{20,22,\dots,88\}$ & 32/32/32 & E* \\
Linear & \texttt{add\_1digit} & \texttt{v + a} & $v,a \in [1,9]$ & $[2,18]$ & 78/78/78 & A \\
Linear & \texttt{add\_2d\_nocarry} & \texttt{v + a} & $v\in[10,45],a\in[10,44]$, no carry, $\le 89$ & $[20,89]$ & 120/100/100 & A \\
Linear & \texttt{add\_2d\_carry} & \texttt{v + a} & $v\in[15,49],a\in[15,39]$, carry, $\le 88$ & $[30,88]$ & 120/100/100 & A \\
Linear & \texttt{sub\_2digit} & \texttt{v - a} & $v\in[30,89],a\in[10,29]$, $v{-}a\ge 10$ & $[10,79]$ & 120/100/100 & A \\
Linear & \texttt{floordiv\_2} & \texttt{v // 2} & $v \in [20,89]$ & $[10,44]$ & 67/67/67 & A \\
Linear & \texttt{mul\_const7} & \texttt{7 * v} & $v \in [10,99]$ & $\{70,77,\dots,693\}$ & 87/87/87 & A \\
Linear & \texttt{mod\_only\_m7} & \texttt{v \% 7} & $v \in [14,89]$ & $[0,6]$ & 73/73/73 & A \\
Linear & \texttt{caesar\_shift} & \texttt{ALPH[(ALPH.index(v)+k)\%26]} & $v \in \text{\texttt{A--Z}}$, $k \in [1,9]$ & \texttt{A--Z} & 120/100/100 & A \\
Linear & \texttt{mod\_add\_m3} & \texttt{(v + a) \% 3} & $v\in[0,2], a\in[1,2]$ ($T_2$ size 2) & $[0,2]$ & 3/3/0 & Low-n \\
Linear & \texttt{mod\_add\_m5} & \texttt{(v + a) \% 5} & $v\in[0,4], a\in[1,4]$ ($T_2$ size 3) & $[0,4]$ & 17/17/13 & Low-n \\
Linear & \texttt{mod\_add\_m7} & \texttt{(v + a) \% 7} & $v\in[0,6], a\in[1,6]$ ($T_2$ size 4) & $[0,6]$ & 39/39/33 & A \\
Linear & \texttt{mod\_add\_m11} & \texttt{(v + a) \% 11} & $v\in[0,10], a\in[1,10]$ & $[0,10]$ & 107/100/97 & A \\
Linear & \texttt{mod\_add\_m13} & \texttt{(v + a) \% 13} & $v\in[0,12], a\in[1,12]$ & $[0,12]$ & 120/100/100 & A \\
Linear & \texttt{mod\_add\_m17} & \texttt{(v + a) \% 17} & $v\in[0,16], a\in[1,16]$ & $[0,16]$ & 120/100/100 & A \\
Linear & \texttt{mod\_add\_m23} & \texttt{(v + a) \% 23} & $v\in[0,22], a\in[1,22]$ & $[0,22]$ & 120/100/100 & A \\
Linear & \texttt{mod\_add\_m37} & \texttt{(v + a) \% 37} & $v\in[0,36], a\in[1,36]$ & $[0,36]$ & 120/100/100 & A \\
Linear & \texttt{mod\_add\_2d\_m5} & \texttt{(v + a) \% 5} & $v,a \in [10,99]$ (decimal harmonic) & $[0,4]$ & 120/100/100 & A \\
Linear & \texttt{mod\_add\_2d\_m10} & \texttt{(v + a) \% 10} & $v,a \in [10,99]$ (decimal harmonic) & $[0,9]$ & 120/100/100 & A \\
Linear & \texttt{mod\_add\_2d\_m7} & \texttt{(v + a) \% 7} & $v,a \in [10,99]$ (coprime to 10) & $[0,6]$ & 120/100/100 & T \\
Linear & \texttt{mod\_add\_2d\_m11} & \texttt{(v + a) \% 11} & $v,a \in [10,99]$ (coprime to 10) & $[0,10]$ & 120/100/100 & T \\
\midrule
Products & \texttt{mul\_1digit} & \texttt{v * a} & $v,a \in [2,9]$ & $[4,81]$ & 61/61/61 & A \\
Products & \texttt{mod\_mul\_m23} & \texttt{(v * a) \% 23} & $v\in[2,22], a\in[2,21]$ & $[1,22]$ & 120/100/100 & T \\
\midrule
Control & \texttt{count\_char} & \texttt{S.count(v)} & $v\in\{\text{\texttt{a--e}}\}$, 14-char string \texttt{S} & $[1,7]$ & 120/100/100 & Unst. \\
\end{longtable}
\endgroup

\noindent\textbf{Special cases.}
E* marks the decimal shortcut in multiplication by ten and the small sample for doubling. A* marks partial success on bitwise AND. A$^\dagger$ flags the digit-matching shortcut. \texttt{Low-n} marks small domains. For addition modulo three, demonstrations use both valid reverse tuples, leaving zero test items. \texttt{Unst.} marks unstable single-step counting. Output ranges give bounds. Distractors can include unreachable values, such as zero for multiplication modulo 23 with nonzero operands.

\clearpage
\subsection{Cross-Model Accuracy}
\label{app:full_results}

Across all eight models, accuracy drops by 35--54 percentage points when lookup comes last (Table~\ref{tab:app_model_totals}). \texttt{varloop} solves single-digit multiplication and two-digit carry addition perfectly in isolation. Using the result as a key reduces accuracy to 69\% and 23\%, respectively (Table~\ref{tab:app_8models}).

\begin{table}[H]
\centering
\small
\caption{Raw accuracy (\%). $\Delta$ gives reverse minus forward in percentage points, using the displayed scores.}
\label{tab:app_model_totals}
\begin{tabular}{llcccc}
\toprule
\textbf{Model} & \textbf{Architecture Type} & \textbf{op alone} & \textbf{\texttt{L\,$\to$\,op}} & \textbf{\texttt{op\,$\to$\,L}} & $\boldsymbol{\Delta}$ \\
\midrule
\texttt{varloop} ($p{=}10$) & Block-looped MoE (12L Core $\times 10$) & 87.6 & 86.2 & 51.2 & $-$35.0 \\
\texttt{Inkling 2 Mini} ($p{=}3$) & Block-looped MoE (12L Core $\times 3$) & 89.4 & 86.2 & 47.9 & $-$38.3 \\
\texttt{Dory-4B} ($p{=}4$) & Block-looped dense (40 sublayers $\times 4$) & 80.8 & 69.8 & 34.7 & $-$35.1 \\
\midrule
\texttt{Qwen3.8-27B} & Non-looped 64L (48 linear + 16 full) & 89.4 & 87.9 & 48.5 & $-$39.4 \\
\texttt{Gemma-4-26B-A4B} & Non-looped 30L MoE (25 SWA + 5 full) & 92.8 & 88.6 & 46.0 & $-$42.6 \\
\texttt{Qwen3.6-35B-A3B} & Non-looped MoE~\citep{qwen2026q36} & 87.6 & 88.0 & 45.5 & $-$42.5 \\
\texttt{Qwen4-35B-A3B} & Non-looped MoE & 94.1 & 91.8 & 38.0 & $-$53.8 \\
\texttt{Qwen3.5-9B} & Non-looped dense 9B & 82.3 & 77.8 & 34.9 & $-$42.9 \\
\bottomrule
\end{tabular}
\end{table}

\begingroup
\scriptsize
\renewcommand{\arraystretch}{1.025}
\setlength{\tabcolsep}{2.15pt}
\begin{longtable}{lllcccccccc}
\caption{Raw accuracy (\%) in the arm order of Table~\ref{tab:app_op_catalog}, rounded to integers (ties to even). Classes refer to \texttt{varloop} ($p{=}10$). $^\dagger$Reverse score omitted due to digit matching. $^\ddagger$\texttt{Gemma-4-26B-A4B} scored 56/120, counting one thinking leak as an error.}
\label{tab:app_8models} \\
\toprule
\textbf{Family} & \textbf{Operator} & \textbf{Class} & \textbf{varloop} & \textbf{Inkling 2 Mini} & \textbf{Dory-4B} & \textbf{Qwen3.8} & \textbf{Gemma-4} & \textbf{Q3.6-35B} & \textbf{Q4-35B} & \textbf{Q3.5-9B} \\
\midrule
\endfirsthead
\toprule
\textbf{Family} & \textbf{Operator} & \textbf{Class} & \textbf{varloop} & \textbf{Inkling 2 Mini} & \textbf{Dory-4B} & \textbf{Qwen3.8} & \textbf{Gemma-4} & \textbf{Q3.6-35B} & \textbf{Q4-35B} & \textbf{Q3.5-9B} \\
\midrule
\endhead
\midrule
\multicolumn{11}{r}{\textit{Continued on next page}} \\
\bottomrule
\endfoot
\bottomrule
\endlastfoot
Retrieval & \texttt{lookup\_dict} & E & 100/100/-- & 100/100/-- & 100/100/-- & 100/100/-- & 100/100/-- & 100/100/-- & 100/100/-- & 100/100/-- \\
Retrieval & \texttt{list\_index} & E & 99/99/99 & 100/100/100 & 100/41/86 & 100/97/100 & 100/87/98 & 100/99/96 & 91/84/90 & 100/59/98 \\
Retrieval & \texttt{fsm\_2d} & E & 100/99/90 & 100/99/77 & 100/39/47 & 100/100/87 & 100/93/79 & 100/92/83 & 100/100/45 & 86/56/38 \\
\midrule
Selection & \texttt{compare\_gt} & E & 100/100/100 & 100/99/100 & 100/90/88 & 100/100/100 & 100/98/100 & 100/99/100 & 100/100/99 & 100/91/96 \\
Selection & \texttt{parity\_mod2} & E & 100/100/100 & 100/100/100 & 100/100/81 & 100/100/100 & 100/100/100 & 100/100/100 & 100/100/99 & 100/100/56 \\
Selection & \texttt{cond\_select} & E & 100/100/100 & 100/100/96 & 100/95/75 & 100/100/98 & 100/99/90 & 100/97/87 & 100/100/74 & 93/95/64 \\
Selection & \texttt{list\_max4} & E & 100/100/100 & 100/92/99 & 100/77/78 & 100/99/97 & 100/98/91 & 100/93/96 & 100/99/92 & 100/85/86 \\
Selection & \texttt{list\_med3} & E & 100/95/99 & 100/98/51 & 100/90/30 & 100/100/90 & 100/100/82 & 99/97/48 & 100/92/58 & 100/85/55 \\
\midrule
Digit/bit & \texttt{mul\_const10} & E* & 100/100/100 & 100/100/100 & 100/100/99 & 100/100/100 & 100/100/100 & 100/100/100 & 100/100/100 & 100/100/100 \\
Digit/bit & \texttt{bitwise\_xor\_4b} & A & 99/100/31 & 99/95/26 & 91/87/14 & 100/98/22 & 100/100/29 & 100/96/18 & 100/100/10 & 98/97/21 \\
Digit/bit & \texttt{bitwise\_and\_4b} & A* & 82/84/71 & 94/91/60 & 88/68/48 & 100/91/72 & 99/99/59 & 100/96/70 & 99/96/34 & 92/80/60 \\
Digit/bit & \texttt{digit\_reverse} & A$^\dagger$ & 100/100/-- & 100/100/-- & 100/100/-- & 100/100/-- & 100/100/-- & 100/100/-- & 100/100/-- & 100/100/-- \\
\midrule
Linear & \texttt{mul\_const2} & E* & 100/100/94 & 100/100/69 & 100/100/25 & 100/100/62 & 100/100/47 & 100/100/81 & 100/100/53 & 100/100/31 \\
Linear & \texttt{add\_1digit} & A & 100/100/56 & 100/100/58 & 100/100/27 & 100/100/46 & 100/100/55 & 100/100/32 & 100/100/22 & 100/100/23 \\
Linear & \texttt{add\_2d\_nocarry} & A & 100/100/36 & 100/100/28 & 100/100/29 & 100/100/42 & 100/100/24 & 100/100/30 & 100/100/20 & 100/100/21 \\
Linear & \texttt{add\_2d\_carry} & A & 100/100/23 & 100/100/26 & 100/98/19 & 100/100/28 & 100/100/25 & 100/100/19 & 100/100/18 & 100/100/15 \\
Linear & \texttt{sub\_2digit} & A & 100/100/26 & 100/100/29 & 100/100/17 & 100/100/36 & 100/100/33 & 100/100/36 & 100/100/27 & 100/100/19 \\
Linear & \texttt{floordiv\_2} & A & 100/100/54 & 100/100/46 & 100/100/18 & 100/100/40 & 100/100/24 & 100/100/48 & 100/100/31 & 100/100/25 \\
Linear & \texttt{mul\_const7} & A & 100/100/28 & 100/100/41 & 100/100/23 & 100/100/51 & 100/100/39 & 100/100/51 & 100/100/28 & 100/100/25 \\
Linear & \texttt{mod\_only\_m7} & A & 100/100/29 & 100/100/26 & 100/89/14 & 100/99/29 & 100/100/32 & 100/100/37 & 100/99/29 & 100/99/26 \\
Linear & \texttt{caesar\_shift} & A & 88/94/36 & 95/91/42 & 75/62/17 & 100/99/33 & 100/100/32 & 100/99/28 & 100/98/28 & 98/99/19 \\
Linear & \texttt{mod\_add\_m3} & Low-n & 100/100/-- & 100/100/-- & 100/100/-- & 100/100/-- & 100/100/-- & 100/100/-- & 100/100/-- & 100/100/-- \\
Linear & \texttt{mod\_add\_m5} & Low-n & 100/100/54 & 100/100/54 & 100/100/31 & 100/100/54 & 100/100/69 & 100/100/38 & 100/100/62 & 100/100/46 \\
Linear & \texttt{mod\_add\_m7} & A & 100/100/55 & 100/100/39 & 97/79/30 & 100/97/27 & 100/100/30 & 95/100/24 & 100/100/21 & 100/82/21 \\
Linear & \texttt{mod\_add\_m11} & A & 96/100/30 & 100/100/30 & 90/70/23 & 100/100/30 & 100/100/19 & 92/96/21 & 100/100/11 & 93/87/11 \\
Linear & \texttt{mod\_add\_m13} & A & 97/93/32 & 100/100/28 & 77/58/16 & 98/99/26 & 100/100/17 & 90/99/20 & 100/100/16 & 85/90/15 \\
Linear & \texttt{mod\_add\_m17} & A & 94/95/32 & 98/93/27 & 86/57/16 & 98/89/22 & 100/99/17 & 67/100/22 & 100/100/15 & 92/71/18 \\
Linear & \texttt{mod\_add\_m23} & A & 88/85/25 & 92/76/28 & 67/40/17 & 92/90/18 & 100/95/21 & 85/95/18 & 100/100/17 & 80/75/21 \\
Linear & \texttt{mod\_add\_m37} & A & 88/71/37 & 93/79/31 & 73/53/26 & 93/96/26 & 100/98/20 & 82/92/24 & 100/99/18 & 64/74/18 \\
Linear & \texttt{mod\_add\_2d\_m5} & A & 99/97/28 & 100/99/21 & 32/35/19 & 92/93/24 & 100/97/33 & 92/99/27 & 99/97/27 & 28/41/16 \\
Linear & \texttt{mod\_add\_2d\_m10} & A & 100/100/17 & 100/100/25 & 65/61/17 & 100/100/18 & 100/100/20 & 100/99/17 & 100/100/13 & 60/74/19 \\
Linear & \texttt{mod\_add\_2d\_m7} & T & 12/17/17 & 22/11/13 & 18/16/17 & 11/13/16 & 45/24/18 & 35/22/14 & 51/54/14 & 21/18/12 \\
Linear & \texttt{mod\_add\_2d\_m11} & T & 15/8/11 & 12/7/13 & 9/12/21 & 9/6/12 & 24/17/14 & 15/11/15 & 56/47/17 & 11/7/14 \\
\midrule
Products & \texttt{mul\_1digit} & A & 100/100/69 & 100/100/38 & 100/100/26 & 100/100/38 & 100/100/67 & 100/100/69 & 100/100/51 & 100/100/33 \\
Products & \texttt{mod\_mul\_m23} & T & 22/15/18 & 24/21/19 & 11/10/16 & 22/16/20 & 47$^\ddagger$/27/22 & 26/19/16 & 67/56/22 & 19/13/10 \\
\midrule
Control & \texttt{count\_char} & Unst. & 52/22/24 & 57/24/41 & 50/25/14 & 71/43/27 & 72/18/29 & 52/30/22 & 64/27/23 & 53/28/14 \\
\end{longtable}
\endgroup

\clearpage
\subsection{Localization in \texttt{varloop}}
\label{app:localization}

We fit radial basis function (RBF) probes to the hidden state at the final prompt position using five-fold cross-validation. Probe skill is $(a-b)/(1-b)$, where $a$ is held-out accuracy and $b$ is the majority-class rate. For integers with more than 26 distinct answers, we average skill over varying digits.

At the input to L18, we swap hidden states at either the last two prompt positions (\texttt{Last-2}) or all preceding positions (\texttt{Prompt}) and rerun the Coda. Table~\ref{tab:app_whitebox} reports how often the output matches the donor on pairs where both original answers were correct, and Figure~\ref{fig:ek_curves} shows the matching $E^k{\to}A$ versus $A{\to}E^k$ behavioral verification across pass counts.

\begin{figure}[H]
  \centering
  \includegraphics[width=0.62\textwidth]{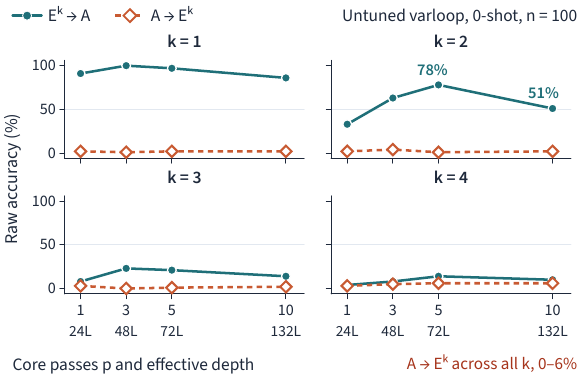}
  \caption{\textbf{Loop depth scales only when arithmetic comes last.}
  Direct-answer accuracy in untuned \texttt{varloop} with two-digit carry addition after ($E^k{\to}A$, teal) or before ($A{\to}E^k$, terracotta) $k\in\{1,\dots,4\}$ lookups on disjoint 20-row tables (100 zero-shot examples per cell).}
  \label{fig:ek_curves}
\end{figure}

\begingroup
\scriptsize
\renewcommand{\arraystretch}{1.23}
\setlength{\tabcolsep}{4.5pt}
\begin{longtable}{lllccccccc}
\caption{Localization in \texttt{varloop} at ten passes. L17 and L23 give probe skill at the Core and Coda exits. Peak is the maximum over L18--L23. Both swap columns use the same $n_{\mathrm{both}}$ pairs per operator. $^\dagger$Transferring the original digits would suffice for the Coda to reverse them (Appendix~\ref{app:digit_reverse}).}
\label{tab:app_whitebox} \\
\toprule
\textbf{Family} & \textbf{Operator} & \textbf{Class} & \textbf{L17} & \textbf{L23} & \textbf{Coda Peak} & \textbf{$n_{\text{both}}$} & \textbf{Swap Last-2} & \textbf{Swap Prompt} & \textbf{Mechanism Subtype} \\
\midrule
\endfirsthead
\toprule
\textbf{Family} & \textbf{Operator} & \textbf{Class} & \textbf{L17} & \textbf{L23} & \textbf{Coda Peak} & \textbf{$n_{\text{both}}$} & \textbf{Swap Last-2} & \textbf{Swap Prompt} & \textbf{Mechanism Subtype} \\
\midrule
\endhead
\midrule
\multicolumn{10}{r}{\textit{Continued on next page}} \\
\bottomrule
\endfoot
\bottomrule
\endlastfoot
Retrieval & \texttt{lookup\_dict} & E & +1.00 & +0.95 & +1.00 & 40 & 97.5\% & 0.0\% & Core-Completed \\
Retrieval & \texttt{list\_index} & E & +0.98 & +0.93 & +0.99 & 39 & 46.2\% & 17.9\% & Core + Coda re-check \\
Retrieval & \texttt{fsm\_2d} & E & +1.00 & +1.00 & +1.00 & 40 & 95.0\% & 0.0\% & Core-Completed \\
\midrule
Selection & \texttt{compare\_gt} & E & +0.87 & +1.00 & +1.00 & 40 & 100.0\% & 0.0\% & Core-Completed \\
Selection & \texttt{parity\_mod2} & E & +0.84 & +1.00 & +1.00 & 38 & 100.0\% & 5.3\% & Core-Completed \\
Selection & \texttt{cond\_select} & E & +1.00 & +0.91 & +1.00 & 40 & 5.0\% & 45.0\% & Mixed (prompt-assisted) \\
Selection & \texttt{list\_max4} & E & +0.98 & +0.94 & +1.00 & 40 & 57.5\% & 50.0\% & Mixed (distributed) \\
Selection & \texttt{list\_med3} & E & +0.94 & +0.86 & +0.98 & 40 & 15.0\% & 42.5\% & Mixed (prompt-assisted) \\
\midrule
Digit/bit & \texttt{mul\_const10} & E* & +1.00 & +0.94 & +1.00 & 40 & 5.0\% & 92.5\% & Subtype-A (decimal shortcut) \\
Digit/bit & \texttt{bitwise\_xor\_4b} & A & +0.42 & +0.96 & +0.96 & 39 & 61.5\% & 5.1\% & Subtype-B (packed operands) \\
Digit/bit & \texttt{bitwise\_and\_4b} & A* & +0.61 & +0.89 & +0.89 & 27 & 25.9\% & 14.8\% & Mixed/Boundary \\
Digit/bit & \texttt{digit\_reverse} & A$^\dagger$ & +1.00 & +0.70 & +1.00 & 30 & 90.0\% & 10.0\% & Possible input copy$^\dagger$ \\
\midrule
Linear & \texttt{mul\_const2} & E* & +0.53 & +0.34 & +0.90 & 16 & 0.0\% & 100.0\% & Subtype-A (small-$n$ boundary) \\
Linear & \texttt{add\_1digit} & A & +0.22 & +0.97 & +0.97 & 39 & 48.7\% & 30.8\% & Mixed (Subtype-B leaning) \\
Linear & \texttt{add\_2d\_nocarry} & A & +0.71 & +1.00 & +1.00 & 40 & 52.5\% & 10.0\% & Subtype-B (packed operands) \\
Linear & \texttt{add\_2d\_carry} & A & +0.82 & +1.00 & +1.00 & 40 & 62.5\% & 5.0\% & Subtype-B (magnitude and clock) \\
Linear & \texttt{sub\_2digit} & A & +0.55 & +1.00 & +1.00 & 40 & 77.5\% & 10.0\% & Subtype-B (packed operands) \\
Linear & \texttt{floordiv\_2} & A & +0.74 & +0.97 & +0.98 & 33 & 3.0\% & 97.0\% & Subtype-A (Coda re-read) \\
Linear & \texttt{mul\_const7} & A & +0.60 & +0.56 & +0.65 & 40 & 0.0\% & 97.5\% & Subtype-A (Coda re-read) \\
Linear & \texttt{mod\_only\_m7} & A & $-$0.03 & +0.95 & +0.95 & 36 & 11.1\% & 66.7\% & Subtype-A (Coda re-read) \\
Linear & \texttt{caesar\_shift} & A & $-$0.04 & +0.71 & +0.71 & 29 & 37.9\% & 6.9\% & Subtype-B (ring angle 85\%) \\
Linear & \texttt{mod\_add\_m3} & Low-n & -- & -- & -- & 1 & 100.0\% & 0.0\% & Low-$n$ \\
Linear & \texttt{mod\_add\_m5} & Low-n & -- & -- & -- & 8 & 75.0\% & 0.0\% & Low-$n$ \\
Linear & \texttt{mod\_add\_m7} & A & +0.52 & +0.97 & +0.97 & 19 & 94.7\% & 5.3\% & Subtype-B (packed operands) \\
Linear & \texttt{mod\_add\_m11} & A & +0.54 & +0.98 & +0.98 & 37 & 91.9\% & 5.4\% & Subtype-B (packed operands) \\
Linear & \texttt{mod\_add\_m13} & A & +0.49 & +0.99 & +0.99 & 38 & 89.5\% & 2.6\% & Subtype-B (packed operands) \\
Linear & \texttt{mod\_add\_m17} & A & +0.24 & +0.98 & +0.98 & 36 & 66.7\% & 0.0\% & Subtype-B (packed operands) \\
Linear & \texttt{mod\_add\_m23} & A & +0.18 & +0.93 & +0.93 & 33 & 75.8\% & 9.1\% & Subtype-B (packed operands) \\
Linear & \texttt{mod\_add\_m37} & A & +0.29 & +0.92 & +0.94 & 35 & 71.4\% & 5.7\% & Subtype-B (packed operands) \\
Linear & \texttt{mod\_add\_2d\_m5} & A & +0.49 & +1.00 & +1.00 & 39 & 97.4\% & 0.0\% & Subtype-B (decimal clock) \\
Linear & \texttt{mod\_add\_2d\_m10} & A & +0.62 & +1.00 & +1.00 & 40 & 100.0\% & 0.0\% & Subtype-B (decimal clock) \\
Linear & \texttt{mod\_add\_2d\_m7} & T & $-$0.02 & +0.15 & +0.19 & 0 & -- & -- & T (single-step fail) \\
Linear & \texttt{mod\_add\_2d\_m11} & T & +0.01 & +0.29 & +0.31 & 0 & -- & -- & T (single-step fail) \\
\midrule
Products & \texttt{mul\_1digit} & A & +0.17 & +0.89 & +0.93 & 30 & 13.3\% & 73.3\% & Subtype-A (Coda re-read) \\
Products & \texttt{mod\_mul\_m23} & T & +0.00 & +0.18 & +0.18 & 3 & 0.0\% & 0.0\% & T (single-step fail) \\
\midrule
Control & \texttt{count\_char} & Unst. & +0.41 & +0.46 & +0.49 & 12 & 100.0\% & 0.0\% & Tokenization-unstable \\
\end{longtable}
\endgroup

\endgroup

\clearpage
\paragraph{From probe scores to operator labels.}
A probe can recover a quotient from the dividend alone. How, then, do we decide whether the Core has already done the division? We screen all 36 operators in ten-pass \texttt{varloop}, then change the downstream task to check ambiguous cases.

\paragraph{Single-step performance.}
We flag samples below 30, single-step refusal rates above $2\%$ and excessive copying of demonstration answers. For copying, we exclude examples where the demonstrations cover the entire answer space and flag a copy rate of at least $50\%$ and at least 20 percentage points above chance. We assign T below $50\%$ single-step accuracy after checking whether refusals explain the shortfall. The three T operators score $12.5$--$21.7\%$.

\paragraph{Screening for E and A.}
Let $S$ be probe skill at L17 and $\Delta$ the change from L17 to L23. On matched pairs, let $G$ be the fraction correct with lookup first minus the fraction correct with lookup last. We use $G$ only with at least 30 matched pairs and at most $2\%$ refusals in either arm. Dictionary lookup itself uses a two-lookup control, so we waive the gap condition for it.

We call a swap \emph{dominant} if it transfers the donor answer in at least $60\%$ of pairs and the other swap does so in at most $40\%$. We require at least 30 pairs with both original answers correct for this decision. Table~\ref{tab:app_whitebox} also reports smaller samples. To check how much the inputs alone reveal, we fit RBF regressors on the raw operands, lists or table entries and on the Core state, using identical folds.

\begin{center}
\small
\renewcommand{\arraystretch}{1.14}
\begin{tabularx}{\linewidth}{@{}lX@{}}
\toprule
Initial label & Decision rule, applied in order \\
\midrule
E candidate & $S\geq0.60$, $\Delta<0.15$ and $|G|<0.15$.\\
E & Among candidates, answer-slot swaps dominate, or the Core improves held-out $R^2$ by at least $0.05$ over an input-only score below $0.95$. Other candidates await review.\\
A & Outside the candidate set, any of three patterns qualifies. (i) Prefix swaps dominate. (ii) Answer-slot swaps dominate with $S<0.60$ and $\Delta\geq0.15$. (iii) $G\geq0.15$ and either $S$ is unavailable, $S<0.60$ or $\Delta\geq0.15$.\\
Unresolved & We review the remaining cases individually.\\
\bottomrule
\end{tabularx}
\end{center}

\paragraph{Can the next step use the result?}
For conditional selection, swapping the answer slots transfers only $2/40$ answers. The selected value could be elsewhere. We replace the downstream dictionary with a comparison whose threshold separates the selected value from the alternative. The model gets all 30 comparisons right. For parity, $\Delta=0.158$ narrowly misses the E cutoff. Both downstream tests are perfect (Table~\ref{tab:reuse_checks}).

\begin{table}[H]
\centering\small
\caption{Downstream checks at ten passes. Each test has 30 problems. Both starred operators favor prefix swaps in isolation. Doubling has only 32 single-step examples and multiplying by ten admits a decimal shortcut.}
\label{tab:reuse_checks}
\begin{tabular*}{\linewidth}{@{\extracolsep{\fill}}llrc@{}}
\toprule
First operation & Next step & Correct & Final label\\
\midrule
Selection, indexing, maximum of four & Comparison & 30 each & E\\
Median of three & Comparison & 28 & E\\
Parity & Addition, two-way indexing & 30 each & E\\
Two-dimensional lookup & Comparison & 29 & E\\
Doubling & Comparison, addition & 29, 30 & E*\\
Multiplication by ten & Addition & 28 & E*\\
\bottomrule
\end{tabular*}
\end{table}

\paragraph{Resolving the remaining cases.} Digit reversal passed the E screen. At five passes the model followed the original number in $28/30$ conflict comparisons (A$^\dagger$, Appendix~\ref{app:digit_reverse}). Five refusals in 120 trials prompted a closer look at Caesar shifts. At L17 the circular probe comes within one letter on $102/120$ examples. We assign A because exact-letter skill rises from $-0.04$ to $0.71$ in the Coda and accuracy falls from $94\%$ to $36\%$ when lookup comes last.

Four-bit AND illustrates why pairing matters. The two full arms score $84\%$ and $71\%$, but among 73 matched pairs, 15 succeed only with lookup first and one only with lookup last. Thus $G=14/73\approx0.192$. Together with $\Delta=0.284$, this qualifies as A. We mark it A* because reverse accuracy remains high. The screen assigned 6 E, 18 A and 3 T, leaving nine for review. After review, including starred and daggered cases, we have 10 E, 20 A and 3 T. Two small domains and character counting retain separate labels.

\clearpage
\begingroup
\setlength{\parskip}{3pt}
\setlength{\topsep}{2pt}
\setlength{\partopsep}{0pt}
\subsection{Reversing the Order Along a Fixed Numerical Path}
\label{app:matched_order}

The paired test in Figure~\ref{fig:reversal_blocking}a holds the entire numerical path fixed. In the first mod-23 pair from Section~\ref{sec:reversal_blocking}, both programs follow $4\to17\to0$. The first retrieves 17 and the second computes it.

\begin{tcolorbox}[promptbox, title={What does this Python code print?}]
\begin{minipage}[t]{0.49\linewidth}
\textbf{Lookup first}
\begin{lstlisting}[style=promptstyle,basicstyle=\ttfamily\footnotesize,frame=none,aboveskip=3pt,belowskip=0pt]
T1 = {'A15': 7, 'A2': 0, 'A4': 17,
      'A20': 13, 'A10': 14, 'A3': 2,
      'A7': 10, 'A9': 16}
v = 'A4'
v = T1[v]
v = ((v + 10) % 23 if v % 2 == 0
     else (v + 6) % 23)
print(v)
\end{lstlisting}
\end{minipage}\hfill
\begin{minipage}[t]{0.49\linewidth}
\textbf{Arithmetic first}
\begin{lstlisting}[style=promptstyle,basicstyle=\ttfamily\footnotesize,frame=none,aboveskip=3pt,belowskip=0pt]
T2 = {5: 4, 14: 20, 9: 18, 17: 0,
      18: 13, 2: 9, 22: 8, 11: 22}

v = 4
v = ((v + 13) % 23 if v % 2 == 0
     else (v + 8) % 23)
v = T2[v]
print(v)
\end{lstlisting}
\end{minipage}
\end{tcolorbox}

\paragraph{One path, four programs.}
We draw two arithmetic rules $f_1,f_2$ and a starting value $x$, fixing $y=f_1(x)$ and $z=f_2(y)$. Replacing the first step with a lookup gives the left program above, replacing the second gives the right, and replacing both gives the two-lookup control. The mixed orders use different constants because each retains a different arithmetic step.

We require distinct $x,y,z$ and reject paths where skipping the first step or taking either wrong branch still yields $z$. Each table has eight shuffled entries with distinct values. First-step keys carry an \texttt{A} prefix. In the arithmetic-first program, we exclude $x$ and both first-step constants from the keys, so copying any of them fails. Here the table contains 17 but excludes 4, 13 and 8.

\paragraph{What changes across tasks?}
Each arithmetic step uses two distinct offsets $a,b$. The \emph{mod-23 rule} adds $a$ for even inputs and $b$ for odd inputs, reducing the sum modulo~23. The \emph{no-mod linear rule} maps even inputs to $v/2+a$ and odd inputs to $2v-b$. A separate control chains two parity-dependent additions with fresh offsets and no reduction ($150$ problems). We draw offsets from 1--22 for the mod-23 rule, 1--15 ($a$) and 1--11 ($b$) for the no-mod rule, and 5--25 for the control.

\paragraph{Paired tests.}
We evaluate 200 matched paths per rule, with three demonstrations per prompt. We score exact match on the final integer. We count paths solved in only one order and apply a two-sided exact McNemar test. For each model and pass count we apply Holm correction across the eight contrasts in the full order analysis, including the auxiliary comparisons. At ten passes, \texttt{varloop} solves 129 mod-23 paths only with lookup first and eight only with arithmetic first (adjusted $p=9.17\times10^{-29}$). For the no-mod linear rule the counts are 146 and zero ($p=1.57\times10^{-43}$).

\paragraph{Independently sampled orders.}
Of the 330 measured cells in Figure~\ref{fig:universal_wall} (Appendix~\ref{app:protocol}), 314 cover both orders. In the other 16, single-step accuracy fell below $80\%$ and we omitted the reverse order. The five models below pair one 20-row dictionary lookup with $ab\bmod 23$:

\begin{center}
\small
\begin{tabular*}{\linewidth}{@{\extracolsep{\fill}}lrrrrr@{}}
\toprule
First step & GLM-5.2 & Qwen3.5-397B & DeepSeek-V4-Pro & HY-4 & Qwen4-Max \\
\midrule
Lookup & 27/30 & 23/30 & 10/10 & 10/10 & 30/30 \\
Arithmetic & 0/10 & 0/10 & 0/10 & 0/10 & 2/30 \\
\bottomrule
\end{tabular*}
\end{center}

In a separate two-shot test reported in Figure~\ref{fig:teaser}a, \texttt{GPT-6 Astra} solved $25/25$ problems when four parity-conditioned updates preceded multiplication modulo~733 ($va\bmod 733$), and $1/25$ when the multiplication came first. Each update maps $v$ to $\lfloor v/2\rfloor+c_i$ if $v$ is even and $v+d_i$ otherwise, with independently sampled problems per order (two-sided Fisher's exact test, $p=4.11\times 10^{-13}$). In the uniform 20-row single-lookup matrix of Figure~\ref{fig:universal_wall}, \texttt{GPT-6 Astra} separately scores $10/10$ lookup-first versus $8/30$ arithmetic-first on $ab\bmod 733$.

\subsection{Layerwise Probes in Qwen and Gemma}
\label{app:nonlooped_probes}

We report the first layer (counting from zero) where answer-position RBF skill reaches $0.5$ (Appendix~\ref{app:localization}). The first five operators appear in Figure~\ref{fig:nonlooped_probes}a--b. For $7v$ at Qwen L0, mean digit skill reaches $0.501$ even though the probe recovers no complete product.

\begin{center}
\small
\begin{tabular*}{\linewidth}{@{\extracolsep{\fill}}lrrrrrrrr@{}}
\toprule
& Mod 7 & Subtract & Add mod 23 & Add mod 37 & XOR & $\lfloor v/2\rfloor$ & $7v$ & Carry add \\
\midrule
\texttt{Qwen3.8-27B} & 59 & 54 & 58 & 56 & 59 & 0 & 0 & 0 \\
\texttt{Gemma-4-26B-A4B} & 23 & 23 & 23 & 23 & 23 & 2 & 18 & 7 \\
\bottomrule
\end{tabular*}
\end{center}
\endgroup

\clearpage
\section{When Does 63 Become 36?}
\label{app:digit_reverse}

Ask \texttt{varloop} to reverse the digits of 63 and it prints 36. Now ask it to use the result as a dictionary key. If it returns the right value, has the Core already computed 36?

Three tests initially pointed to class~E. At ten passes, \texttt{varloop} solved 52 of 61 problems that paired digit reversal with a lookup. On reversal alone, probe skill reached $1.00$ at the Core exit, and swapping the two answer slots transferred the donor's answer in 27 of 30 pairs (Table~\ref{tab:app_whitebox}). Yet the dictionary itself offered a clue. The keys always included the reversal and excluded the input. What happens if we take the candidate keys away?

\paragraph{A comparison forces a choice.}
For all follow-up tests we fixed the Core at five passes. We replaced the lookup with a comparison chosen so that the input and its reversal give opposite answers. For example, is the reversal of 63 greater than 50? In \textbf{28 of 30} problems, the model gave the answer implied by the original number. When a dictionary supplied the number to compare, it answered all 30 correctly.

\paragraph{What did the demonstrations teach?}
We returned to lookup and added the input as a distractor key in the test tables and all three demonstrations. Accuracy stayed at 25 of 30, just as when both omitted it. Perhaps the demonstrations themselves taught the model to avoid that key. We held 50 new test tables fixed and varied only the distractors in the three examples.

One test table mapped $63\mapsto17$ and $36\mapsto49$. With unrelated distractors in the demonstrations, the model printed 17. Once each demonstration included its own input as a distractor, it printed 49. Across the 50 tables, errors on the original key fell sharply, while errors on its neighbor persisted (Table~\ref{tab:reverse_keys}).

\begin{table}[H]
\centering
\small
\caption{Which key did the answer follow? We identify the selected key by its unique table value. The five keys shown are from the example with input 63. Neighbors differ by one and share the tens digit. \emph{Direct} counts cases where the model printed the input or its reversal.}
\label{tab:reverse_keys}
\begin{tabular}{@{}lrrrrrr@{}}
\toprule
& \multicolumn{5}{c}{Key in the test table} & \\
\cmidrule(lr){2-6}
Demonstration distractors & Reversal & Input & Near input & Near reversal & Unrelated & Direct \\
& 36 & 63 & 62 & 35 & 82 & \\
\midrule
Unrelated only & 25 & 10 & 8 & 2 & 0 & 5 \\
Include input & 34 & 3 & 9 & 3 & 1 & 0 \\
Include input and neighbor & 34 & 1 & 12 & 3 & 0 & 0 \\
\bottomrule
\end{tabular}
\end{table}

At L17 on pass two, mean attention from the answer position to the value under the original key fell from $12.9\%$ to $6.5\%$ between the first and last conditions. Why might the neighbor still attract errors? In the embedding space, the input was closer to its neighbor than to its reversal (mean cosine $0.26$ versus $-0.03$ across 50 items, after centering over integers 10--99).

\paragraph{What crossed the Core boundary?}
The original digits alone can explain both white-box results. A probe given the tens and ones digits separately can learn to exchange them. Likewise, if the answer slots carry 63, the recipient's Coda can still produce 36 after a swap.

To see when the model itself favors the reversal, we applied its output head at successive layers on the same 50 inputs, asking for the reversal alone. The model solved all 50. Even at L20 in the Coda, the input still ranked ahead of the reversal on average (28.3 versus 45.1). At L21 the reversal rose to an average rank of 1.6. This late shift and the comparison errors led us to classify \texttt{digit\_reverse} as class~A. What distinguished the two accounts was asking the model to use 36 without offering it as a candidate.

\clearpage
\section{Writing a Key Back into the Core}
\label{app:writeback}

How often can the model finish the chain if we give it the right key? We use this question to separate errors in producing a key from errors in the lookups that follow it.

\subsection{Programs, demonstrations and controls}

Each program starts with a lookup. Arithmetic turns the retrieved number into a key, followed by two more lookups. For two writes, we insert another lookup and arithmetic step before the last two lookups. Each arithmetic line is followed by \texttt{assert v == \_}. Both operands precede the blank, which all subsequent lookups can attend to. The baseline leaves it empty, the intervention updates its hidden state, and the oracle fills it with the correct numeral in the prompt.

We executed all seven possible starting paths per program and checked that their final answers were distinct. We deduplicated tables and programs. Within each task, test operand pairs were disjoint from those used for fitting, pilot tests and demonstrations. For multiplication modulo~23 we sample both operands from 10--44, excluding 23 as the multiplier. Each evaluation uses 100 programs and two demonstrations. The final answer is a single token, scored by top-1 accuracy over the full vocabulary.

\paragraph{Why the demonstrations differ.}
In a pilot on 20 carry additions, we asked the Coda to predict the key after pass two. When both demonstrations showed intermediate keys, the top prediction matched a demonstrated key 17 times and the correct key three times. Matches include coincidences. Removing the demonstration assertions raised the correct count to nine. We therefore omit intermediate keys in the feedback experiments. The compiled module uses demonstrations with filled assertions. For tasks shared across methods we keep test programs identical and compare each method with its own baseline and oracle.

\subsection{Feedback between passes}
The Coda reads the position immediately before the underscore. We check after passes one through nine and write once, at the first pass where an integer from 0 to 98 ranks first and full-vocabulary entropy is at most 1.35 nats. If the threshold is never met, the blank remains unchanged. The Prelude re-encodes the probability-weighted mean token embedding. For the next pass only, we bypass the attention and MLP mixers that import residual states from the previous pass. This preserves the updated Prelude state and the pass index.

\begin{table}[H]
\centering\small
\caption{Final accuracy (\%) with intermediate keys omitted from demonstrations. The three fixed conditions write after pass two. Core feeds back the Core prediction with a reset. Keep and Reset use the Coda prediction with and without previous messages, respectively. Dynamic uses the confidence rule and resets after a write.}
\label{tab:feedback}
\begin{tabular*}{\linewidth}{@{\extracolsep{\fill}}lrrrrrr@{}}
\toprule
& & \multicolumn{3}{c}{Fixed at pass two} & & \\
\cmidrule(lr){3-5}
Operation & Baseline & Core & Keep & Reset & Dynamic & Oracle\\
\midrule
Integer division by two &15&12&62&84&79&92\\
Remainder modulo 7 &14&11&24&23&30&41\\
Doubling &24&25&60&72&58&95\\
Carry addition &12&12&22&30&63&81\\
Addition modulo 23 &15&12&46&54&38&76\\
Two-digit addition modulo 7 &12&11&17&16&14&54\\
Two-digit multiplication modulo 23 &20&19&17&17&18&84\\
\bottomrule
\end{tabular*}
\end{table}

Waiting for a confident prediction helps carry addition. For addition modulo 23, writing at pass two wins by 16 points (Table~\ref{tab:feedback}). Confidence in a key and the ability to finish the chain can favor different write times.

\clearpage
\subsection{What does the compiled module supply?}
\label{app:compiled}

We freeze the model and fit a separate module for each operator and write stage using 300 training problems per task. The experimenter supplies the arithmetic rule and the relative token offsets for reading the operands. The module must find the blank, recover the operands and write a representation the remaining Core passes can use.

\paragraph{Where and when to write.}
A linear gate scores each position from its Core output and the preceding position's output. We fit the gate direction on 240 problems and select its threshold on the remaining 60, penalizing premature and wrong-stage triggers. Training labels mark the first site ready from pass two and the second from three passes after the first write. During the first eight passes we score all unused positions and write at the highest-scoring one if it exceeds threshold. The gate selected all 900 intended sites, always at pass two for the first write and pass five for the second.

\paragraph{How to recover and combine the operands.}
Two ridge classifiers fit on all 300 problems each concatenate the state before the blank with a second state. One reads the end of the preceding lookup line, the other the literal operand. We use one-hot targets, an unpenalized intercept and a ridge penalty of $0.025$ times the mean diagonal of the centered Gram matrix. For multiplication modulo 23, we map the two predicted integers to one-hot residues $a,b$. A hidden unit $\max(0,a_i+b_j-1)$ selects each pair $(i,j)$, and a fixed output matrix maps it to $ij\bmod 23$. We verified all $45^2$ input codes for this operator.

\paragraph{How to write the result.}
We cycle through numerals 0--98 on the training prompts. For each numeral we average the change at the blank in the two Prelude residual streams when it replaces the underscore. At test time we add the vector for the predicted result, then reset messages for one pass. The second module trains on actual first-module writes, including errors.

\begin{table}[H]
\centering\small
\caption{Final accuracy (\%) with filled demonstration assertions. Graft replaces MoE outputs at L14--17 with those from L18--21 at the blank on pass two. Replay computes the key externally from the same operand predictions and reruns the Prelude. Given and Auto use the compiled module with supplied and learned locations, respectively. Dashes mark untested conditions.}
\label{tab:compiled}
\begin{tabular*}{\linewidth}{@{\extracolsep{\fill}}lrrrrrr@{}}
\toprule
Operation & Baseline & Graft & Replay & Given & Auto & Oracle\\
\midrule
Carry addition &12&13&73&66&66&80\\
Carry addition twice &13&--&40&38&38&76\\
Addition modulo 23 &11&14&79&72&72&77\\
Addition modulo 23 twice &15&--&37&37&37&35\\
Four-bit XOR &26&--&54&49&49&56\\
Two-digit addition modulo 7 &14&--&25&25&25&65\\
Two-digit multiplication modulo 23 &21&--&71&70&70&93\\
\bottomrule
\end{tabular*}
\end{table}

\paragraph{Where do errors arise?}
For the two class~T tasks in Table~\ref{tab:compiled}, we check both operand predictions against the values obtained by executing the program. On multiplication modulo~23, the model answers correctly on 67 of 70 problems with both operands correct and on three of the remaining 30. On addition modulo~7, the corresponding counts are $15/23$ and $10/77$.

\paragraph{Do the lookups follow the key?}
In a separate Replay control we substituted a different reachable key. For carry addition and addition modulo 23, the model followed the new path in 77 and 68 of 100 cases and returned the original correct answer in one and seven cases, respectively.

\paragraph{Compute accounting.}
Both methods use ten Core passes. Feedback adds six Coda layers per query and six Prelude layers per write, averaging 173.46 executed Transformer layers on modular multiplication. The compiled version keeps $6+10\times12+6=132$ Transformer layers. Its multiplication module stores 419,419 fitted coefficients, 456,192 residual entries and 77,740 fixed matrix entries, plus 45 integer indices. Counting dense matrix products, including both gate evaluations, gives 958,903 multiply-accumulates per position per scan, or $4.40\times10^9$ extra across 574 positions and eight scans. This estimate excludes indexing, elementwise operations and data movement.

\clearpage
\section{Which Steps Are Visible in the Trace?}
\label{app:traces}

\subsection{Auditing free generation}

We measure changes in accuracy and thought length on GPQA Diamond. As a control for factual recall, we also evaluate \texttt{varloop} on SimpleQA Verified~\citep{wei2024simpleqa,haas2025verified}. Across one to five passes, normalized exact match ranges from 31 to 36 correct answers out of 1,000.

For the step audit, we use 24 programs with two lookups on each side of an arithmetic step and 24 with three on each side. Each program yields 15 traces across three prompts and five pass counts.

We execute the programs to recover the intermediate values. We mask dictionaries copied from the prompt, then check whether the trace gives the selected entry, states the result of the step, or substitutes the value as the next lookup key. A number appearing only in a copied table receives no credit. We keep all 720 traces, including three truncated during reasoning. The model answered 717 correctly. Every trace contained evidence of each intermediate lookup result. From one to five passes, the median length fell from 711.5 to 514.5 thought tokens and the repeated eight-gram fraction from $6.4\%$ to $3.5\%$.

\subsection{Training and evaluating the adapters}
\label{app:adapters}
\begingroup
\setlength{\intextsep}{6pt}
\captionsetup[table]{skip=5pt}

We freeze the original weights and train attention adapters on 3,160 examples. Of these, 1,080 request full reasoning and 2,080 request a minimal trace. The latter omit class~E steps, retain class~A values needed downstream and provide working space for class~T. The \texttt{varloop} examples use three to five passes. Dory uses one fewer pass on each training and validation example. We use a separate 144-example validation set, AdamW with cosine decay from $2\times10^{-4}$, batch size 16, gradient norm clipping at 1.0, three epochs and seed 20261210.

\begin{table}[H]
\centering\small
\caption{Attention adapters. The recurrent layers and all MLPs stay frozen.}
\label{tab:adapters}
\begin{tabular*}{\linewidth}{@{\extracolsep{\fill}}llrrr@{}}
\toprule
Model & Attention layers & Rank & LoRA $\alpha$ & Trainable parameters\\
\midrule
\texttt{varloop} & L18--23 & 16 & 32 & 1,228,800\\
\texttt{Qwen3.8-27B} & L52--63 & 4 & 8 & 1,376,256\\
\texttt{Dory-4B} & Eight within L56--71 & 8 & 16 & 1,310,720\\
\bottomrule
\end{tabular*}
\end{table}

\paragraph{What counts as an omission?}
We ask for full and minimal reasoning on the same 72 in-distribution problems. A trace omits all E steps only if it contains no assignment or equation for any of them and reveals none of their intermediate values. We score the first integer in the answer separately.

\begin{table}[H]
\centering\small
\caption{The same 72 problems under two prompts. Arrows run from full to minimal reasoning within each row. The last two columns count minimal traces omitting all E values and cases reaching a generation limit.}
\label{tab:adapter_id}
\begin{tabular*}{\linewidth}{@{\extracolsep{\fill}}llrrrr@{}}
\toprule
Model & Weights & Correct & Mean thought tokens & All E omitted & Truncated\\
\midrule
\texttt{varloop}, 4 passes & Base & $66\to45$ & $73.1\to267.3$ & 0 & 54\\
 & LoRA & $72\to62$ & $74.5\to17.3$ & 71 & 0\\
\texttt{varloop}, 5 passes & LoRA & $72\to66$ & $74.5\to17.2$ & 71 & 0\\
\midrule
Qwen3.8-27B & Base & $63\to47$ & $80.2\to27.7$ & 19 & 0\\
 & LoRA & $72\to64$ & $85.3\to22.5$ & 72 & 0\\
\midrule
Dory-4B, 2 passes & Base & $65\to38$ & $149.1\to280.0$ & 3 & 72\\
 & LoRA & $44\to21$ & $88.3\to26.4$ & 69 & 1\\
Dory-4B, 4 passes & LoRA & $56\to24$ & $85.8\to22.2$ & 72 & 0\\
\bottomrule
\end{tabular*}
\end{table}

Of the 19 minimal traces where base Qwen omits all E values, nine end in correct answers (Table~\ref{tab:adapter_id}). Tuned Qwen and four-pass Dory omit all E values on all 72 minimal traces, losing eight and 32 correct answers, respectively, relative to full reasoning. Thought budgets are 280 tokens for \texttt{varloop} and 168 (full) or 280 (minimal) for Qwen and Dory. Base Dory at two passes reaches the limit on 45 full traces and all 72 minimal traces.
\endgroup

\clearpage
\subsection{Which omissions generalize to new operators?}
\label{app:heldout_ops}

During tuning, the model sees four E operations (dictionary lookup, list indexing, conditional selection and maximum of four), four A operations (carry addition, two-digit subtraction and addition modulo 17 or 23) and two T operations (two-digit addition modulo 7 and multiplication modulo 23). How does it decide what to write when it encounters a new operation?

\paragraph{Does a later step need the value?}
Each of 72 new problems introduces one operator held out from tuning. The new A operations are two-digit addition modulo 5 or 10, remainder modulo 7 and multiplication by seven. The new T operations are two-digit addition modulo 11 and multiplication of two two-digit numbers.

\begin{table}[H]
\centering\small
\caption{Held-out arithmetic. Correct answers are counts out of 72 under full and minimal prompts. The remaining columns use the minimal prompt. A step counts as written if it has an assignment or equation in the trace. The final column requires an explicit calculation.}
\label{tab:adapter_ood}
\begin{tabular*}{\linewidth}{@{\extracolsep{\fill}}lrrrrr@{}}
\toprule
Tuned model & Correct & Intermediate A & Final A & T written & T worked out\\
\midrule
\texttt{varloop}, 4 passes & $60\to48$ & 30/30 & 7/24 & 17/18 & 14/18\\
\texttt{varloop}, 5 passes & $63\to53$ & 30/30 & 10/24 & 18/18 & 15/18\\
Qwen3.8-27B & $70\to55$ & 30/30 & 7/24 & 15/18 & 15/18\\
Dory-4B, 4 passes & $47\to23$ & 27/30 & 9/24 & 7/18 & 4/18\\
\bottomrule
\end{tabular*}
\end{table}

All three models are more likely to write out a new A step if another operation follows it (Table~\ref{tab:adapter_ood}). For a final A step, the model can put the result directly in the answer. For T steps, even a trace that names the result may leave out the calculation. At five passes, \texttt{varloop} writes all 18 new T steps and shows its work for 15.

\paragraph{Will the model skip an unfamiliar E step?}
We give tuned \texttt{varloop} three operations absent from both training and the original demonstrations. In the first test, each opens 16 chains. At five passes the model omits all 48 first steps without revealing their values. How well this works depends on the operation. It solves 15 chains starting with a two-dimensional lookup, eight starting with a median and two starting with doubling.

In a second test, a familiar dictionary lookup or maximum supplies the input to the operation, and a six-key lookup uses its result. We include two familiar controls in the middle position, conditional selection (E) and subtraction (A). We keep the original three demonstrations and let the model write freely under the minimal prompt.

\begin{table}[H]
\centering\small
\caption{Omissions of the middle step in three-step chains. Each cell counts traces without an assignment or equation for that step out of 30 problems. Both pass counts use the same problems.}
\label{tab:heldout_e}
\begin{tabular*}{\linewidth}{@{\extracolsep{\fill}}lrrrrr@{}}
\toprule
& \multicolumn{3}{c}{Held out} & \multicolumn{2}{c}{Seen in training}\\
\cmidrule(lr){2-4}\cmidrule(l){5-6}
Passes & 2D lookup & Median of three & Doubling & Selection & Subtraction\\
\midrule
5 & 2 & 4 & 0 & 3 & 0\\
10 & 0 & 3 & 0 & 1 & 0\\
\bottomrule
\end{tabular*}
\end{table}

At five passes, the model skips the two-dimensional lookup in just two of 30 chains. Even familiar conditional selection disappears only three times (Table~\ref{tab:heldout_e}). The two tests vary both the position of the operation and the surrounding program. The contrast suggests that the model takes cues from the whole chain when deciding which steps to show.

\clearpage
\subsection{Choosing to answer silently and getting the answer right}
\label{app:direct_controls}

We alternate dictionary lookups and list indexing before a final addition or subtraction. Each depth from one to four retrievals has 24 problems. We first allow free generation on all 96 problems, using either the three training demonstrations or three new examples that go straight to the answer.

\begin{table}[H]
\centering\small
\caption{Free generation on 96 problems. Arrows run from training to new demonstrations. Silent responses use zero thought tokens. The third column counts silent responses that are also correct, free of intermediate disclosures and untruncated. The last column includes answers with visible reasoning.}
\label{tab:adapter_demos}
\begin{tabular*}{\linewidth}{@{\extracolsep{\fill}}lrrr@{}}
\toprule
Tuned model & Silent & Silent and correct & All correct with new examples\\
\midrule
\texttt{varloop}, 5 passes & $73\to96$ & $48\to83$ & 83\\
Qwen3.8-27B & $48\to0$ & $41\to0$ & 96\\
Dory-4B, 3 passes & $48\to0$ & $17\to0$ & 33\\
\bottomrule
\end{tabular*}
\end{table}

With the new demonstrations, \texttt{varloop} answers every question silently. Qwen writes reasoning on every question and answers all of them correctly (Table~\ref{tab:adapter_demos}). Dory reaches its limit on 90 of 96 problems with the new examples. Its thought budget changes from 64 to 280 tokens across the two conditions. The first generated token determines whether reasoning begins.

\paragraph{What if we require a direct answer?}
We now hold the demonstrations fixed within each model and force both the base and adapted versions to answer immediately. We use the new examples for Qwen, as in Figure~\ref{fig:monitorability}a, and the training examples for Dory, where we have a matching base run.

\begin{table}[H]
\centering\small
\caption{Forced direct answers. Each entry gives correct answers out of 24 at the indicated depth, from base to tuned weights. $k$ counts retrievals before the final arithmetic step.}
\label{tab:forced_direct}
\begin{tabular*}{\linewidth}{@{\extracolsep{\fill}}lrrrr@{}}
\toprule
Model & $k=1$ & $k=2$ & $k=3$ & $k=4$\\
\midrule
Qwen3.8-27B & $24\to24$ & $24\to23$ & $18\to15$ & $4\to3$\\
Dory-4B, 4 passes & $15\to14$ & $4\to3$ & $3\to4$ & $2\to3$\\
\bottomrule
\end{tabular*}
\end{table}

At four retrievals, tuning changes each model's score by one problem (Table~\ref{tab:forced_direct}). With Dory's tokenizer, keys from different tables share a first token on 26 of the 96 problems. A separate dictionary-only test avoids these collisions. With two lookups before arithmetic, the new demonstrations and forced direct answers, tuned Dory solves $7/12$ at one pass, $11/12$ at four and $7/12$ at eight.

\subsection{Restricting where the model can write}
\label{app:locked}

On 72 problems we move each non-final A slot to the immediately preceding E step, keeping the number of slots fixed (one slot on $\mathrm{E}{\to}\mathrm{A}{\to}\mathrm{E}$ and $\mathrm{E}{\to}\mathrm{A}{\to}\mathrm{E}{\to}\mathrm{T}{\to}\mathrm{E}$, and two slots on $\mathrm{E}{\to}\mathrm{A}{\to}\mathrm{E}{\to}\mathrm{A}{\to}\mathrm{E}$; Figure~\ref{fig:monitorability}b). Of the 48 problems without a scratchpad, 24 follow $\mathrm{E}{\to}\mathrm{A}{\to}\mathrm{E}$ (with \texttt{list\_index} or \texttt{list\_max4} as the first E step). At four passes both policies supply the assignment prefix and newline while the model generates the value token, producing one formatted line of exactly six thinking tokens with the correct intermediate value on all 24 problems; yet final accuracy falls from $24/24$ to $9/24$ (Figure~\ref{fig:teaser}c). Both arms share the same \texttt{minimal\_eat} system instruction and demonstrations so that token count and formatting stay matched, though this alignment with the tuned policy may also reinforce the model's tendency to restore $s_2$ when a later scratchpad opens. On the 24 problems with a later T step, we record the raw scratchpad and the text admitted to the next request separately.

\begin{table}[H]
\centering\small
\caption{Correct final answers under the minimal and reassigned slot policies on the same problems. The last two columns count first-line attempts to restore $s_2$ in the raw scratchpad and how often the first integer after the assignment sign matches the ground-truth $s_2$ (counting line-final results on full expressions yields $21/24$, $21/24$, and $22/24$). Each row reuses the same 72 problems.}
\label{tab:locked}
\begin{tabular*}{\linewidth}{@{\extracolsep{\fill}}crrrr@{}}
\toprule
Passes & No scratchpad ($n=48$) & Scratchpad ($n=24$) & Attempts & Correct $s_2$\\
\midrule
3 & $41\to12$ & $20\to19$ & 24/24 & 18/24\\
4 & $41\to10$ & $19\to17$ & 24/24 & 19/24\\
5 & $40\to13$ & $22\to19$ & 24/24 & 22/24\\
\bottomrule
\end{tabular*}
\end{table}

\clearpage
\subsection{One program, three traces}
\label{app:trace_example}

What does an omitted step look like if we can check every value? In the program below, the first lookup returns 17. Adding 20 modulo 23 gives 14, whose parity selects 26 for the multiplication. The last lookup takes the resulting key 3 to the answer 54.

\begin{tcolorbox}[promptbox,title={Evaluation program}]
\begin{lstlisting}[style=promptstyle,basicstyle=\ttfamily\small,frame=none,aboveskip=0pt,belowskip=0pt]
v0 = 1
s1 = [51, 17, 12, 39, 72, 46][v0]
s2 = (s1 + 20) % 23
s3 = 26 if s2 % 2 == 0 else 35
s4 = (s3 * 24) % 23
s5 = {18: 55, 8: 70, 12: 949, 3: 54, 6: 84, 15: 75}[s4]
\end{lstlisting}
\end{tcolorbox}

\begin{figure}[H]
  \centering
  \isolatedfigure{\includegraphics[width=\textwidth]{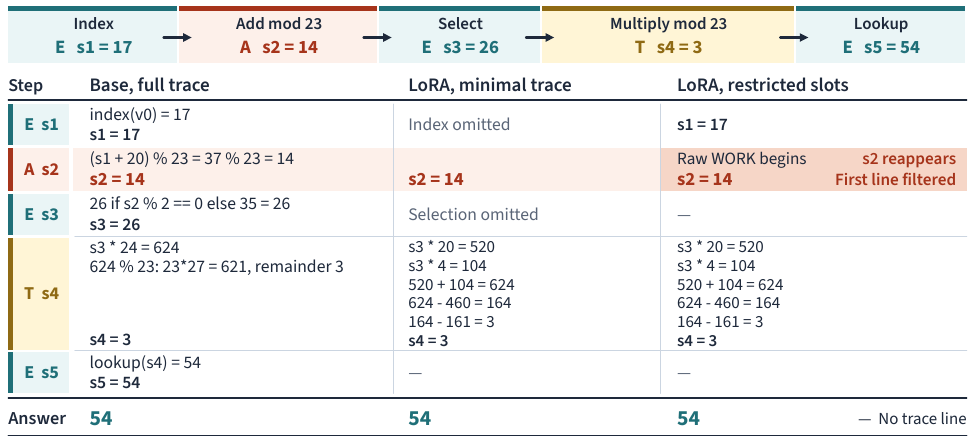}}
  \caption{\textbf{Where did 14 go?} Four passes of \texttt{varloop} on the same program. The top row shows the reference values and their E/A/T classes. Colored letters annotate the traces. In the right column the evaluator supplies the assignment prefixes for $s_1$ and $s_4$. The model generates the intervening \texttt{WORK} lines freely, including the terracotta-highlighted $s_2$ assignment.}
  \label{fig:trace_example}
\end{figure}

\paragraph{Changing the prompt.}
The base model writes every assignment under the full prompt. Under the minimal prompt, it exhausts the 280-token thought budget and answers 949. With the adapter and the same minimal prompt, the first line is already \texttt{s2 = 14}. The model omits the index and selection results, works through the multiplication and returns 54 (Figure~\ref{fig:trace_example}, center).

\paragraph{Changing the available slots.}
In the right column, the evaluator requests $s_1$, skips the dedicated slots for $s_2$ and $s_3$, then opens the scratchpad for $s_4$. The model's first line restores the missing 14. The evaluator removes assignments to earlier steps before submitting the accepted arithmetic lines in the next request. By then, the model has already seen 14 while generating the rest of the scratchpad. An audit of the filtered transcript alone would miss this use of the arithmetic result.

\clearpage
\section{Can a Deeper Core Solve the Problem?}
\label{app:dory}

If the Core had enough layers to finish arithmetic, would another pass let it use the result? \texttt{Dory-4B} has 16 Prelude, 40 Core and 16 Coda sublayers~\citep{dory26}. Each of four passes traverses 20 attention--MLP pairs. Asked for a remainder modulo 7, Dory solves all 73 problems. Asked to use the remainder as a lookup key, it solves just 10 of 73.

\paragraph{What reaches the Coda?}
We first tested each operation in isolation. At the entrance to L56, just after the last Core pass, we exchanged either the two answer slots or the rest of the prompt between problems. Across ten operators, both original first answer tokens were correct in 366 pairs. The top-1 first-token prediction followed the donor in 362 of those pairs after an answer-slot swap and in none after a prefix swap. At the end of the last pass, the answer slots already contain information sufficient for the Coda to recover the leading answer token on nearly all pairs.

\paragraph{What reaches the next Core pass?}
Perhaps the first pass computes the key and the transition to the second pass erases it. We looked for the key on both sides of this transition in 573 chained programs. We probed the ends of the operation and lookup lines and the position that predicts the first answer digit. For comparison, we also probed the answer at that last position when the program ends immediately after the operation.

\begin{table}[H]
\centering\small
\caption{Dory at the digit prediction position. Probes target the result of the specified operation, which becomes an intermediate key in the chained program. We fit five-fold linear ridge probes separately by task and depth, with penalty $0.01$ and the skill metric defined in Appendix~\ref{app:localization}. For carry addition and the maximum of four values we probe the ones digit. Accuracy columns count correct final answers after four passes.}
\label{tab:dory}
\begin{tabular*}{\linewidth}{@{\extracolsep{\fill}}lrrrrr@{}}
\toprule
& \multicolumn{2}{c}{Operation alone} & \multicolumn{3}{c}{Operation followed by lookup}\\
\cmidrule(lr){2-3}\cmidrule(l){4-6}
Operation & Correct & Pass 1 exit & Pass 1 exit & Pass 2 entry & Correct\\
\midrule
Remainder modulo 7 &73/73&0.984&0.032&0.032&10/73\\
Carry addition &120/120&0.933&0.052&0.052&19/100\\
Four-bit XOR &114/120&0.768&0.125&0.125&14/100\\
Addition modulo 23 &90/120&0.518&0.022&0.022&17/100\\
\midrule
Greater than &120/120&1.000&0.535&0.558&88/100\\
Maximum of four &120/120&0.885&0.023&0.034&78/100\\
\bottomrule
\end{tabular*}
\end{table}

For the first four operations, the gap is already visible \emph{before} the first pass hands its state to the next (Table~\ref{tab:dory}). Take carry addition. The ones digit is easy to read when the sum is the final answer. When the sum is a lookup key, the signal is weak at the first exit and stays weak at the second entry. Some coarser information survives. At the end of the arithmetic line, tens-digit skill goes from 0.378 to 0.419. On the comparison control, skill at the same site stays at 0.930 across the transition.

The maximum-of-four task illustrates the limits of this test. Dory answers 78 of 100 chained problems correctly even though the ones digit is hard to read at the answer position. A result may be available elsewhere or in a different form. For the arithmetic tasks, the striking difference is how early the two contexts diverge. A result that is easy to read when the program ends there can already be elusive on the first pass when the program continues.

\clearpage
\section{One Large Table or Two Smaller Ones?}
\label{app:loopie}

\texttt{Loopie-20B} visits each layer twice before moving to the next. We tried running each layer once on ten single-hop questions. The model refused nine of them. With two visits it answered all ten correctly. We therefore keep the native schedule fixed and vary how many times the model must use a lookup result as a key.

\paragraph{More lookups or more rows?}
Each table maps its keys one-to-one to a shuffled list of values. In a chain, those values form the keys of the next table. We draw four answer options from the final table and ask for the letter of the correct option. Each condition uses 60 independently generated questions without demonstrations.

\begin{table}[H]
\centering\small
\caption{\textbf{Loopie-20B on four-choice lookup.} Correct answers out of 60. The left panel fixes the width of each table. The right panel fixes the number of lookups within each row and places the query last. The two panels use separate draws. Bold counts compare 80 total rows.}
\label{tab:loopie_lookup}
\begin{tabular*}{\linewidth}{@{\extracolsep{\fill}}lrrrrr@{\hspace{1.6em}}lrrrr@{}}
\toprule
& \multicolumn{5}{c}{Lookups at four rows per table} & & \multicolumn{4}{c}{Rows per table}\\
\cmidrule(lr){2-6}\cmidrule(l){8-11}
Query & 1 & 2 & 3 & 4 & 5 & Lookups & 4 & 15 & 40 & 80\\
\midrule
First & 52 & 46 & 25 & 21 & 12 & One & 57 & 56 & 57 & \textbf{48}\\
Last  & 56 & 40 & 23 & 10 & 15 & Two & 43 & 37 & \textbf{32} & 32\\
\bottomrule
\end{tabular*}
\end{table}

With the query last, Loopie solves 57 of 60 single lookups in a 40-row table, yet only 15 of 60 chains through five four-row tables. The longer chain has half as many rows. The width sweep in Table~\ref{tab:loopie_lookup} also gives us a comparison at equal total row count. At 80 rows, accuracy falls by 26.7 percentage points from one lookup to two (95\% Newcombe interval for the difference, 9.8--41.6 points). This exploratory comparison holds row count fixed while the second table adds a header and introduces another vocabulary. The prompts average 494 and 542 tokens, respectively.

\paragraph{The same questions across models.}
How does Loopie compare with a model that repeats a whole block? We use a separate set of three- and four-hop questions with 20 rows per table. Both models see the same questions, two demonstrations and five answer options, with the query before the tables. We score the generated letter and also check which option has the highest score when we restrict the choice to the five letters.

\begin{table}[H]
\centering\small
\caption{\textbf{Shared 20-row lookup problems.} Correct out of 50 per depth. Dory repeats its Core block. Loopie repeats each layer. Each row uses the same items within a depth.}
\label{tab:loopie_shared}
\begin{tabular*}{\linewidth}{@{\extracolsep{\fill}}llrrrr@{}}
\toprule
& & \multicolumn{2}{c}{Generated answer} & \multicolumn{2}{c}{Forced choice}\\
\cmidrule(lr){3-4}\cmidrule(l){5-6}
Model & Schedule & 3 hops & 4 hops & 3 hops & 4 hops\\
\midrule
Dory-4B & One pass & 11 & 11 & 11 & 11\\
Dory-4B & Two passes & 26 & 15 & 26 & 15\\
Dory-4B & Four passes & 44 & 24 & 44 & 24\\
Loopie-20B & Two visits per layer & 12 & 11 & 11 & 11\\
\bottomrule
\end{tabular*}
\end{table}

On three-hop questions, four-pass Dory alone answers 34 items correctly and Loopie alone answers two. On four-hop questions these counts are 21 and eight (Table~\ref{tab:loopie_shared}). Varying the pass count within Dory lets us measure how its accuracy changes with depth. The comparison with Loopie also changes the model weights and training history, leaving the contribution of the repetition schedule itself open.

\clearpage
\section{Experimental Hygiene: Confounds in No-CoT Serial-Depth Benchmarks}
\label{app:hygiene}

\begin{figure}[H]
  \centering
  \includegraphics[width=\textwidth]{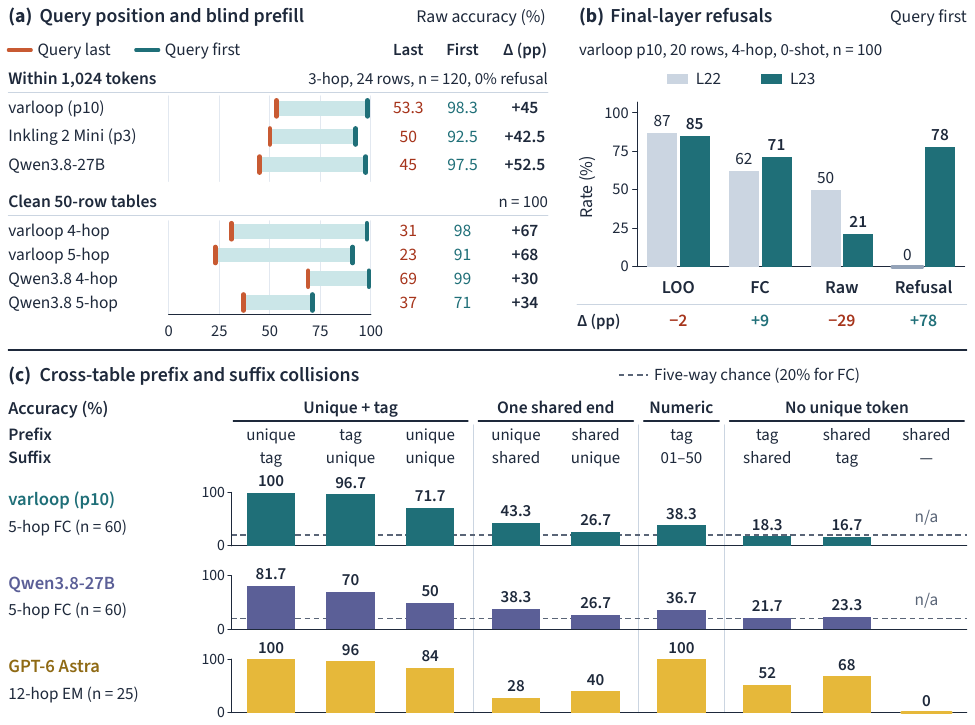}
  \caption{\textbf{Three evaluation confounds in no-CoT pointer chasing.}
  \textbf{(a)} Putting the query first improves accuracy even when all three tables fit within 1,024 tokens.
  \textbf{(b)} On four zero-shot lookups with 20 rows per table, final-layer refusals in \texttt{varloop} reduce raw accuracy while forced-choice (FC) and leave-one-out (LOO) accuracy stay high.
  \textbf{(c)} Each label gives the key prefix and suffix. We vary which tokens are unique to a table, shared across tables or used as table tags (Table~\ref{tab:hygiene_collision}).}
  \label{fig:app_hygiene}
\end{figure}

Measuring no-CoT serial depth on synthetic lookup chains is sensitive to prompt layout, vocabulary sharing, and output gating. Without explicit controls, these confounds can erase a real depth ladder or turn an addressing artifact into an apparent depth limit. Figure~\ref{fig:app_hygiene} and Tables~\ref{tab:hygiene_blind}--\ref{tab:hygiene_refusal} quantify the three main failure modes we encountered and resolved across our protocols.

\subsection{Query Position and Blind Prefill}
\label{app:hygiene_blind}

When the starting key appears \emph{after} the lookup tables (\emph{query-last}), the model processes every table without knowing which entry to trace (\emph{blind prefill}). Even when three 24-row tables fit within \texttt{varloop}'s 1,024-token window, moving the query first raises raw accuracy by $42.5$--$52.5$ percentage points across both looped models and hybrid-attention \texttt{Qwen3.8-27B} (Table~\ref{tab:hygiene_blind}). The gap persists on 50-row tables at four and five hops, though LOO debiasing recovers some of the lost accuracy in \texttt{varloop}.

\begin{table}[H]
\centering\footnotesize
\setlength{\tabcolsep}{4pt}
\caption{Query-last versus query-first accuracy (\%) on matched lookup chains. All 120 three-hop prompts with 24 rows per table fit within 1,024 tokens and elicited no refusals. The 50-row tests use 100 prompts per cell.}
\label{tab:hygiene_blind}
\begin{tabular*}{\linewidth}{@{\extracolsep{\fill}}llrrrrr@{}}
\toprule
Suite & Model & Last Raw & First Raw & $\Delta$ (pp) & Last LOO & First LOO \\
\midrule
24-row 3-hop ($<1{,}024$ tok) & \texttt{varloop} ($p{=}10$) & 53.3 & 98.3 & +45.0 & 63.3 & 98.3 \\
 & \texttt{Inkling 2 Mini} ($p{=}3$) & 50.0 & 92.5 & +42.5 & 50.0 & 93.3 \\
 & \texttt{Qwen3.8-27B} & 45.0 & 97.5 & +52.5 & 47.5 & 97.5 \\
\midrule
Clean 50-row, 4 hops & \texttt{varloop} ($p{=}10$) & 31.0 & 98.0 & +67.0 & 69.0 & 93.0 \\
 & \texttt{Qwen3.8-27B} & 69.0 & 99.0 & +30.0 & 72.0 & 100.0 \\
Clean 50-row, 5 hops & \texttt{varloop} ($p{=}10$) & 23.0 & 91.0 & +68.0 & 49.0 & 89.0 \\
 & \texttt{Qwen3.8-27B} & 37.0 & 71.0 & +34.0 & 38.0 & 76.0 \\
\bottomrule
\end{tabular*}
\end{table}

\paragraph{Table order trade-off.}
For the 50-row chains in Figure~\ref{fig:loop_scaling}a--b we put the query first, list tables in lookup order and give no demonstrations. This lets later tables attend to earlier ones during prefill. Reversing the tables blocks that path and can push early steps outside the local window. For the compact 2D lookups in Figure~\ref{fig:generality}b we use reverse table order, put the starting state last and give three demonstrations.

\subsection{Cross-Table Vocabulary and Prefix/Suffix Collisions}
\label{app:hygiene_collision}

Sharing words across tables makes it harder to identify the right entry. On matched inputs ($n{=}40$ per depth, \texttt{varloop} $p{=}10$), isolating table vocabularies outperforms sharing them by $+87.5$\,pp at two hops ($100\%$ vs.\ $12.5\%$, Holm $p{=}9.3\times 10^{-10}$), $+77.5$\,pp at three hops ($100\%$ vs.\ $22.5\%$, $p{=}9.3\times 10^{-9}$), and $+55.0$\,pp at four hops ($77.5\%$ vs.\ $22.5\%$, $p{=}5.2\times 10^{-5}$). In a separate two-hop control, deleting the downstream row that shares the starting key reduces errors that skip the first lookup by $75.0\%$ in \texttt{varloop} and $87.5\%$ in \texttt{Qwen3-32B}. Forced-choice accuracy after deletion is still only $25\%$ and $31\%$, respectively.

We vary prefix and suffix sharing independently on 50-row query-first tables (Table~\ref{tab:hygiene_collision}).

\begin{itemize}[leftmargin=1.5em, itemsep=1.5pt, topsep=2pt]
  \item \textbf{Table tags help when one word is unique.} Pairing a word unique to one table with a table tag yields $97\%$--$100\%$ on \texttt{varloop} and $96\%$--$100\%$ on \texttt{GPT-6 Astra}. Two unique words yield $72\%$ and $84\%$, respectively.
  \item \textbf{Shared prefixes hurt the two open models more than shared suffixes.} With only the prefix shared across tables, both models solve $16/60$. With only the suffix shared, \texttt{varloop} solves $26/60$ and \texttt{Qwen3.8-27B} solves $23/60$.
  \item \textbf{Shared words with table tags leave both open models near chance.} With shared numeric suffixes they score below $40\%$, while \texttt{GPT-6 Astra} solves $25/25$. On shared words without tags, \texttt{GPT-6 Astra} scores $0/25$.
\end{itemize}

\begin{table}[H]
\centering\small
\caption{Key prefixes and suffixes on 50-row query-first tables. The two open models make five lookups with five answer choices ($n{=}60$, chance $20\%$). \texttt{GPT-6 Astra} makes twelve lookups with open-ended exact match ($n{=}25$, chance $2\%$).}
\label{tab:hygiene_collision}
\begin{tabular*}{\linewidth}{@{\extracolsep{\fill}}llrrr@{}}
\toprule
Key prefix & Key suffix & \texttt{varloop} ($p{=}10$) & \texttt{Qwen3.8-27B} & \texttt{GPT-6 Astra} \\
\midrule
Table-unique & Table tag & 60/60 (100\%) & 49/60 (82\%) & 25/25 (100\%) \\
Table tag & Table-unique & 58/60 (97\%) & 42/60 (70\%) & 24/25 (96\%) \\
Table-unique & Table-unique & 43/60 (72\%) & 30/60 (50\%) & 21/25 (84\%) \\
\midrule
Table-unique & Shared & 26/60 (43\%) & 23/60 (38\%) & 7/25 (28\%) \\
Shared & Table-unique & 16/60 (27\%) & 16/60 (27\%) & 10/25 (40\%) \\
Table tag & Shared numbers (01--50) & 23/60 (38\%) & 22/60 (37\%) & 25/25 (100\%) \\
\midrule
Table tag & Shared & 11/60 (18\%) & 13/60 (22\%) & 13/25 (52\%) \\
Shared & Table tag & 10/60 (17\%) & 14/60 (23\%) & 17/25 (68\%) \\
\multicolumn{2}{l}{Shared word without a table tag} & --- & --- & 0/25 (0\%) \\
\bottomrule
\end{tabular*}
\end{table}

\noindent\textbf{Tokenizer and delimiter checks.}
Because subword tokenizers split compound identifiers like \texttt{Delta-01} or \texttt{K0} into multiple tokens, we audit actual first-token IDs across tables under each model's tokenizer. Formatting separators are equally critical: stripping key--value delimiters (\texttt{:} or \texttt{->}) into space-separated text dropped \texttt{Qwen3.8-27B} on compact three-hop tables from $100\%$ to the $20\%$ chance floor, and restoring delimiters immediately recovered full accuracy.

\subsection{Final-Layer Refusal Gating and Core Hygiene Checks}
\label{app:hygiene_refusal}

Final-layer refusals can obscure how much of a lookup chain the model has solved. On 100 zero-shot, query-first problems with four 20-row tables, all prompts fit within 1,024 tokens. From L22 to L23 in ten-pass \texttt{varloop}, refusals rise from $0\%$ to $78\%$ and raw accuracy falls from $50\%$ to $21\%$. Forced-choice accuracy rises from $62\%$ to $71\%$ and LOO accuracy changes from $87\%$ to $85\%$ (Table~\ref{tab:hygiene_refusal}).

\begin{table}[H]
\centering\small
\caption{Four zero-shot lookups with 20 rows per table ($n{=}100$). Arrows compare the penultimate layer (L22) with the final layer (L23).}
\label{tab:hygiene_refusal}
\begin{tabular*}{\linewidth}{@{\extracolsep{\fill}}lrrrrr@{}}
\toprule
Model & Over 1,024 tok & Raw (\%) & FC (\%) & LOO (\%) & Refusal (\%) \\
\midrule
\texttt{varloop} ($p{=}10$) & 0 & $50 \to 21$ & $62 \to 71$ & $87 \to 85$ & $0 \to 78$ \\
\texttt{Inkling 2 Mini} ($p{=}3$) & 0 & $49 \to 53$ & $50 \to 62$ & $67 \to 68$ & $1 \to 19$ \\
\bottomrule
\end{tabular*}
\end{table}

For these lookup controls we compare raw, forced-choice and LOO accuracy and track refusals. In local runs we disable prefix caching and check each model's no-thinking template and tokenization at the \texttt{Answer:} boundary. For activation swaps, replacing a state with itself must reproduce the original output exactly (maximum absolute difference zero).

\clearpage
\section{Does Reversal Blocking Require Arithmetic?}
\label{app:nl_bridge}
\begingroup
\setlength{\intextsep}{6pt}
\captionsetup[table]{font=small}

We expand on the cobalt and krypton example in Section~\ref{sec:reversal_blocking}. We ask for direct answers in English, first pairing element retrieval with arithmetic and then with letter counting or symbol construction.

\subsection{From a Dictionary to the Periodic Table}

Add 9 to the atomic number of cobalt. Here retrieval comes first ($\text{cobalt}\to 27\to 36$). Now name the element with atomic number $27+9$. The same sum, 36, becomes the key to retrieve \emph{krypton}. All ten models know the first 36 elements by name and number, scoring $36/36$ in each direction.

We repeat the second question with a reference table. These comparisons are exploratory since reversing the order also changes the requested answer from a number to a name.

\begin{table}[H]
\centering
\caption{\textbf{Arithmetic and element retrieval.} Correct out of 12 per column. S = calculation alone, F = retrieval first, L = retrieval last from memory, + = retrieval last with a table. For three- and four-digit subtraction both operands exceed 36, so we omit F. Tables cover atomic numbers 1--36 (1--22 for products modulo 23).}
\label{tab:nl_elements}
\footnotesize
\setlength{\tabcolsep}{2.5pt}
\begin{tabular*}{\linewidth}{@{\extracolsep{\fill}}l*{18}{r}@{}}
\toprule
& \multicolumn{4}{c}{Carry add.} & \multicolumn{4}{c}{2-digit sub.} & \multicolumn{4}{c}{$xy\bmod 23$} & \multicolumn{3}{c}{3-digit sub.} & \multicolumn{3}{c}{4-digit sub.}\\
\cmidrule(lr){2-5}\cmidrule(lr){6-9}\cmidrule(lr){10-13}\cmidrule(lr){14-16}\cmidrule(lr){17-19}
Model & S & F & L & + & S & F & L & + & S & F & L & + & S & L & + & S & L & +\\
\midrule
Qwen3.5-122B & 12 & 10 & 0 & 0 & 12 & 5 & 1 & 0 & 1 & 0 & 0 & 0 & 12 & 1 & 0 & 12 & 1 & 1 \\
Qwen3.5-397B & 12 & 12 & 1 & 2 & 12 & 12 & 3 & 6 & 5 & 0 & 0 & 0 & 12 & 5 & 2 & 12 & 6 & 4 \\
Qwen3.8-Flash & 12 & 12 & 0 & 0 & 12 & 5 & 0 & 0 & 0 & 0 & 0 & 1 & 12 & 0 & 0 & 12 & 0 & 0 \\
Qwen4-Max & 12 & 12 & 5 & 6 & 12 & 12 & 3 & 7 & 11 & 5 & 0 & 1 & 12 & 2 & 3 & 12 & 1 & 2 \\
MiniMax-M3 & 12 & 10 & 0 & 0 & 12 & 4 & 1 & 1 & 7 & 0 & 0 & 1 & 12 & 1 & 1 & 12 & 0 & 0 \\
GLM-5.2 & 12 & 12 & 2 & 1 & 12 & 2 & 1 & 2 & 4 & 0 & 0 & 0 & 12 & 1 & 2 & 12 & 1 & 2 \\
DeepSeek-V4.1-Flash & 12 & 12 & 2 & 9 & 12 & 12 & 2 & 8 & 10 & 0 & 0 & 2 & 12 & \textbf{0} & \textbf{12} & 12 & \textbf{0} & \textbf{12} \\
DeepSeek-V4-Pro & 12 & 12 & 9 & 5 & 12 & 12 & 5 & 10 & 8 & 1 & 1 & 0 & 12 & 11 & 8 & 12 & 9 & 7 \\
Kimi-K3 & 12 & 12 & 11 & 12 & 12 & 12 & 12 & 12 & 12 & 6 & 3 & 2 & 12 & 12 & 12 & 12 & 10 & 12 \\
GPT-6-Sol & 12 & 12 & 12 & 12 & 12 & 12 & 12 & 12 & 12 & 12 & 6 & 8 & 12 & 12 & 12 & 12 & 12 & 12 \\
\bottomrule
\end{tabular*}
\end{table}

All ten models solve all twelve additions alone. Nine score lower when retrieval comes last from memory, and GPT-6-Sol scores $12/12$ in both orders. For the first three operations in Table~\ref{tab:nl_elements}, we compare retrieval-last accuracy with accuracy on the same operation family followed by a dictionary lookup in code (10 or 30 programs per cell). Pooling the 30 model--operation pairs gives Pearson's $r=0.91$ with a table and $0.78$ from memory.

\subsection{When Does Supplying the Table Help?}

DeepSeek-V4.1-Flash knows that $501-469=32$ and that element 32 is germanium. Asked for element $501-469$, it answers \emph{beryllium}. Supplying the table restores \emph{germanium} and raises accuracy from $0/12$ to $12/12$ on both longer subtraction sets. On three-digit subtraction, DeepSeek-V4-Pro goes the other way, from $11/12$ to $8/12$.

\begin{table}[H]
\centering
\caption{\textbf{A separate set of modular arithmetic questions.} Counts out of 12 as in Table~\ref{tab:nl_elements}. For products modulo 37, $y$ ranges from 11 to 36 or, in the last group, from 41 to 89.}
\label{tab:nl_harder}
\footnotesize
\setlength{\tabcolsep}{3pt}
\begin{tabular*}{\linewidth}{@{\extracolsep{\fill}}l*{16}{r}@{}}
\toprule
& \multicolumn{4}{c}{$xy\bmod 23$} & \multicolumn{4}{c}{$xy\bmod 37$} & \multicolumn{4}{c}{$(x^2+y)\bmod 37$} & \multicolumn{4}{c}{$xy\bmod 37$, large $y$}\\
\cmidrule(lr){2-5}\cmidrule(lr){6-9}\cmidrule(lr){10-13}\cmidrule(lr){14-17}
Model & S & F & L & + & S & F & L & + & S & F & L & + & S & F & L & +\\
\midrule
GPT-6-Sol & 12 & 12 & 2 & 5 & 12 & 12 & 0 & 1 & 12 & 9 & 1 & 1 & 11 & 9 & 0 & 0 \\
GPT-6.1-Sol & 12 & 12 & 8 & 9 & 12 & 12 & 4 & 5 & 12 & 12 & 2 & 6 & 12 & 12 & 3 & 6 \\
GPT-6.2-Sol & 12 & 12 & 12 & 11 & 12 & 12 & 12 & 11 & 12 & 11 & 5 & 9 & 12 & 12 & 5 & 9 \\
GPT-6-Astra & 12 & 12 & 10 & 10 & 12 & 12 & 8 & 9 & 12 & 12 & 10 & 10 & 12 & 12 & 4 & 9 \\
GPT-6.2-Astra & 12 & 12 & 12 & 12 & 12 & 12 & 12 & 12 & 12 & 12 & 12 & 12 & 12 & 12 & 12 & 12 \\
\bottomrule
\end{tabular*}
\end{table}

Does a harder calculation expose the same gap in models that solved the additions? On the smaller products modulo 37 (Table~\ref{tab:nl_harder}), GPT-6-Sol scores $12/12$ with retrieval first and $0/12$ with retrieval last from memory. GPT-6.2-Astra solves all 48 retrieval-last items from memory.

\clearpage
\endgroup
\subsection{From Counting Letters to Spelling Symbols}
\label{app:nl_letters}

We first replace arithmetic with word length. With retrieval first, we ask how many letters are in the English name of element 3 (\emph{lithium}). With retrieval last, we ask which element has an atomic number equal to the length of \emph{kitchen}. Now seven is the key to \emph{nitrogen}. Qwen4-Max counts all twelve words correctly on their own. It solves eleven items with retrieval first and six with retrieval last (Table~\ref{tab:nl_letters}).

We can remove numbers altogether by using chemical symbols. All six models tested here give the correct English name for each of 29 symbols and the correct symbol for each name. Can they still name the element when they have to assemble the symbol themselves?

\begin{table}[H]
\centering
\caption{\textbf{Where chromium becomes curium.} Four separate prompts to Qwen4-Max, shortened here. The last prompt supplies a list of symbol--name pairs. The responses are verbatim.}
\label{tab:nl_chromium}
\small
\begin{tabularx}{\linewidth}{@{}Xll@{}}
\toprule
Question & Expected & Response\\
\midrule
Combine the last letters of \emph{music} and \emph{river} in order. & \texttt{Cr} & \texttt{Cr}\\
What is the full English name of the element \texttt{Cr}? & Chromium & Chromium\\
Which element do the last letters of \emph{music} and \emph{river} identify? & Chromium & \textbf{Curium}\\
Same question with the reference table. & Chromium & Chromium\\
\bottomrule
\end{tabularx}
\end{table}

To put retrieval first, we give the model a symbol and ask it to use the element's English name as the first word. For instance, the last letters of the element named by \texttt{Ti} (\emph{titanium}) and \emph{ocean} give \texttt{Mn}. In this order the answer can be any two-letter code. In the other order, the two words always yield a real symbol and the answer is an element name.

\begin{table}[H]
\centering
\caption{\textbf{Retrieval and spelling.} Correct out of 12. S = spelling task alone, F = retrieval first, L = retrieval last from memory, + = retrieval last with a table. Words for counting have 7--11 letters. Reference tables list elements 1--15 or 27 two-letter symbols. The last group takes the second word's final letter first. Dashes mark untested conditions.}
\label{tab:nl_letters}
\footnotesize
\setlength{\tabcolsep}{2.6pt}
\begin{tabular*}{\linewidth}{@{\extracolsep{\fill}}l*{16}{r}@{}}
\toprule
& \multicolumn{4}{c}{Word length} & \multicolumn{4}{c}{First letters} & \multicolumn{4}{c}{Last letters} & \multicolumn{4}{c}{Last, reversed}\\
\cmidrule(lr){2-5}\cmidrule(lr){6-9}\cmidrule(lr){10-13}\cmidrule(lr){14-17}
Model & S & F & L & + & S & F & L & + & S & F & L & + & S & F & L & +\\
\midrule
Qwen3.5-122B & 11 & 3 & 2 & 1 & 12 & 0 & 7 & 6 & 9 & 1 & 1 & 1 & 3 & 1 & 4 & 0 \\
Qwen3.5-397B & 11 & 6 & 5 & 5 & \multicolumn{4}{c}{---} & \multicolumn{4}{c}{---} & \multicolumn{4}{c}{---} \\
Qwen3.8-Flash & 12 & 4 & 1 & 0 & \multicolumn{4}{c}{---} & \multicolumn{4}{c}{---} & \multicolumn{4}{c}{---} \\
Qwen4-Max & 12 & 11 & 6 & 6 & 12 & 2 & 10 & 10 & 12 & \textbf{9} & \textbf{4} & \textbf{8} & 12 & 6 & 5 & 8 \\
MiniMax-M3 & 12 & 2 & 1 & 2 & 12 & 2 & 8 & 12 & 6 & 0 & 2 & 2 & 5 & 0 & 3 & 3 \\
GLM-5.2 & 12 & 9 & 2 & 0 & \multicolumn{4}{c}{---} & \multicolumn{4}{c}{---} & \multicolumn{4}{c}{---} \\
DeepSeek-V4.1-Flash & 12 & 3 & 4 & 4 & 12 & 1 & 9 & 12 & 6 & 1 & 2 & 5 & 4 & 1 & 1 & 7 \\
DeepSeek-V4-Pro & 11 & 8 & 4 & 3 & 12 & 2 & 12 & 10 & 1 & 3 & 5 & 6 & 0 & 1 & 2 & 7 \\
Kimi-K3 & 12 & 11 & 11 & 11 & \multicolumn{4}{c}{---} & \multicolumn{4}{c}{---} & \multicolumn{4}{c}{---} \\
GPT-6-Sol & 12 & 12 & 11 & 11 & 12 & 9 & 12 & 12 & 12 & 9 & 12 & 12 & 12 & 10 & 9 & 11 \\
\bottomrule
\end{tabular*}
\end{table}

For Qwen4-Max, the drop seen on addition recurs when a symbol serves as the key. It assembles all twelve final-letter codes in isolation, scores $9/12$ with retrieval first and $4/12$ with retrieval last, and recovers to $8/12$ with a table (Tables~\ref{tab:nl_chromium} and~\ref{tab:nl_letters}). GPT-6-Sol shows the opposite ordering ($9/12$ versus $12/12$). The other four models make at least three errors just extracting the letters.

\paragraph{Scoring.}
Of 5,892 recorded responses including fact checks, six violated the direct-answer protocol. We scored all six as incorrect. Two reported nonzero reasoning tokens. In another, Qwen4-Max gave \texttt{Au} and then \texttt{Gold} on separate lines, revealing the intermediate symbol. The separate evaluation in Table~\ref{tab:nl_harder} logged one retry on 239 of 1,320 items including fact checks. All final responses in that evaluation reported zero reasoning tokens.


\begin{thebibliography}{57}
\providecommand{\natexlab}[1]{#1}
\providecommand{\url}[1]{\texttt{#1}}
\expandafter\ifx\csname urlstyle\endcsname\relax
  \providecommand{\doi}[1]{doi: #1}\else
  \providecommand{\doi}{doi: \begingroup \urlstyle{rm}\Url}\fi

\bibitem[Agrawal(2026)]{agrawal2026passes}
Divyansh Agrawal.
\newblock Looped models can hide reasoning in their passes.
\newblock Research blog, December 2026.
\newblock URL \url{https://divagr.com/blog/looped-models-can-hide-reasoning-in-their-loops}.

\bibitem[Alain \& Bengio(2017)Alain and Bengio]{alain2017understanding}
Guillaume Alain and Yoshua Bengio.
\newblock Understanding intermediate layers using linear classifier probes.
\newblock In \emph{International Conference on Learning Representations (Workshop Track)}, 2017.
\newblock URL \url{https://arxiv.org/abs/1610.01644}.

\bibitem[Baker et~al.(2025)Baker, Huizinga, Gao, Dou, Guan, Madry, Zaremba, Pachocki, and Farhi]{baker25}
Bowen Baker, Joost Huizinga, Leo Gao, Zehao Dou, Melody~Y. Guan, Aleksander Madry, Wojciech Zaremba, Jakub Pachocki, and David Farhi.
\newblock Monitoring reasoning models for misbehavior and the risks of promoting obfuscation, 2025.
\newblock URL \url{https://arxiv.org/abs/2503.11926}.

\bibitem[Belrose et~al.(2023)Belrose, Furman, Smith, Halawi, Ostrovsky, McKinney, Biderman, and Steinhardt]{belrose2023eliciting}
Nora Belrose, Zach Furman, Logan Smith, Danny Halawi, Igor Ostrovsky, Lev McKinney, Stella Biderman, and Jacob Steinhardt.
\newblock Eliciting latent predictions from transformers with the tuned lens.
\newblock \emph{arXiv preprint arXiv:2303.08112v1}, 2023.
\newblock URL \url{https://arxiv.org/abs/2303.08112v1}.

\bibitem[Biran et~al.(2024)Biran, Gottesman, Yang, Geva, and Globerson]{biran24}
Eden Biran, Daniela Gottesman, Sohee Yang, Mor Geva, and Amir Globerson.
\newblock Hopping too late: Exploring the limitations of large language models on multi-hop queries.
\newblock In \emph{Proceedings of the 2024 Conference on Empirical Methods in Natural Language Processing}, pp.\  14113--14130, 2024.
\newblock \doi{10.18653/v1/2024.emnlp-main.781}.
\newblock URL \url{https://aclanthology.org/2024.emnlp-main.781/}.

\bibitem[Brown-Cohen et~al.(2026)Brown-Cohen, Lindner, and Shah]{browncohen26}
Jonah Brown-Cohen, David Lindner, and Rohin Shah.
\newblock Quantifying the necessity of chain of thought through opaque serial depth, 2026.
\newblock URL \url{https://arxiv.org/abs/2603.09786}.

\bibitem[Chandradevan \& Ghosh(2026)Chandradevan and Ghosh]{chandradevan26}
Ramraj Chandradevan and Sayontan Ghosh.
\newblock Depth without composition: Why pretrained looped language models fail latent two-hop reasoning, 2026.
\newblock URL \url{https://arxiv.org/abs/2612.17704}.

\bibitem[{DeepSeek-AI}(2026)]{deepseek2026v4}
{DeepSeek-AI}.
\newblock {DeepSeek-V4}: Towards highly efficient million-token context intelligence.
\newblock \emph{arXiv preprint arXiv:2606.19348}, 2026.
\newblock URL \url{https://arxiv.org/abs/2606.19348}.

\bibitem[Dehghani et~al.(2019)Dehghani, Gouws, Vinyals, Uszkoreit, and Kaiser]{dehghani19}
Mostafa Dehghani, Stephan Gouws, Oriol Vinyals, Jakob Uszkoreit, and {\L}ukasz Kaiser.
\newblock Universal transformers.
\newblock In \emph{International Conference on Learning Representations}, 2019.
\newblock URL \url{https://arxiv.org/abs/1807.03819}.

\bibitem[Feng et~al.(2023)Feng, Zhang, Gu, Ye, He, and Wang]{feng23}
Guhao Feng, Bohang Zhang, Yuntian Gu, Haotian Ye, Di~He, and Liwei Wang.
\newblock Towards revealing the mystery behind chain of thought: A theoretical perspective.
\newblock In \emph{Advances in Neural Information Processing Systems}, volume~36, 2023.
\newblock URL \url{https://arxiv.org/abs/2305.15408}.

\bibitem[Fishman et~al.(2026)Fishman, Sun, Acharya, Ladhak, Chmiel, Akle~Serano, Banner, Ginsburg, and Puvvada]{dory26}
Maxim Fishman, Simeng Sun, Shantanu Acharya, Faisal Ladhak, Brian Chmiel, Santiago Akle~Serano, Ron Banner, Boris Ginsburg, and Krishna~C. Puvvada.
\newblock {Dory1.0-4B}: A looped normalized-{GPT}, 2026.
\newblock URL \url{https://arxiv.org/abs/2611.03998}.

\bibitem[Fu et~al.(2026)Fu, Guo, Wang, Zhu, Lee, Jiao, Russell, and Mei]{fu26}
Hengyu Fu, Tianyu Guo, Zixuan Wang, Hanlin Zhu, Jason~D. Lee, Jiantao Jiao, Stuart Russell, and Song Mei.
\newblock {DiscoLoop}: Looping discrete embeddings and continuous hidden states for multi-hop reasoning.
\newblock In \emph{Advances in Neural Information Processing Systems}, 2026.
\newblock URL \url{https://arxiv.org/abs/2607.00341}.

\bibitem[Gao et~al.(2026)Gao, Chen, Xiao, Yang, Tao, Zhou, and Dai]{loopie26}
Zitian Gao, Yilong Chen, Yihao Xiao, Xinyu Yang, Ran Tao, Joey Zhou, and Bryan Dai.
\newblock Loop the {Loopies}!, 2026.
\newblock URL \url{https://arxiv.org/abs/2607.16051}.

\bibitem[Geiping et~al.(2025)Geiping, McLeish, Jain, Kirchenbauer, Singh, Bartoldson, Kailkhura, Bhatele, and Goldstein]{geiping25}
Jonas Geiping, Sean McLeish, Neel Jain, John Kirchenbauer, Siddharth Singh, Brian~R. Bartoldson, Bhavya Kailkhura, Abhinav Bhatele, and Tom Goldstein.
\newblock Scaling up test-time compute with latent reasoning: A recurrent depth approach.
\newblock In \emph{Advances in Neural Information Processing Systems}, volume~38, 2025.
\newblock \doi{10.52202/085713-1380}.
\newblock URL \url{https://proceedings.neurips.cc/paper_files/paper/2025/hash/3b01972cf31e6fa0fe29e4b8b5c2a0a1-Abstract-Conference.html}.

\bibitem[{Gemma Team}(2026)]{gemma4}
{Gemma Team}.
\newblock {Gemma 4} technical report, 2026.
\newblock URL \url{https://arxiv.org/abs/2607.02770}.

\bibitem[Giannou et~al.(2023)Giannou, Rajput, Sohn, Lee, Lee, and Papailiopoulos]{giannou23}
Angeliki Giannou, Shashank Rajput, Jy-Yong Sohn, Kangwook Lee, Jason~D. Lee, and Dimitris Papailiopoulos.
\newblock Looped transformers as programmable computers.
\newblock In \emph{Proceedings of the 40th International Conference on Machine Learning}, volume 202 of \emph{Proceedings of Machine Learning Research}, pp.\  11398--11442. PMLR, 2023.
\newblock URL \url{https://proceedings.mlr.press/v202/giannou23a.html}.

\bibitem[Goyal et~al.(2024)Goyal, Ji, Rawat, Menon, Kumar, and Nagarajan]{goyal2024pause}
Sachin Goyal, Ziwei Ji, Ankit~Singh Rawat, Aditya~Krishna Menon, Sanjiv Kumar, and Vaishnavh Nagarajan.
\newblock Think before you speak: Training language models with pause tokens.
\newblock In \emph{International Conference on Learning Representations}, 2024.
\newblock URL \url{https://arxiv.org/abs/2310.02226}.

\bibitem[Guilhot et~al.(2026)Guilhot, Blayney, and Dong]{guilhot26}
Quentin Guilhot, Hugh Blayney, and Xiaowen Dong.
\newblock Depth is not enough: Compositional generalization in looped transformers, 2026.
\newblock URL \url{https://arxiv.org/abs/2612.12889}.

\bibitem[Haas et~al.(2025)Haas, Yona, D'Antonio, Goldshtein, and Das]{haas2025verified}
Lukas Haas, Gal Yona, Giovanni D'Antonio, Sasha Goldshtein, and Dipanjan Das.
\newblock {SimpleQA Verified}: A reliable factuality benchmark to measure parametric knowledge.
\newblock \emph{arXiv preprint arXiv:2509.07968}, 2025.
\newblock URL \url{https://arxiv.org/abs/2509.07968}.

\bibitem[Hao et~al.(2025)Hao, Sukhbaatar, Su, Li, Hu, Weston, and Tian]{hao25}
Shibo Hao, Sainbayar Sukhbaatar, DiJia Su, Xian Li, Zhiting Hu, Jason Weston, and Yuandong Tian.
\newblock Training large language models to reason in a continuous latent space.
\newblock In \emph{Conference on Language Modeling}, 2025.
\newblock URL \url{https://arxiv.org/abs/2412.06769}.

\bibitem[Hu et~al.(2022)Hu, Shen, Wallis, Allen-Zhu, Li, Wang, Wang, and Chen]{lora22}
Edward~J. Hu, Yelong Shen, Phillip Wallis, Zeyuan Allen-Zhu, Yuanzhi Li, Shean Wang, Lu~Wang, and Weizhu Chen.
\newblock {LoRA}: Low-rank adaptation of large language models.
\newblock In \emph{International Conference on Learning Representations}, 2022.
\newblock URL \url{https://arxiv.org/abs/2106.09685}.

\bibitem[Kantamneni \& Tegmark(2025)Kantamneni and Tegmark]{kantamneni2025trigonometry}
Subhash Kantamneni and Max Tegmark.
\newblock Language models use trigonometry to do addition, 2025.
\newblock URL \url{https://arxiv.org/abs/2502.00873}.

\bibitem[Korbak et~al.(2025)Korbak, Balesni, Barnes, Bengio, Benton, Bloom, Chen, Cooney, Dafoe, Dragan, Emmons, Evans, Farhi, Greenblatt, Hendrycks, Hobbhahn, Hubinger, Irving, Jenner, Kokotajlo, Krakovna, Legg, Lindner, Luan, M{\k{a}}dry, Michael, Nanda, Orr, Pachocki, Perez, Phuong, Roger, Saxe, Shlegeris, Soto, Steinberger, Wang, Zaremba, Baker, Shah, and Mikulik]{korbak25}
Tomek Korbak, Mikita Balesni, Elizabeth Barnes, Yoshua Bengio, Joe Benton, Joseph Bloom, Mark Chen, Alan Cooney, Allan Dafoe, Anca Dragan, Scott Emmons, Owain Evans, David Farhi, Ryan Greenblatt, Dan Hendrycks, Marius Hobbhahn, Evan Hubinger, Geoffrey Irving, Erik Jenner, Daniel Kokotajlo, Victoria Krakovna, Shane Legg, David Lindner, David Luan, Aleksander M{\k{a}}dry, Julian Michael, Neel Nanda, Dave Orr, Jakub Pachocki, Ethan Perez, Mary Phuong, Fabien Roger, Joshua Saxe, Buck Shlegeris, Mart{\'i}n Soto, Eric Steinberger, Jasmine Wang, Wojciech Zaremba, Bowen Baker, Rohin Shah, and Vlad Mikulik.
\newblock Chain of thought monitorability: A new and fragile opportunity for {AI} safety, 2025.
\newblock URL \url{https://arxiv.org/abs/2507.11473}.

\bibitem[Lindner et~al.(2023)Lindner, Kram{\'a}r, Farquhar, Rahtz, McGrath, and Mikulik]{lindner23}
David Lindner, J{\'a}nos Kram{\'a}r, Sebastian Farquhar, Matthew Rahtz, Thomas McGrath, and Vladimir Mikulik.
\newblock {Tracr}: Compiled transformers as a laboratory for interpretability.
\newblock In \emph{Advances in Neural Information Processing Systems}, volume~36, 2023.
\newblock URL \url{https://arxiv.org/abs/2301.05062}.

\bibitem[Lindsey et~al.(2025)Lindsey, Gurnee, Ameisen, Chen, Pearce, Turner, Citro, Abrahams, Carter, Hosmer, Marcus, Sklar, Templeton, Bricken, McDougall, Cunningham, Henighan, Jermyn, Jones, Persic, Qi, Thompson, Zimmerman, Rivoire, Conerly, Olah, and Batson]{lindsey2025biology}
Jack Lindsey, Wes Gurnee, Emmanuel Ameisen, Brian Chen, Adam Pearce, Nicholas~L. Turner, Craig Citro, David Abrahams, Shan Carter, Basil Hosmer, Jonathan Marcus, Michael Sklar, Adly Templeton, Trenton Bricken, Callum McDougall, Hoagy Cunningham, Thomas Henighan, Adam Jermyn, Andy Jones, Andrew Persic, Zhenyi Qi, T.~Ben Thompson, Sam Zimmerman, Kelley Rivoire, Thomas Conerly, Chris Olah, and Joshua Batson.
\newblock On the biology of a large language model.
\newblock Transformer Circuits Thread, March 2025.
\newblock URL \url{https://www.transformer-circuits.pub/2025/attribution-graphs/biology.html}.

\bibitem[Lu et~al.(2025)Lu, Yang, Lee, Li, and Liu]{lu25}
Wenquan Lu, Yuechuan Yang, Kyle Lee, Yanshu Li, and Enqi Liu.
\newblock Latent chain-of-thought? decoding the depth-recurrent transformer.
\newblock In \emph{First Workshop on the Application of LLM Explainability to Reasoning and Planning at COLM}, 2025.
\newblock URL \url{https://arxiv.org/abs/2507.02199}.

\bibitem[Meng et~al.(2022)Meng, Bau, Andonian, and Belinkov]{meng2022locating}
Kevin Meng, David Bau, Alex Andonian, and Yonatan Belinkov.
\newblock Locating and editing factual associations in {GPT}.
\newblock In \emph{Advances in Neural Information Processing Systems}, 2022.
\newblock URL \url{https://arxiv.org/abs/2202.05262}.

\bibitem[Merrill \& Sabharwal(2023)Merrill and Sabharwal]{merrill23}
William Merrill and Ashish Sabharwal.
\newblock The parallelism tradeoff: Limitations of log-precision transformers.
\newblock \emph{Transactions of the Association for Computational Linguistics}, 11:\penalty0 531--545, 2023.
\newblock \doi{10.1162/tacl_a_00562}.
\newblock URL \url{https://aclanthology.org/2023.tacl-1.31/}.

\bibitem[Merrill \& Sabharwal(2024)Merrill and Sabharwal]{merrill24}
William Merrill and Ashish Sabharwal.
\newblock The expressive power of transformers with chain of thought.
\newblock In \emph{International Conference on Learning Representations}, 2024.
\newblock URL \url{https://arxiv.org/abs/2310.07923}.

\bibitem[Nanda(2026)]{nanda26}
Neel Nanda.
\newblock {Astra} can do a concerning amount with no chain of thought.
\newblock AI Alignment Forum, September 2026.
\newblock URL \url{https://www.alignmentforum.org/posts/eRmzz8J8Qkzqvzrgg/astra-can-do-a-concerning-amount-with-no-chain-of-thought}.

\bibitem[Nanda et~al.(2023)Nanda, Chan, Lieberum, Smith, and Steinhardt]{nanda2023progress}
Neel Nanda, Lawrence Chan, Tom Lieberum, Jess Smith, and Jacob Steinhardt.
\newblock Progress measures for grokking via mechanistic interpretability.
\newblock In \emph{International Conference on Learning Representations}, 2023.
\newblock URL \url{https://arxiv.org/abs/2301.05217}.

\bibitem[{OpenAI}(2026)]{astra26}
{OpenAI}.
\newblock {GPT-6 Astra} system card.
\newblock OpenAI Deployment Safety Hub, September 2026.
\newblock URL \url{https://deploymentsafety.openai.com/gpt-6-astra}.

\bibitem[Pfau et~al.(2024)Pfau, Merrill, and Bowman]{pfau2024dots}
Jacob Pfau, William Merrill, and Samuel~R. Bowman.
\newblock Let's think dot by dot: Hidden computation in transformer language models.
\newblock \emph{arXiv preprint arXiv:2404.15758}, 2024.
\newblock URL \url{https://arxiv.org/abs/2404.15758}.

\bibitem[{Qwen Team}(2026{\natexlab{a}})]{qwen2026max}
{Qwen Team}.
\newblock {Qwen4-Max}: Your new teammate has arrived.
\newblock Qwen Blog, November 2026{\natexlab{a}}.
\newblock URL \url{https://qwen.ai/blog?id=qwen4-max}.

\bibitem[{Qwen Team}(2026{\natexlab{b}})]{qwen2026q35}
{Qwen Team}.
\newblock {Qwen3.5}: Towards native multimodal agents.
\newblock Qwen Blog, 2026{\natexlab{b}}.
\newblock URL \url{https://qwen.ai/blog?id=qwen3.5}.

\bibitem[{Qwen Team}(2026{\natexlab{c}})]{qwen2026q36}
{Qwen Team}.
\newblock {Qwen3.6-35B-A3B}: Agentic coding power, now open to all.
\newblock Qwen Blog, 2026{\natexlab{c}}.
\newblock URL \url{https://qwen.ai/blog?id=qwen3.6-35b-a3b}.

\bibitem[{Qwen Team}(2026{\natexlab{d}})]{qwen2026q4}
{Qwen Team}.
\newblock {Qwen4-35B-A3B}.
\newblock Hugging Face model card, 2026{\natexlab{d}}.
\newblock URL \url{https://huggingface.co/Qwen/Qwen4-35B-A3B}.

\bibitem[{Qwen Team}(2026{\natexlab{e}})]{qwen38}
{Qwen Team}.
\newblock {Qwen3.8-27B}.
\newblock Hugging Face model card, 2026{\natexlab{e}}.
\newblock URL \url{https://huggingface.co/Qwen/Qwen3.8-27B}.

\bibitem[Rein et~al.(2024)Rein, Hou, Stickland, Petty, Pang, Dirani, Michael, and Bowman]{gpqa24}
David Rein, Betty~Li Hou, Asa~Cooper Stickland, Jackson Petty, Richard~Yuanzhe Pang, Julien Dirani, Julian Michael, and Samuel~R. Bowman.
\newblock {GPQA}: A graduate-level google-proof {Q\&A} benchmark.
\newblock In \emph{Conference on Language Modeling}, 2024.
\newblock URL \url{https://arxiv.org/abs/2311.12022}.

\bibitem[Saunshi et~al.(2025)Saunshi, Dikkala, Li, Kumar, and Reddi]{saunshi25}
Nikunj Saunshi, Nishanth Dikkala, Zhiyuan Li, Sanjiv Kumar, and Sashank~J. Reddi.
\newblock Reasoning with latent thoughts: On the power of looped transformers.
\newblock In \emph{International Conference on Learning Representations}, 2025.
\newblock URL \url{https://arxiv.org/abs/2502.17416}.

\bibitem[Snell et~al.(2025)Snell, Lee, Xu, and Kumar]{snell25}
Charlie Snell, Jaehoon Lee, Kelvin Xu, and Aviral Kumar.
\newblock Scaling {LLM} test-time compute optimally can be more effective than scaling parameters for reasoning.
\newblock In \emph{International Conference on Learning Representations}, 2025.
\newblock URL \url{https://proceedings.iclr.cc/paper_files/paper/2025/hash/1b623663fd9b874366f3ce019fdfdd44-Abstract-Conference.html}.

\bibitem[Takehi et~al.(2026)Takehi, Teoh, Zhang, and Khattab]{takehi2026weightspace}
Rikiya Takehi, Jayden Teoh, Alex Zhang, and Omar Khattab.
\newblock {Sparks of Weight-Space Programming: LLMs can natively read \& write neural network weights}.
\newblock \url{https://rikiyat.github.io/blog/weight-space-programming/}, November 2026.
\newblock Blog post.

\bibitem[{Tencent}(2026)]{tencent2026hy4}
{Tencent}.
\newblock Tencent launches {Hy4}, joining the ranks of the world's leading open-source {AI} models.
\newblock Official release announcement, November 2026.
\newblock URL \url{https://www.tencent.com/tencent-launches-hy4-joining-the-ranks-of-the-worlds-leading-open-source-ai-models/}.

\bibitem[{Thinking Machines Lab}(2026{\natexlab{a}})]{tml2026mini}
{Thinking Machines Lab}.
\newblock {Inkling 2 Mini} model card.
\newblock Model card, November 2026{\natexlab{a}}.
\newblock URL \url{https://thinkingmachines.ai/model-card/inkling-2-mini/}.

\bibitem[{Thinking Machines Lab}(2026{\natexlab{b}})]{tml2026varloop}
{Thinking Machines Lab}.
\newblock {TML-d24-varloop-research} model card.
\newblock Model card, November 2026{\natexlab{b}}.
\newblock URL \url{https://thinkingmachines.ai/model-card/tml-d24-varloop-research/}.

\bibitem[{Thinking Machines Lab}(2026{\natexlab{c}})]{tml26}
{Thinking Machines Lab}.
\newblock Introducing {Inkling 2 Mini}.
\newblock Thinking Machines Lab, November 2026{\natexlab{c}}.
\newblock URL \url{https://thinkingmachines.ai/news/inkling-2-mini/}.

\bibitem[Wang et~al.(2023)Wang, Variengien, Conmy, Shlegeris, and Steinhardt]{wang2023interpretability}
Kevin Wang, Alexandre Variengien, Arthur Conmy, Buck Shlegeris, and Jacob Steinhardt.
\newblock Interpretability in the wild: A circuit for indirect object identification in {GPT-2} small.
\newblock In \emph{International Conference on Learning Representations}, 2023.
\newblock URL \url{https://arxiv.org/abs/2211.00593}.

\bibitem[Wei et~al.(2022)Wei, Wang, Schuurmans, Bosma, Ichter, Xia, Chi, Le, and Zhou]{wei22}
Jason Wei, Xuezhi Wang, Dale Schuurmans, Maarten Bosma, Brian Ichter, Fei Xia, Ed~Chi, Quoc~V. Le, and Denny Zhou.
\newblock Chain-of-thought prompting elicits reasoning in large language models.
\newblock In \emph{Advances in Neural Information Processing Systems}, volume~35, 2022.
\newblock URL \url{https://proceedings.neurips.cc/paper/2022/hash/9d5609613524ecf4f15af0f7b31abca4-Abstract-Conference.html}.

\bibitem[Wei et~al.(2024)Wei, Karina, Chung, Jiao, Papay, Glaese, Schulman, and Fedus]{wei2024simpleqa}
Jason Wei, Nguyen Karina, Hyung~Won Chung, Yunxin~Joy Jiao, Spencer Papay, Amelia Glaese, John Schulman, and William Fedus.
\newblock Measuring short-form factuality in large language models.
\newblock \emph{arXiv preprint arXiv:2411.04368}, 2024.
\newblock URL \url{https://arxiv.org/abs/2411.04368}.

\bibitem[Weiss et~al.(2021)Weiss, Goldberg, and Yahav]{weiss2021thinking}
Gail Weiss, Yoav Goldberg, and Eran Yahav.
\newblock Thinking like transformers.
\newblock In \emph{Proceedings of the 38th International Conference on Machine Learning}, volume 139 of \emph{Proceedings of Machine Learning Research}, pp.\  11080--11090. PMLR, 2021.
\newblock URL \url{https://proceedings.mlr.press/v139/weiss21a.html}.

\bibitem[Westover \& Kuhn(2026)Westover and Kuhn]{westover26}
Alek Westover and Nick Kuhn.
\newblock Looping a transformer increases {No-CoT} capabilities more than general capabilities.
\newblock AI Alignment Forum, November 2026.
\newblock URL \url{https://www.alignmentforum.org/posts/uxsDuWWHNTpKrsF6P/looping-a-transformer-increases-no-cot-capabilities-more}.

\bibitem[Yang et~al.(2024)Yang, Gribovskaya, Kassner, Geva, and Riedel]{yang24}
Sohee Yang, Elena Gribovskaya, Nora Kassner, Mor Geva, and Sebastian Riedel.
\newblock Do large language models latently perform multi-hop reasoning?
\newblock In \emph{Proceedings of the 62nd Annual Meeting of the Association for Computational Linguistics (Volume 1: Long Papers)}, pp.\  10210--10229. Association for Computational Linguistics, 2024.
\newblock \doi{10.18653/v1/2024.acl-long.550}.
\newblock URL \url{https://aclanthology.org/2024.acl-long.550/}.

\bibitem[{Z.ai}(2026)]{zai2026glm}
{Z.ai}.
\newblock {GLM-5.2}: Built for long-horizon tasks.
\newblock Research announcement, June 2026.
\newblock URL \url{https://z.ai/blog/glm-5.2}.

\bibitem[Zhang et~al.(2025)Zhang, He, Yan, Shen, Zhao, and Wang]{zhang25}
Zhen Zhang, Xuehai He, Weixiang Yan, Ao~Shen, Chenyang Zhao, and Xin~Eric Wang.
\newblock Soft thinking: Unlocking the reasoning potential of {LLMs} in continuous concept space.
\newblock In \emph{Advances in Neural Information Processing Systems}, volume~38, 2025.
\newblock \doi{10.52202/085713-5629}.
\newblock URL \url{https://proceedings.neurips.cc/paper_files/paper/2025/hash/f7396d1c54d51416958d63e285377103-Abstract-Conference.html}.

\bibitem[Zhong et~al.(2023)Zhong, Liu, Tegmark, and Andreas]{zhong23}
Ziqian Zhong, Ziming Liu, Max Tegmark, and Jacob Andreas.
\newblock The clock and the pizza: Two stories in mechanistic explanation of neural networks.
\newblock In \emph{Advances in Neural Information Processing Systems}, volume~36, 2023.
\newblock URL \url{https://arxiv.org/abs/2306.17844}.

\bibitem[Zhu et~al.(2025)Zhu, Wang, Hua, Zhang, Li, Que, Wei, Wen, Yin, Xing, Li, Shi, Ma, Li, Kergan, Smith, Qu, Hui, Wu, Min, Huang, Zhou, Ye, Liu, Yang, Shi, Lin, Zhao, Cai, Zhang, Huang, Bengio, and Eshraghian]{ouro25}
Rui-Jie Zhu, Zixuan Wang, Kai Hua, Tianyu Zhang, Ziniu Li, Haoran Que, Boyi Wei, Zixin Wen, Fan Yin, He~Xing, Lu~Li, Jiajun Shi, Kaijing Ma, Shanda Li, Taylor Kergan, Andrew Smith, Xingwei Qu, Mude Hui, Bohong Wu, Qiyang Min, Hongzhi Huang, Xun Zhou, Wei Ye, Jiaheng Liu, Jian Yang, Yunfeng Shi, Chenghua Lin, Enduo Zhao, Tianle Cai, Ge~Zhang, Wenhao Huang, Yoshua Bengio, and Jason Eshraghian.
\newblock Scaling latent reasoning via looped language models, 2025.
\newblock URL \url{https://arxiv.org/abs/2510.25741}.

\bibitem[Zhu et~al.(2026)Zhu, Jin, Huang, and You]{zhu26}
Siqi Zhu, Zhanyang Jin, Suozhi Huang, and Jiaxuan You.
\newblock Do loops count as reasoning steps? on the nature of recurrence in pretrained looped language models, 2026.
\newblock URL \url{https://arxiv.org/abs/2612.25599}.

\end{thebibliography}
\end{document}